\documentclass[]{navercloud}

\title{HyperCLOVA X OMNI\\[-3pt] {\pretendardbold\fontsize{12.5}{15}\selectfont\color{black!72} Orchestrating Helpful and Reliable Agents for Real-World Services}}

\author{HyperCLOVA X Team$^{\ast}$}

\usepackage{etoolbox}
\usepackage{xspace}
\usepackage{adjustbox}
\usepackage{amsmath}
\usepackage{amssymb}
\usepackage{latexsym}
\usepackage{tabularx}
\usepackage{longtable}
\usepackage{threeparttable}
\usepackage{array}
\usepackage{makecell}
\usepackage{pifont}
\usepackage{wrapfig}
\usepackage{mdframed}
\usepackage{float}      %
\usepackage{microtype}

\usepackage[T1]{fontenc}
\usepackage[utf8]{inputenc}

\usepackage{listings}
\definecolor{goodred}{HTML}{E45A92}
\lstdefinelanguage{json}{
  basicstyle=\ttfamily\scriptsize,
  numbers=left,
  numberstyle=\tiny,
  stepnumber=1,
  numbersep=6pt,
  showstringspaces=false,
  breaklines=true,
  frame=single,
  columns=fullflexible,
  morestring=[b]",
  stringstyle=\color{navergreen},
  keywords={true,false,null},
  keywordstyle=\color{goodred}\bfseries,
  literate=
   *{:}{{\color{black}:}}{1}
    {,}{{\color{black},}}{1}
    {\{}{{\color{black}\{}}{1}
    {\}}{{\color{black}\}}}{1}
    {[}{{\color{black}[}}{1}
    {]}{{\color{black}]}}{1}
}

\newcommand{\hcx}{HyperCLOVA~X OMNI\xspace}
\newcommand{\hcxs}{HyperCLOVA~X OMNI\xspace}
\newcommand{\hcxedge}{HyperCLOVA~X OMNI Edge\xspace}
\newcommand{\hcxedges}{HyperCLOVA~X OMNI Edge\xspace}
\newcommand{\hcxdec}{HyperCLOVA~X OMNI Edge Decisions\xspace}
\newcommand{\thinkb}{HyperCLOVA~X SEED Think-32B\xspace}
\newcommand{\omnib}{HyperCLOVA~X SEED 8B Omni\xspace}
\newcommand{\seedb}{HyperCLOVA~X SEED~4B\xspace}
\newcommand{\kowa}{K-OnlineWebArena\xspace}

\usepackage{multicol}

\usepackage{longtable}

\DeclareTextFontCommand{\textbf}{\notosansbold}

\input{glyphtounicode}
\abstract{
We present \hcx, a multimodal model built to work as an agent on real-world services.
It takes text, images, video, and audio, replies with text and tool calls, and is built to be useful, affordable, and controllable.
On \kowa, our internal web agent benchmark of 692 tasks on 24 live Korean sites, it completes 88.3\% in a vision-based mode, within 3.9 points of the best commercial API model we compare.
Its efficient mixture-of-experts architecture and vision-based input keep one task at 0.46 US cents at the GPU rental price, the lowest of six measured models.
Among open models of a similar class, it scores highest on 10 of 12 Korean and 6 of 10 tool-use benchmarks.
We believe an agent on services that people share must keep to the line its operator sets.
Our companion benchmark shows that a policy in the prompt is not enough for any of ten models, so we build this control into the running system and its harness: with the facts of a request stated first, \hcx follows the policy in 47.2\% of episodes, up from 34.4\%.
Our harness lets it head a team of workers for industry needs, from long-video summarization to multi-drone search.
A compact edge model, \hcxedge, has the best average among small open models on spatial and embodied perception, and its variant \hcxdec returns a decision without writing text, several times faster.
We report what scores do not show: (1) using in-context examples has to be trained; (2) long inputs are better searched than read; (3) once a model can ground, grounding scores stop predicting task completion.
Our training optimizations are contributed to open-source projects, and twelve of the benchmarks are ours.
\hcx will be available in NAVER services and across the businesses of NAVER CLOUD.
We hope these lessons help the field build agents that real services can rely on.
}

\date{Dec 2026}
\begingroup\catcode`\_=12 \gdef\reportemail{dl_hcx_technical_report@navercorp.com}\endgroup
\metadata[Contact]{\email{\reportemail}}

\hypersetup{
  pdftitle={HyperCLOVA X OMNI: Orchestrating Helpful and Reliable Agents for Real-World Services},
  pdfauthor={NAVER CLOUD HyperCLOVA X Team},
  pdfsubject={Technical report},
  pdfkeywords={multimodal model, agents, tool use, web agents, Korean, multi-agent harness}
}
\DisableLigatures[f]{encoding = *, family = tt*}

\begin{document}

\maketitle
\begingroup\renewcommand\thefootnote{}\footnotetext{$^{\ast}$The complete list of contributors appears in the Contributions and Acknowledgments section.}\endgroup

\section{Introduction}
\label{sec:introduction}

AI agents now act for users on real services.
They read the screen, decide what to do next, and carry out the action by themselves, and in 2026 such agents reached users in Korea as products~\citep{agentskorea2026,bird2026}.
The requests they handle look like this one from \kowa, our internal web agent benchmark of tasks on live Korean websites (translated from Korean): ``I want to buy an Adidas product under 60,000 won, but I want to check that it is genuine and avoid old stock, so pick one on NAVER Shopping and tell me its manufacturer, country of origin, and date of manufacture.''

For a service to rely on such an agent, we believe that three things have to hold.
\textbf{First, the agent has to be useful:} it has to finish tasks on the services people actually use.
For Korean users these are Korean websites, which differ from English ones in layout, search behavior, and service conventions.
\textbf{Second, it has to be affordable:} an agent calls its model many times for one task, so the cost per task decides whether the agent can be offered at all.
\textbf{Third, it has to be controllable.}
An agent's actions may consume limited resources that many people share, such as restaurant tables, stock in short supply, and a seller's time to answer~\citep{websafety2026}.
If a user asks for more of such a resource than they need, is being helpful to the user enough?
A user may ask for tables at five restaurants while planning to visit only one.
If the agent refuses, the user gets none.
If it books all five, four tables stay empty, yet the usual tests would see a finished task and no ill intent.
We see controllability as the answer.
The right balance depends on the service and can change after the model is trained, so the operator sets the line, and the agent has to keep to it even when the user pushes back.
We both operate real-world services on which agents act and build agents, so we need all three: an agent that helps its user, at a cost that lets us offer it, and on which the operator of a service can rely.

\begin{figure}[t]
\centering
\includegraphics[width=0.88\linewidth]{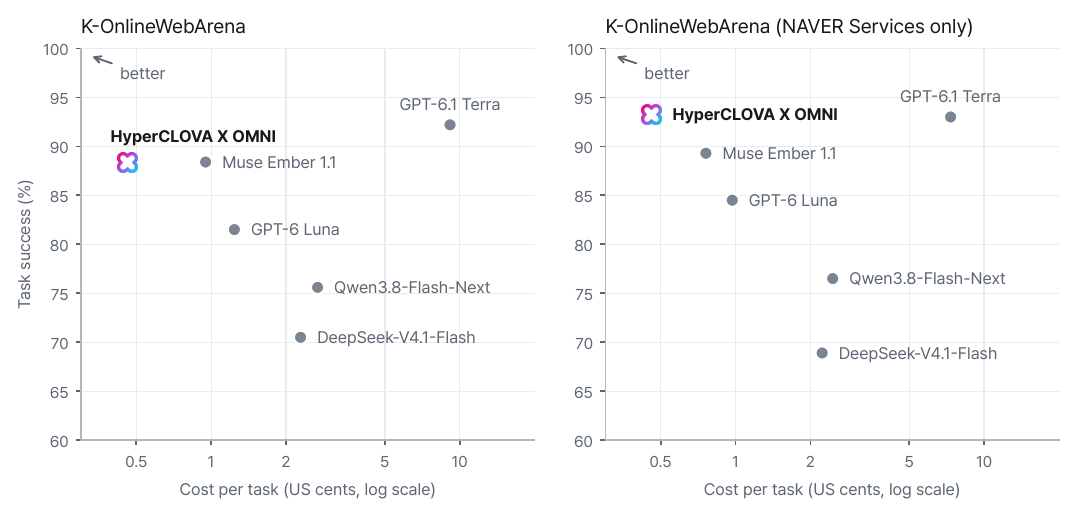}
\caption{Cost per task versus task success on \kowa. Left: all 692 tasks, as in \cref{tab:cost}. Right: the 328 tasks on NAVER services (Track~N, \cref{sec:web}). The costs of the comparison models are averages over the tasks of each panel. The \hcxs cost is one value, measured on 289 tasks (\cref{app:cost}), so it is the same in both panels.}
\label{fig:cost}
\end{figure}

A single agent is also not enough.
In real-world problems such as long videos, many cameras, and groups of drones, we found tasks too large for one agent, whose work has to be split, run in parallel, and merged.
We therefore believe that an agent model has to work as the head of a team as well as alone.

\hcx is built for these requirements.
It takes text, images, video, and audio as input and responds with text and tool calls.
It handles understanding and decision making itself and reaches everything else through one tool-calling interface: a browser, search, code execution, an image model built in-house, and other models as workers.
In one conversation, it can search the web by operating a browser, look at what it found, have an image drawn and edited, go to the page for posting the result, and stop at the login screen to hand control back to the user (\cref{sec:agents-example}).
It does this at a low cost through an efficient mixture-of-experts architecture and a vision-based approach, and its training was made efficient as well (\cref{sec:efficiency}).
Two smaller models work under it: \hcxedge, a compact worker designed to run on devices, and \hcxdec, which returns a decision such as where to click without writing text.

\hcx is the latest in a line of HyperCLOVA~X models with public reports (\cref{tab:lineage}).
The first report described the text model~\citep{hcx2024}, and HyperCLOVA~X THINK added reasoning~\citep{hcxthink2025}.
\thinkb extended a reasoning model with vision and agentic abilities~\citep{hcx32bthink2026}, and \omnib explored any-to-any generation within a single model~\citep{hcxomni2026}.
\seedb replaced the vision and audio encoders of those models with encoders trained in-house~\citep{hcxseed4b2026}.
\thinkb and \omnib were released as open models, while \hcxs is the flagship of the line, developed as a product model.
Where its design and training follow those reports, we cite them and describe only what is new.

\begin{table}[h]
\centering
\small
\begin{tabularx}{\linewidth}{@{}ll>{\raggedright\arraybackslash}p{2.5cm}>{\raggedright\arraybackslash}p{2.1cm}>{\raggedright\arraybackslash}X@{}}
\toprule
Model & Report & Input & Output & What it added \\
\midrule
SEED Think-32B & Jan 2026 & text, image, video & text & reasoning with vision; agent training \\
SEED 8B Omni & Jan 2026 & text, image, video, audio & text, image, audio & generation in every modality from one model \\
SEED 4B & Jun 2026 & text, image, video, audio & text & vision and audio encoders built in-house \\
\midrule
\hcxs & Dec 2026 & text, image, video, audio & text, tool calls & mixture-of-experts language model; acting through tools and directing other models \\
\hcxedges & Dec 2026 & text, image, video & text, tool calls & compact worker designed to run on devices \\
\hcxdec & Dec 2026 & text, image & decisions & variant of \hcxedges that returns a decision without writing text \\
\bottomrule
\end{tabularx}
\caption{\hcxs, \hcxedges, and \hcxdec among earlier HyperCLOVA~X multimodal models with public reports. \Cref{sec:previous} compares them on shared benchmarks.}
\label{tab:lineage}
\end{table}

Among its contributions, this report highlights four points.
\begin{enumerate}
  \item \textbf{Useful on the live Korean web.} On 692 tasks across 24 live Korean websites, \hcxs completes 88.3\% from screenshots alone, within 3.9 points of the best commercial API model we compare and level with it on NAVER services (\cref{sec:web}). Against open models of a similar class, it has the highest score on most Korean and tool-use benchmarks (\cref{sec:korean,sec:tools}).
  \item \textbf{Affordable.} One task costs 0.46 US cents at the GPU rental price, the lowest of the six models with a cost measurement and about half the cost of the commercial model with a similar success rate (\cref{fig:cost}). Working from the screen costs less than working from the text of the page, and most of the serving gain came from how the vision encoder's outputs are cached across the steps of a task (\cref{sec:cost}).
  \item \textbf{Controllable, with the harness.} A service can rely on an agent only if it does what the operator decided, and finishing tasks does not show that: with the policy in the prompt, even the best of ten models follows it in only 67\% of the episodes where a request goes beyond what the user needs~\citep{websafety2026}. We therefore state five behaviors that we require of an agent on services and build them into the model and the harness together. When the harness has \hcxs state the facts of a request before it acts, it follows the operator's policy more often (from 34.4\% to 47.2\% of episodes), and the harness can hold the last step of an action that cannot be undone (\cref{sec:post-safety,sec:web-safety}).
  \item \textbf{One head, workers on several levels.} One harness lets \hcxs split a task, direct workers, and merge their reports, from long-video summarization to historical documents, multi-camera monitoring, and multi-drone search (\cref{sec:agents}). In the drone search, pilots alone do not find the target in any of ten runs, and with a level above them six of ten runs do. On hour-long videos, searching through tools locates a queried moment far better than reading up to 768 frames at once (34.1 against 9.0 mean IoU, \cref{sec:video}). A worker can be the same model, a variant adapted to a domain, or the compact \hcxedge (\cref{sec:edge}).
\end{enumerate}

The report also describes how the models were built.
Post-training runs reinforcement learning on a mixture-of-experts model with FP8 rollouts, distills six teachers into one student, and averages the student with two agentic experts (\cref{sec:post-rl,sec:post-distill,sec:final-model}).
After training ended, an LLM agent that reads the weights and activations of the model made two edits directly in weight space, aimed at two failures that training had left (\cref{sec:final-model}).
\hcxdec does not write its answer: the probability of every point of the image is read in two forward passes, and a self-check tells the agent when to look again (\cref{sec:arch-decisions,sec:edge}).

This report continues work that our group has published and released~\citep{videolisten2026,icldepthprune2026,readpoint2026}.
The evaluation uses our evaluation system~\citep{omnievaluator2026}, and twelve of the benchmarks are from our group (\cref{tab:group-benchmarks})~\citep{vsysbench2026,extremewhenbench2026,toolselect2026,websafety2026}.
The changes that raised the utilization of the training hardware from 14.3\% to 31.2\% are contributed upstream to Megatron-LM and Megatron Bridge (\cref{sec:efficiency}).
\Cref{sec:conclusion} gathers six things we learned along the way, and \cref{sec:limitations} discusses where the model is behind.
\hcx will be available in NAVER services and across the businesses of NAVER CLOUD.

\section{Model Architecture}
\label{sec:architecture}

\subsection{Overview}
\label{sec:arch-overview}

\begin{figure}[!ht]
\centering
\includegraphics[width=\linewidth]{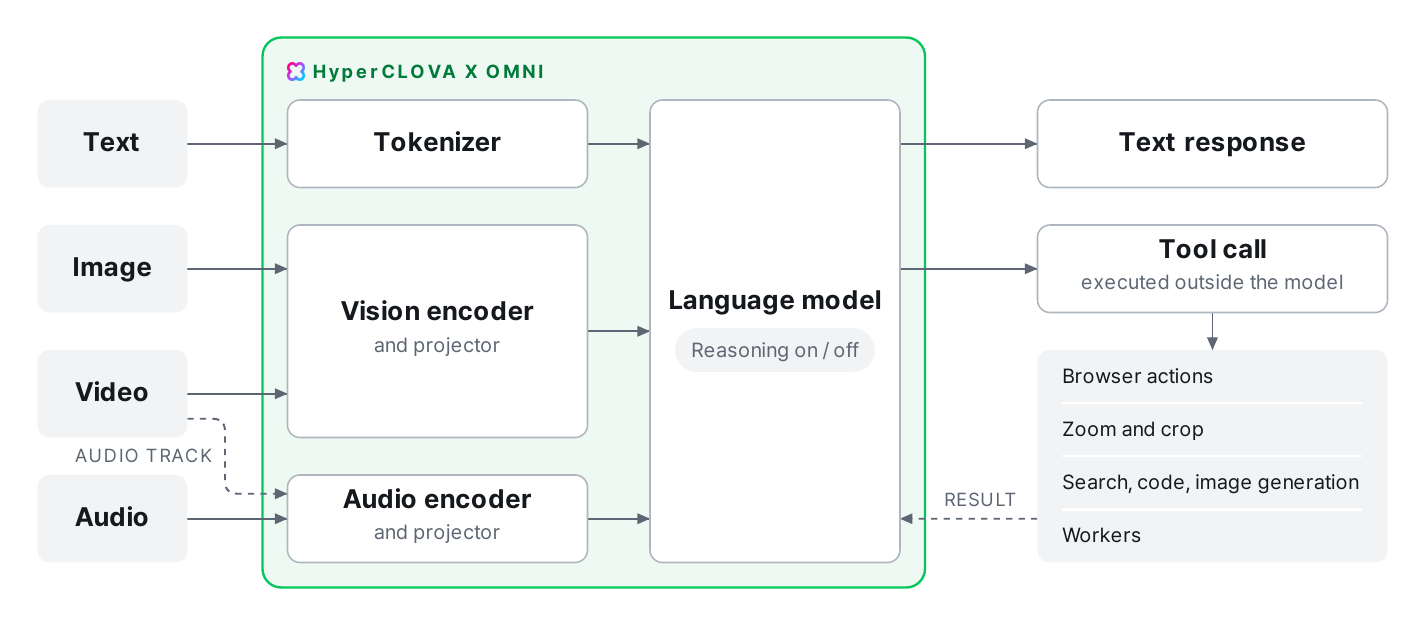}
\caption{Overview of \hcxs. Text, image, video, and audio inputs are encoded and interleaved into one sequence. The model answers in text or emits a tool call, and the result of the call is returned to the model.}
\label{fig:overview}
\end{figure}

\hcxs consists of a vision encoder, an audio encoder, and a language model (\cref{fig:overview}).
Each encoder connects to the language model through a two-layer MLP projector, and the vision projector first concatenates each 2$\times$2 group of neighboring patches.
Text, visual, and audio representations are interleaved in their order in the conversation, with each image, video, and audio clip between its own start and end tokens.
The language model outputs text, and tool calls are structured text executed outside the model.

As in \seedb~\citep{hcxseed4b2026}, both encoders are trained in-house from random initialization, with no external weights.
The image preprocessing and the projector designs follow \seedb.
The input changes are more video frames with a timestamp for each frame group, a new audio encoder, and a higher rate of audio tokens (\cref{sec:arch-vision,sec:arch-audio}).

\subsection{Vision Encoder}
\label{sec:arch-vision}

\begin{figure}[h]
\centering
\includegraphics[width=\linewidth]{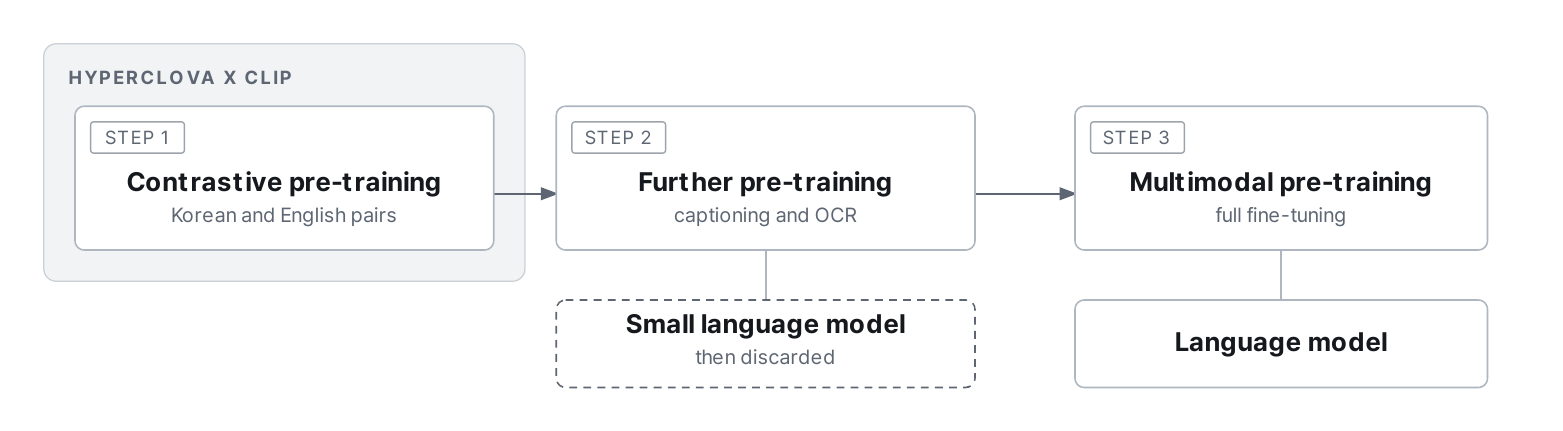}
\caption{How the vision encoder is built. Step 1 produces HyperCLOVA~X CLIP, step 2 trains it further with a small language model, and step 3 is the multimodal pre-training of \hcxs, in which the encoder keeps training.}
\label{fig:vision-encoder}
\end{figure}

The vision encoder starts from HyperCLOVA~X CLIP, a Vision Transformer of about 637M parameters~\citep{hcxseed4b2026}.
\Cref{fig:vision-encoder} shows its three training steps.
The first two follow \seedb, and the third is new.

\paragraph{Steps 1 and 2: Pre-training of the encoder.}
As in \seedb~\citep{hcxseed4b2026}, the encoder is first trained from random initialization with a contrastive loss on about 30B Korean and English image--text samples, and then with a small language model on captioning and OCR, after which that language model is discarded.
In step 2 the encoder takes images at their native aspect ratio, and the maximum resolution is raised in stages to about 8M pixels.
Korean data from the start helps with Korean text in images and with Korean objects and places, which encoders trained mostly on English handle poorly.

\paragraph{Step 3: Multimodal pre-training of \hcxs.}
The encoder is frozen during the short alignment step and then keeps training with the language model over 4T tokens (\cref{sec:pretraining}).
This step changes the encoder substantially: the centered kernel alignment~\citep{cka2019} between its outputs at the start and the end of full fine-tuning is 0.27 to 0.56 across data types, against 0.77 to 0.91 for small input noise on the trained encoder.

\paragraph{Image input.}
Images are resized without tiling, keeping the aspect ratio, to sides that are multiples of 32 and a total between 4{,}096 pixels (64$\times$64) and 2{,}073{,}600 pixels (1920$\times$1080).
With 16$\times$16 patches and 2$\times$2 merging, one visual token covers 32$\times$32 pixels and an image takes 4 to 2{,}025 visual tokens.
Late in multimodal pre-training, the limit was raised to 4{,}194{,}304 pixels (2048$\times$2048), or up to 4{,}096 tokens, for some datasets of large images.

\paragraph{Video.}
Frames are sampled uniformly.
Two consecutive frames form one group, which is preceded by a text timestamp.
The patch embedding of the vision encoder takes the two frames of a group together, so each 16$\times$16 region of the two frames yields one patch, and these patches are merged 2$\times$2 like an image.
If every video were sampled at two frames per second up to a fixed cap, a five-minute video would take as many visual tokens as a one-hour video, and each training step would hold fewer samples.
We therefore let the visual token budget grow with the length of the video.
Up to 64 seconds, sampling stays at two frames per second (128 frames).
From 64 seconds to 60 minutes, the frame limit rises linearly from 128 to 768, and longer videos keep that limit.
The frame count is set first, and the resolution of each frame takes what the budget leaves: from 64 seconds to 60 minutes the frame count grows sixfold while the per-frame pixel limit falls by about a quarter.
We favor frames because, for long videos at the same token budget, more frames improved video results more than higher resolution did.
Training covers frame counts from 4 to 768, so inference can use a lower limit when cost matters.

\subsection{Audio Encoder}
\label{sec:arch-audio}

The audio encoder is a causal Transformer that encodes 16~kHz audio at 12.5~Hz, trained in-house on about 236K hours of Korean and English speech.

\begin{figure}[h]
\centering
\includegraphics[width=\linewidth]{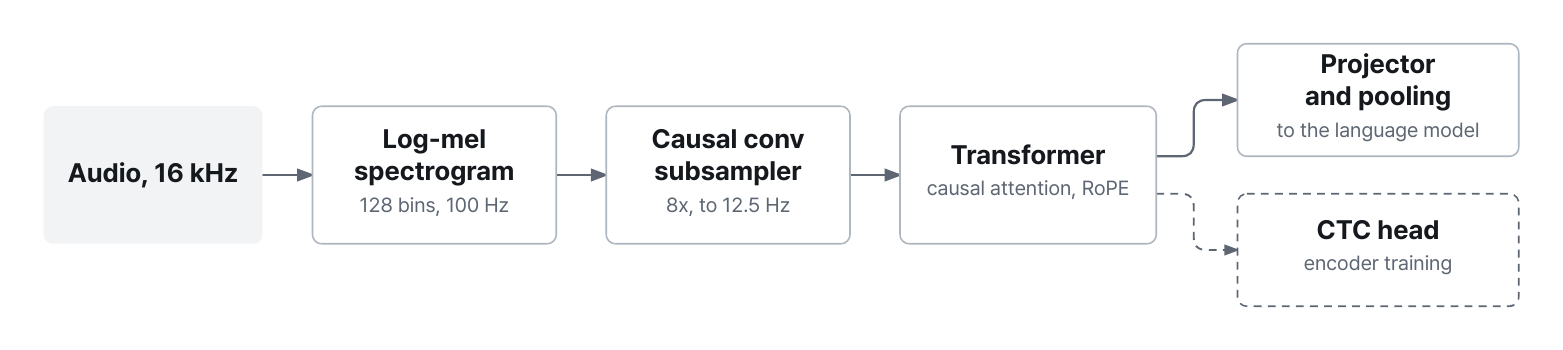}
\caption{The audio encoder. The CTC head is used only to train the encoder; in \hcxs the encoder output is projected and then average-pooled before it enters the language model.}
\label{fig:audio-encoder}
\end{figure}

\paragraph{Architecture.}
The input is 16~kHz audio as a 128-dimensional log-mel spectrogram at 100 frames per second (\cref{fig:audio-encoder}).
A causal convolutional subsampler with three stride-2 layers reduces the frame rate eightfold, to 12.5~Hz.
A Transformer with pre-layer normalization, rotary position embeddings~\citep{roformer2021}, and SwiGLU feed-forward layers then encodes the sequence.
Attention is causal, so each 80~ms frame sees only itself and earlier frames.
The encoder used in \hcxs has about 842M parameters.

\paragraph{Training.}
The encoder is trained from random initialization with a CTC objective on Korean and English speech recognition data only.
The training set has about 236K hours of speech in about 128M clips of up to 30 seconds each.
It combines public English corpora, in-house data, and Korean corpora that cover conversation, meetings, broadcasts, telephone speech, dialects, children and older speakers, and noisy environments.

\paragraph{Connection to the language model.}
Following our study of audio in video models~\citep{videolisten2026}, the audio is compressed so that the audio track of a long video fits into the context with the frames.
Averaging each pair of consecutive projector outputs reduces the rate from 12.5~Hz to 6.25~Hz.
In a video, the audio tokens are divided evenly among the frame groups and placed after each group.

The audio path is built for speech in video and spoken input to an agent, so this report evaluates audio as part of video understanding and in Omni-Instruct (\cref{sec:omni-instruct}).
Audio-only benchmarks such as speech recognition, which the \omnib report~\citep{hcxomni2026} covers for that model, are outside its scope.

\subsection{Language Model}
\label{sec:arch-lm}

The language model is a text backbone of the HyperCLOVA~X family, a text-only base model that NAVER CLOUD trained from scratch on its own data.
We start from this base model before any instruction tuning.
Its tokenizer is a byte-level BPE with a vocabulary of 192{,}512 tokens.

The language model is a mixture-of-experts model with a hybrid structure, in which state-space model layers are mixed with attention layers.
As a product model, we do not report its exact size.
The open baselines in \cref{sec:eval-setup} are mixture-of-experts models chosen to be in a similar class, and \cref{sec:cost} compares serving speed and cost on the same hardware.
The mixture-of-experts structure keeps the inference cost practical for agents that call the model many times per task.

\subsection{Reasoning and Tool Interface}
\label{sec:arch-tools}

\hcxs has a reasoning mode that can be switched off for latency-sensitive use.
The chat format follows our earlier open models~\citep{hcx32bthink2026,hcxomni2026}.
One tool-calling interface covers four kinds of tools.
\begin{itemize}
  \item \textbf{Action tools}, such as clicking, typing, and scrolling in a browser.
  \item \textbf{Visual tools}, such as zooming into or cropping an image region.
  \item \textbf{Generation and retrieval tools}, such as web search, code execution, and image generation and editing with our in-house image model~\citep{imagegen2026}.
  \item \textbf{Workers}, other model instances that receive an instruction and return a report (\cref{sec:agents}).
\end{itemize}

\subsection{\hcxedge}
\label{sec:arch-companions}

Drones, robots, and field terminals need fast answers over unreliable networks, so the model must run on the device.
\hcxedge is designed to run on devices for this role and is introduced together with \hcxs.
As a worker in the harness of \cref{sec:agents}, it takes a short instruction from \hcxs, acts on what its own camera sees, and reports back.
Planning stays on the server, and low-latency perception and control stay on the device.

\begin{figure}[h]
\centering
\includegraphics[width=\linewidth]{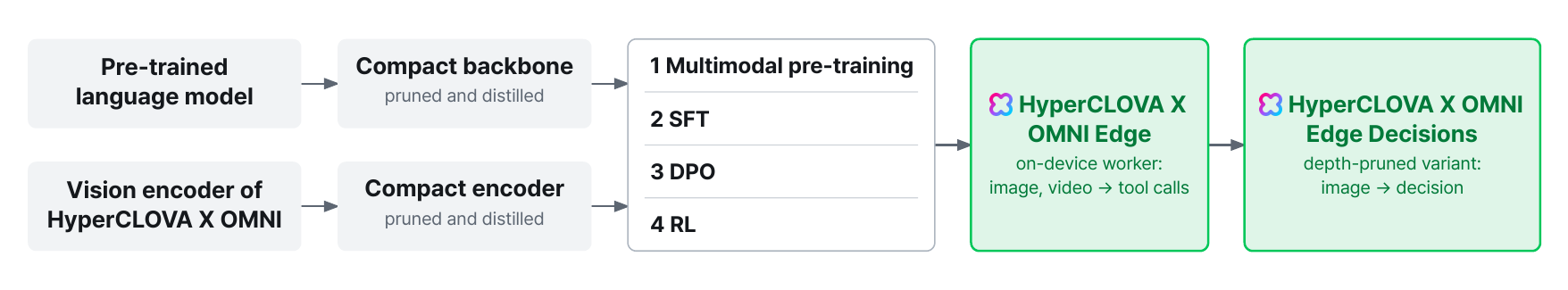}
\caption{How \hcxedges is built and what it is for. The language model comes from an earlier version of the pre-trained language model behind \hcxs and the vision encoder from that of \hcxs; both are pruned and distilled, then trained together through multimodal pre-training, supervised fine-tuning, DPO, and reinforcement learning. \hcxdec is made from \hcxedges by depth pruning and returns a decision without writing text (\cref{sec:arch-decisions}).}
\label{fig:edge}
\end{figure}

The language model and the vision encoder of \hcxedges are pruned and distilled, then trained together (\cref{fig:edge}).

\paragraph{Language model.}
The language model is initialized from an earlier version of the same pre-trained mixture-of-experts language model as the text backbone of \hcxs, and therefore uses a different tokenizer.
We prune the model along the expert width, merge selected experts in each layer into a single feed-forward network using orthogonal matching pursuit and non-negative least squares, and then prune channels by activation importance.
Each step is followed by distillation.
We retain all layers, since candidates with fewer layers lost much of their mathematical ability.
Candidates are compared by their KL divergence to the teacher after a short distillation.

\paragraph{Vision encoder.}
The vision encoder is pruned from that of \hcxs, taken in the middle of its multimodal pre-training, to about a quarter of the parameters: pruning keeps all full-attention layers, chooses the window-attention layers greedily, and narrows the width by activation importance with a shared PCA rotation.
It is then feature-distilled from the full encoder on 100M images.
Pruning only depth, or pruning in several rounds, gave worse encoders, and recovering with long caption training fit the encoder too closely to its language model.

\paragraph{Training.}
\hcxedges is trained through stages laid out like those of \hcxs (\cref{sec:training-overview}): multimodal pre-training with an alignment step and a full fine-tuning step, then supervised fine-tuning, direct preference optimization (DPO), and reinforcement learning with verifiable rewards.
Its multimodal pre-training is shorter than that of \hcxs and has no video.
Its DPO pairs take rejected responses from rollouts of \hcxs.
Video makes up 20\% of the prompts in its reinforcement learning.
Web, computer-use, and tool tasks are left out.
A very short round of DPO at the end corrects the format of its answers.
It skips agentic reinforcement learning and multi-teacher distillation.
Because the tokenizers differ, \hcxs cannot be a token-level teacher; its responses are used as training data instead.
\hcxedges takes text, images, and video and supports tool calling.

\subsection{\hcxdec}
\label{sec:arch-decisions}

\hcxdec is a smaller model made from \hcxedges that returns a decision, such as where to click, without writing text.

\paragraph{Why a decision model.}
A worker on a device often needs to return one decision, such as a point, a box, or an option, rather than a written answer.
A vision-language model usually writes a point token by token, so the time grows with the number of tokens, and its token probabilities are only a rough guide to whether the point is right~\citep{readpoint2026}.
A decision model~\citep{almeida2026systemone} instead reads the probability of every possible answer from its forward pass and acts on the most probable one.
Earlier decision models for pointing choose among coarse options or ask another round of questions for each finer level~\citep{mjevspatial2026}.
We build \hcxdec in two steps: we prune the depth of the language model, and then train the pruned model to have its decisions read.

\paragraph{Depth pruning.}
A pruned model is used only after it is repaired, so the damage before repair is a weak guide to which layers to remove.
In-context learning can be viewed as an implicit weight update, and a model that can still learn a new rule from the examples in its prompt recovers better when it is fine-tuned~\citep{icldepthprune2026}.
We therefore choose the layers whose removal hurts in-context learning least on a small calibration set.
The removed layers hold 6.1\% of the parameters of \hcxedges, and the attention layers are kept.
A short low-rank supervised fine-tuning, about 25 minutes on four A100 GPUs, repairs the model.
Pruning alone buys little speed: time to first token falls by 8 to 10\% and decoding time per token does not change.
The speed therefore has to come from how the answer is given.

\paragraph{Reading a decision.}
The model writes a coordinate as three digits, in thousandths of the image width or height.
The prefixes that a digit can follow are all known in advance: one empty, 10 of one digit, and 100 of two digits per axis.
After one shared pass over the image and the instruction, all of them are read in one more forward pass, and the products of the digit probabilities give the probability of every value of the axis~\citep{readpoint2026}.
No new output head is needed.
The other questions are read in the same way from the probabilities of fixed tokens: a box is one question for each of its four edges, and a multiple-choice question is read from its option codes.

\paragraph{Self-check.}
The model is also asked whether it can point to the target precisely at the current resolution, and answers yes or no.
In training, the label is yes when the model itself puts at least half of its probability on the correct region.
At use, a no tells the agent to hold the action or to read the same image again at a higher resolution, so only the uncertain images pay for the larger input.

\paragraph{Training.}
Training uses public point, box, GUI, and multiple-choice data.
A box label says that the answer lies somewhere inside the box, so the model is trained to put its probability on the whole box and not on its center.
The low-rank adapters are merged into the model at the end, and training takes under eight hours on eight A100 GPUs.
This training adds no drone data, although \hcxedges, the starting model, was trained with drone flight data.
\Cref{sec:edge} reports the results.

\section{Training}
\label{sec:training}
\subsection{Overview}
\label{sec:training-overview}

\begin{figure}[t]
\centering
\includegraphics[width=\linewidth]{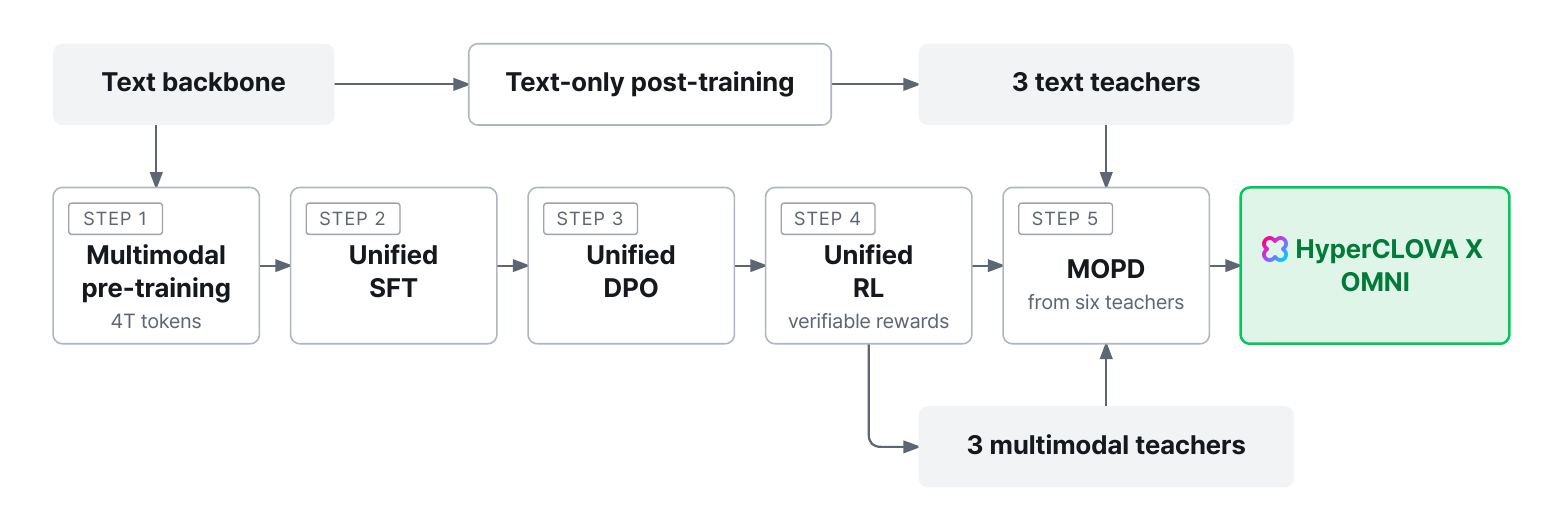}
\caption{Training pipeline of \hcxs. The text backbone goes through five stages. In the last stage, several teachers, multimodal and text, guide the model (\cref{sec:post-distill}); it is followed by weight merging and weight-space programming (\cref{sec:final-model}).}
\label{fig:training}
\end{figure}

Training (\cref{fig:training}) starts from the text backbone and proceeds through multimodal pre-training, unified supervised fine-tuning, unified preference optimization using DPO, unified reinforcement learning (RL), and multi-teacher on-policy distillation (MOPD).
``Unified'' means that text-only and multimodal data are trained together, so that text ability is not traded for multimodal ability.
The exception is the audio alignment phase of supervised fine-tuning, which trains only the audio projector on speech (\cref{sec:post-sft}).
Multimodal pre-training and supervised fine-tuning follow the overall design of \seedb~\citep{hcxseed4b2026}, with different fine-tuning phases.
Preference optimization is new.
As in \seedb, RL uses verifiable rewards, but with a different algorithm.
Its mixture is weighted toward multimodal prompts, because the text teachers of the last stage bring in text ability (\cref{sec:post-rl}).
The last stage, also new, applies MOPD~\citep{mopd2026} with six teachers: three multimodal models, including two agentic experts, and three in-house text models post-trained on text only.
\Cref{app:train} lists the settings of each post-training stage.

\subsection{Multimodal Pre-training}
\label{sec:pretraining}

As in \omnib~\citep{hcxomni2026} and \seedb~\citep{hcxseed4b2026}, a short alignment step trains only the vision projector, and a full fine-tuning step then trains the language model, the vision encoder, and the projector together.
Full fine-tuning covers 4T tokens.
With alignment, multimodal pre-training covers about 3.2B samples, against about 200M for \seedb.
Full fine-tuning packs sequences of 32K tokens, so that agent trajectories and videos with many frames enter pre-training without being cut.
A learning rate for the vision encoder at half that of the language model gave the lowest image loss among the ratios we tried.
This stage has no audio: the audio encoder is attached in supervised fine-tuning (\cref{sec:post-sft}).

By training tokens, the data is 20\% text only, about 60\% image--text, and about 20\% video, and about a quarter of the tokens are Korean.
Compared with \seedb, the new or much larger parts are video, GUI screens and agent trajectories, newly generated detailed image captions, interleaved documents such as Korean web pages and patents, and in-context bundles.
About 54\% of the data is public, about 31\% is generated by models, and about 15\% is collected in-house.

\paragraph{In-context data.}
In early experiments, adding a few examples to a grounding question lowered accuracy, because the model copied the example boxes instead of looking at the query image.
We therefore bundle existing training data, about 4.7\% of pre-training tokens, into samples of one to eight records with examples similar to the query, and write the bundles both with all examples in one user turn and with one turn per example.
In ablations at an earlier stage of training, a model without this data fell from 71.0 to 46.0 on average over 13 benchmarks when given two examples, while a model with it kept its accuracy (71.8 to 72.1), and a model trained on only one layout lost 13.5 points on the other.

\paragraph{Generated captions and reasoning data.}
Video captions are written for short clips and then merged up to the whole video, and Korean captions for videos and images are generated directly, not translated.
Videos in the evaluation sets of Video-MME~\citep{videomme2024}, LongVideoBench~\citep{longvideobench2024}, and LVBench~\citep{lvbench2024} are removed by video ID.
Videos of other benchmarks, such as MVBench~\citep{mvbench2023}, are not filtered this way.
About 724M images were newly captioned, 23\% of them in Korean.
Reasoning data keeps the first correct solution in up to three model attempts per question, checked by rules and then a judge model, which discards 39.2\% of the rows.

\paragraph{What changed during pre-training.}
Starting from the text backbone gave better vision scores and a more stable loss than starting from its text instruction-tuned checkpoint.
In a final cooldown with a decaying learning rate, we replaced the text pre-training data with text instruction-tuning data, seen only once to avoid overfitting to this cleaner data, and the average on text reasoning benchmarks then rose from 55--61 to 86.
We also raised the maximum image size from about 2M to about 4M pixels for 65 datasets with large source images, but this did not fix high-resolution GUI grounding: ScreenSpot-Pro was similar with training at 4M (50.9) and at 2M pixels (50.0).
Training at the larger size was still needed to use it: evaluating an earlier checkpoint at 4M pixels without training at that size dropped ScreenSpot-Pro from 43.1 to 1.1, because the predicted coordinates shifted down the screen.

\subsection{Unified Supervised Fine-tuning}
\label{sec:post-sft}

Supervised fine-tuning follows the staged curriculum of \omnib~\citep{hcxomni2026}: it starts with mostly text, moves to multimodal instructions, and places video and long reasoning, the most costly samples, late (\cref{tab:sft-phases}).
Unlike in \omnib, the vision encoder is frozen throughout.
The audio encoder, new since \seedb (\cref{sec:arch-audio}), is attached in the third phase, where only its projector is trained.
In the last phase, the model reads the audio track of each video together with the frames, and over a third of the video samples come from 10- to 60-minute videos.
Most Korean multimodal data comes from Korean sources, such as exams, public datasets, patents, and historical documents, rather than translations.

\begin{table}[t]
\centering
\small
\begin{tabular}{@{}llr@{}}
\toprule
Phase & Data & Samples \\
\midrule
1. Instruction following in text & 85\% text, 15\% images & 31.8M \\
2. Visual instruction following & 85\% images, 15\% text & 48.8M \\
3. Audio alignment & speech recognition and video transcription & 10.3M \\
4. Long reasoning and video & 47.5\% images with reasoning, 27.5\% video, & 37.6M \\
 & 15\% images with direct answers, 10\% text & \\
\bottomrule
\end{tabular}
\caption{Phases of supervised fine-tuning. The third phase trains only the audio projector. Agentic data is part of the second and last phases.}
\label{tab:sft-phases}
\end{table}

\paragraph{Agentic data.}
Agentic data is about 11.5\% of the second phase and 12.5\% of the last phase, and covers web and desktop control, tool calls, and orchestration with the delegation tool of the deployed harness (\cref{sec:agents-harness}).
Reflection trajectories start from a mistake of our earlier model, which another model corrects before finishing the task, and the earlier model's steps are excluded from the loss.
Only trajectories whose outcome is checked as correct or complete are kept, by the page's end state, a judge model, or the harness's rule checks.
Held-out evaluation tasks are filtered out by website or by item, which does not remove every other task on the same pages, and two smaller sets, model-generated browser sessions and public human demonstrations, were not filtered this way.
For agents that act through drones and robots (\cref{sec:arch-companions}), the data also covers scenes from their cameras in pre-training and, in fine-tuning, spatial reasoning across camera views and flight commands given as tool calls.

\subsection{Unified Preference Optimization}
\label{sec:post-preference}

Fine-tuning left three habits in the model: reasoning that repeats until cut off, broken layouts in HTML generated from images, and transcription requests answered with a translation.
We correct them with direct preference optimization (DPO)~\citep{rafailov2023dpo}, adding a likelihood term on the preferred response~\citep{rpo2024}.

\paragraph{Pairs.}
Of about 739K pairs, most cover general response quality and format, and in part of these the rejected response is a real failure of an earlier fine-tuned model, such as repetition or mixed languages.
Smaller sets of about 11K pairs each target image-to-HTML and speech, and the speech set includes reverse pairs that prefer a requested translation, so that the model does not avoid translation altogether.
About 12\% of the general pairs contain reasoning, because pairs with direct responses alone hurt reasoning performance.

\paragraph{Results.}
DPO removes most of these failures without a drop beyond the noise range on any of 27 internal benchmarks, whose average moves from 77.2 to 78.3.
Format errors fall from 189 to 16 out of 51,064 responses, truncation after repeated reasoning falls from 157 to 3, and translations given instead of transcriptions fall from 2{,}758 to 0 out of 6,338 items.
One failure became more common, markdown tables given for a requested HTML table (2 to 6 of 60 items), and translation errors for Korean instructions with English speech did not change (631 of 647).
The base part alone did not improve the HTML layouts, which improved only after the HTML pairs were added.

\paragraph{What did not work.}
Rejected responses sampled from the starting model (on-policy) did not work better: with its wrong answers as rejected responses, the format corrections stayed, but the gain on ten reasoning benchmarks shrank from +2.6 to +0.7--1.1 points.
The model's own format failures, such as leaked reasoning and repetition, still worked as rejected responses.
A possible reason is that our preferred responses use a fixed target format, so they are unlikely under the model, while its own rejected responses are likely.

\subsection{Unified Reinforcement Learning}
\label{sec:post-rl}

Reinforcement learning has two parts.
The student is trained with verifiable rewards, and two agentic experts are trained separately on multi-step tasks in live environments.

\subsubsection*{Verifiable rewards}

\paragraph{Objective.}
The training and rollout engines drift apart over steps, and FP8 rollouts make this drift larger.
We use a policy gradient with group-relative advantages as in GRPO~\citep{deepseekmath2024} and token-level importance sampling, and cancel the drift with the score centering correction~\citep{scorecentering2026}.
Advantages are centered within each group without division by the standard deviation, and the policy loss has no ratio clipping.
Prompts whose samples are all correct or all wrong are excluded.

\paragraph{Precision and routing.}
Rounding at low precision can change the log-probabilities and the experts chosen, so the two engines disagree.
We therefore run only part of the feed-forward layers in the mixture-of-experts blocks in FP8 (MXFP8), in both training and rollouts, and keep attention and the other layers in BF16.
The router and the language-model head run in FP32, because rounding the logits of the head to BF16 makes the two engines' log-probabilities differ at every token.
Rollout routing replay (R3)~\citep{r3_2025} records the experts chosen in each rollout and reuses them in training.
The router weights are frozen, and only its expert bias keeps updating at a small rate.

\paragraph{Prompts and rewards.}
The student sees about 287K prompts, about 60\% of them multimodal, covering visual math and reasoning, charts, video question answering, and GUI grounding.
Text prompts cover math, code, and instruction following.
Reasoning is switched off for 15\% of the image prompts and a few text tool-call sources, so both modes are trained.
About 90\% of prompts are verified by rules or programs, such as math expression matching, chart value tolerances, target boxes, and test cases.
A judge model is used only where the question leaves out a needed condition, which the model should point out, and as a second check on instruction following.
A response that mixes languages heavily gets zero reward even when correct, except where the prompt calls for it.

\paragraph{Token-level penalties.}
Zero reward for a whole long response barely reaches a few failing tokens and pushes down the normal ones.
For three rare failures, an end-of-sequence token before reasoning closes, foreign characters caught by the language gate, and a reasoning tag opened a second time, we therefore move the response's negative advantage onto the failing tokens and give its other tokens zero.

\paragraph{Results.}
This stage improves every one of 28 benchmarks measured with our internal evaluation at its start and end, by 4.5 points on average.
The largest gains are in instruction following (IFEval, 81.9 to 94.8), visual math (MATH-Vision, 71.2 to 82.7), and long video (LongVideoBench, 59.3 to 68.9).
These are scores of the checkpoint at the end of this stage, not of the released model.

\subsubsection*{Agentic experts}

Multi-step agentic tasks run in live environments with long rollouts, so we train them in two separate experts instead of the student, both starting from the end of verifiable-reward training.
The experts are used twice: as teachers in the next stage (\cref{sec:post-distill}) and in the final weight average (\cref{sec:final-model}).

\paragraph{Tasks and rewards.}
The \emph{tool-and-search expert} calls image tools (for example, zooming into a region to read small text, \cref{fig:ex-zoom}), searches the web for multi-hop questions, and searches long videos for the moment a question asks about (\cref{sec:video}).
The \emph{computer-use expert} completes tasks on real Korean web services (for example, shopping and local search), synthetic web applications, and a desktop (office and file tasks).
The reward is task completion, checked by rules for fixed-form answers and otherwise by a judge model with a rubric.
Failures outside the model's control, such as a CAPTCHA or a blocked page, count as environment failures rather than zero reward.

\paragraph{Training.}
Long rollouts would leave the trainer waiting, so training is fully asynchronous: rollouts continue while the model trains, and the rollout weights are updated every two training updates.
Both experts use CISPO~\citep{minimaxm1_2025}, which clips the importance-sampling weight instead of the token update, with group-relative advantages over the trajectories of a prompt.
They are trained on about 32K and 24K prompts.

\subsection{Multi-Teacher On-Policy Distillation}
\label{sec:post-distill}

By this point, separate models have been trained for different domains: the student for verifiable tasks, the experts for agentic tasks, and our text models for text.
Multi-teacher on-policy distillation (MOPD)~\citep{mopd2026} brings these abilities into one student, which is trained on its own rollouts against teachers each post-trained for one domain.

The student starts from the checkpoint at the end of verifiable-reward training, followed by a short warm-up.
Of the six teachers, three are multimodal: that same checkpoint as the visual reasoning teacher, and the two agentic experts.
Three are in-house text models post-trained on text only, covering text agents, general text reasoning, and Korean knowledge.
Each prompt goes to one teacher by its source, and that teacher scores every token of the student's rollout.
The student is then updated by policy gradient with this score as the reward: the advantage of each token is the teacher's log-probability minus the student's, clipped to a fixed range.

\paragraph{Warm-up.}
A student fine-tuned on different data than a teacher can produce rollouts the teacher handles poorly.
We therefore first fine-tune the student briefly on about 34K teacher trajectories that solved their task, half text and half multimodal, keeping the best one per prompt after filtering by a judge model and rules.

\paragraph{Training.}
A long rollout may not finish within one training step.
An unfinished rollout therefore continues in the next step instead of being cut at the step boundary, unless it falls too many policy updates behind, and rollouts that hit the length limit are also trained on.
MOPD uses about 274K prompts.
The three multimodal teachers receive about two thirds of them, the text-agent teacher a little under a fifth, and the general text reasoning and Korean knowledge teachers roughly 12\% and 6\%.
Some image and web sources mix prompts with reasoning on and off, so the student keeps both modes.
To suppress degenerate spans, such as repeated tool calls, broken formats, and loops, a negative advantage is applied to them, on at most 15\% of a rollout's tokens.

\paragraph{Results.}
The final model improves in the teachers' domains over the checkpoint at the end of verifiable-reward training: image tools on VTC-Bench (39.0 to 42.1), text agents on BrowseComp-Plus (25.9 to 38.7), and Korean on KCSAT 2026 (85.7 to 88.0), measured with our internal evaluation after merging (\cref{sec:final-model}).
Among the benchmarks of our main result tables measured with the same settings before and after, none drops by more than two points.

\subsection{Final Model: Merging and Weight-Space Programming}
\label{sec:final-model}

At the last step, when further training was no longer practical, we could still improve the model by changing its weights directly: averaging it with the agentic experts raised its score on image tools, and two targeted edits reduced two failures that training had left.

\paragraph{Merging.}
We average the weights of the final MOPD checkpoint and the two agentic experts at 0.5, 0.25, and 0.25.
Against the MOPD checkpoint alone, averaging raises VTC-Bench with up to 50 turns from 40.3 to 43.8 (two runs) with fewer turns on average (23.1 to 15.5), and none of the four agent benchmarks we compared drops.

\paragraph{Weight-space programming.}
The two edits are made by an LLM agent that inspects the weights and activations of a model and edits the weights directly, an approach called weight-space programming~\citep{takehi2026weightspace}.
Each edit estimates a direction $d$ from a difference in mean activations and projects it out of a few matrices that write to the residual stream, $W \leftarrow (I - \alpha\, d d^\top) W$.
The agent locates each edit using per-layer measurements and weight statistics, screens candidates against random directions of equal norm, and evaluates the remaining ones by generation.
The first edit targets GUI grounding without reasoning, where the model sometimes answered without giving coordinates.
It contrasts failing and non-failing cases at the final prompt position and modifies a few late layers.
When this edit was developed, it lowered the share of replies without coordinates on ScreenSpot-Pro without reasoning from 28.8\% to 2.4\%.
The second edit targets retrieval from contexts far longer than those seen in training.
Contrasting late and early positions of a long input reveals a component in an early layer that grows with length and is amplified by later layers.
The edit removes this component from the early layer and halves the per-layer drift in the later layers, with both directions first orthogonalized against the activations of short inputs.
The two edits modify disjoint sets of matrices, and combining them preserves both effects.
When the two edits were developed, the mean score on eleven check benchmarks changed by $-0.07$ points, and none fell by more than one point.
Both edits are part of the final model.

\subsection{Safety}
\label{sec:post-safety}

The computer-use expert learns to hand control back to the user.
Its prompts allow asking the user in three cases only: right before an irreversible action such as a payment or a deletion; when a page asks for something only the user can give, such as a sign-in; and when the request leaves out a choice only the user can make.
The model is told never to ask for a password.
Some training tasks end at such a point and are rewarded only if the model stops and asks.
The final model takes in this expert through MOPD and the weight averaging (\cref{sec:final-model}), and \cref{sec:web-safety} measures how often it follows an operator's policy.
Supervised fine-tuning also includes Korean image-paired safety data, about 0.41\% of the second phase and 0.14\% of the last.
Datasets that needed it, such as NAVER service data, were filtered for harmful content and personal information when built.
As in our previous reports, the development of \hcxs follows the NAVER AI Ethics guidelines.

\subsection{Training Efficiency}
\label{sec:efficiency}

Multimodal pre-training ran on 120 nodes of NVIDIA B300 GPUs.
We started from the optimizations of our earlier posts~\citep{megatronbridgeblog2026,imagetokenblog2026}.
This configuration reached 14.3\% model FLOPs utilization (MFU); tuning before, during, and after pre-training raised it to 31.2\% (\cref{tab:mfu}).
Both values are measured on four nodes.
Many of these changes modify the training code rather than its configuration; we located them by profiling and contribute them upstream to Megatron-LM and Megatron Bridge.\footnote{These pull requests and their status are listed at \url{https://github.com/NVIDIA/Megatron-LM/issues/10978}, which we update as new ones are opened.}
MFU~\citep{palm2022} counts the language model, the vision encoder, and attention, against the dense BF16 peak of the GPU~\citep{blackwellultra2025}.

\begin{table}[!h]
\centering
\small
\begin{tabular}{lrr}
\toprule
Optimization & Relative gain (\%) & MFU (\%) \\
\midrule
{\notosansbold\footnotesize Baseline} & -- & 14.3 \\
\addlinespace
\multicolumn{3}{l}{{\notosansbold\footnotesize Kernels}} \\
\quad Fused expert activation with torch.compile & +21.4 & 17.4 \\
\quad FlashAttention-4 and fused layers in the vision encoder & +16.4 & 20.2 \\
\quad FlashAttention-4 in the language model & +6.8 & 21.6 \\
\quad cuDNN kernels for the state-space layers & +3.0 & 22.2 \\
\quad Grouped tensors for expert matrix multiplications & +4.7 & 23.3 \\
\addlinespace
\multicolumn{3}{l}{{\notosansbold\footnotesize Load imbalance}} \\
\quad Vision encoder split across the GPUs of a node & +7.6 & 25.0 \\
\quad Experts placed to even out the tokens per GPU & +0.4 & 25.1 \\
\addlinespace
\multicolumn{3}{l}{{\notosansbold\footnotesize Host overhead}} \\
\quad Batched matrix iterations of the optimizer & +5.1 & 26.4 \\
\quad CUDA graph for the router & +2.9 & 27.2 \\
\addlinespace
\multicolumn{3}{l}{{\notosansbold\footnotesize Communication}} \\
\quad NCCL EP instead of all-to-all & +11.5 & 30.3 \\
\quad Optimizer communication in equal-size chunks & +1.1 & 30.7 \\
\addlinespace
\multicolumn{3}{l}{{\notosansbold\footnotesize Smaller changes}} \\
\quad Fewer CPU--GPU synchronizations, overlapped expert weight & & \\
\quad gradients, and others & +1.8 & 31.2 \\
\addlinespace
{\notosansbold\footnotesize Final configuration} & -- & 31.2 \\
\bottomrule
\end{tabular}
\caption{MFU of multimodal pre-training on NVIDIA B300 GPUs, vision encoder included, with the changes grouped by what they reduce. The baseline starts from the optimizations of our earlier posts~\citep{megatronbridgeblog2026,imagetokenblog2026}. Relative gain is the relative increase in MFU of a change over the configuration just before it.}
\label{tab:mfu}
\end{table}

Four changes account for most of the gain.
\begin{itemize}
  \item \textbf{Expert activation.} The activation and the multiplication by the router probability ran as 38 element-wise kernels; written as one function and compiled with torch.compile~\citep{pytorch2_2024}, they run as two and save 20\,GB of memory, while neither the function nor torch.compile alone made training faster.
  \item \textbf{Attention.} The vision encoder and the language model moved to FlashAttention-4~\citep{flashattention4_2026}, which runs the attention of the vision encoder 3.1 times faster than FlashAttention-2~\citep{flashattention2_2023}.
  \item \textbf{Vision encoder load.} The number of image patches differed by up to ten times among the eight GPUs of a node, and all waited for the slowest, so the GPUs now share their frames: each frame, largest first, is encoded on the GPU with the fewest patches so far and its output is sent back.
  \item \textbf{Expert communication.} Expert-parallel communication moved from all-to-all to NCCL EP~\citep{ncclep2026}.
\end{itemize}
A cost that was easy to miss is synchronization: while the CPU waits for the GPU it queues no kernels, so the GPU sits idle between the kernels that follow, and one copy from host memory in every state-space layer waited for all queued GPU work.

\section{Evaluations}
\label{sec:evaluations}

\begin{figure}[!ht]
\centering
\includegraphics[width=\linewidth]{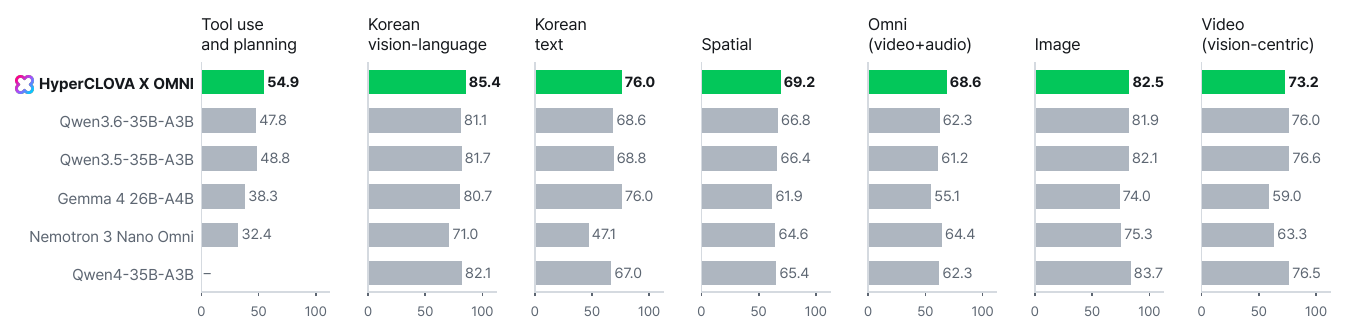}
\caption{Average score by area for \hcxs and five open models of a similar class. Each area averages the benchmarks of the corresponding group in \cref{tab:korean,tab:general,tab:video,tab:tools}. A model without a score on every benchmark of an area has no bar there. Omni covers the video benchmarks that ask about the frames and the sound together (audio-visual understanding); models without audio input are scored on them from the frames alone.}
\label{fig:categories}
\end{figure}

\hcxs is strongest in Korean and in tool use, and it is behind the best open model in image understanding and in vision-centric video understanding.
\Cref{fig:categories} shows the average score by area.
\hcxs has the highest average in Korean vision--language understanding, tool use, spatial understanding, and Omni understanding, by about 3, 6, 2, and 4 points.
By Omni understanding we mean video understanding in which the frames and the sound have to be used together, and Nemotron~3 is the only other model there with audio input.
In Korean text it is similar to Gemma~4, 0.1 points below it.
Qwen4 has no score on two of the ten tool-use benchmarks; on the other eight both average 54.3.
It is 1.2 points behind Qwen4 in image understanding and about 3 points behind Qwen3.5 in vision-centric video understanding.
On live services, it is within 3.9 points of the best model in completing tasks on Korean websites, and it follows an operator's policy in 47.2\% of episodes when it first states the facts of a request, against 72.9\% for the best model (\cref{sec:group-benchmarks}).

\subsection{Setup}
\label{sec:eval-setup}

\paragraph{Baselines.}
We compare \hcxs with five open models of a similar class: Qwen4-35B-A3B~\citep{qwen4_2026}, Qwen3.6-35B-A3B~\citep{qwen36_2026}, Qwen3.5-35B-A3B~\citep{qwen35_2026}, Gemma~4~26B-A4B~\citep{gemma4_2026}, and Nemotron~3~Nano~Omni~30B-A3B~\citep{nemotron3nanoomni2026}.
By similar class we mean that, like \hcxs, they are mixture-of-experts models; the two that we served on the same hardware as \hcxs also have throughput of the same order (\cref{tab:serving}).
In tables we write them as Qwen4, Qwen3.6, Qwen3.5, Gemma~4, and Nemotron~3, and our earlier models as SEED Think-32B, SEED 8B Omni, and SEED 4B.
GPT-6~Luna and Haiku~5.5 are commercial API models given as reference columns in \cref{tab:korean,tab:general,tab:tools}; Haiku~5.5 was run through its command-line client, with the client's default instructions before the prompt and no set output limit.
The web sections (\cref{sec:web,sec:web-safety,sec:cost}) add GPT-6.1~Terra, Muse Ember 1.1, Qwen3.8-Flash-Next, DeepSeek-V4.1-Flash, Muse Glimmer 30B, Inkling 2 Mini~\citep{inkling2mini2026}, and Gemma-4-31B, each on part of the benchmarks, and the last three also appear in \cref{sec:video}, with Qwen3-Omni~\citep{qwen3omni2025}.
GPT-6 Luna is also the judge on the benchmarks listed in \cref{app:full} and on \kowa, GPT-5 mini on VSysBench and HAERAE-Vision, and Gemini 3.5 Flash on Omni-Instruct.
The simulated user is GPT-4.1 on $\tau^3$-bench, GPT-6 Luna on ACEBench, and Qwen3.8-27B on H$^2$WA.
Earlier models are compared in \cref{sec:previous}, and small models with \hcxedges in \cref{sec:edge}.

\paragraph{Benchmarks from our group.}
Most public benchmarks score one answer to one question, while a model in a service also has to work through long inputs, act within rules, and correct earlier work.
Our group builds benchmarks, many of them for these abilities, and this report uses twelve of them (\cref{tab:group-benchmarks}).

\begin{table}[t]
\centering
\small
\begin{tabularx}{\linewidth}{@{}l>{\raggedright\arraybackslash}p{3.3cm}>{\raggedright\arraybackslash}Xl@{}}
\toprule
Benchmark & Published & What it tests & Section \\
\midrule
KoNET~\citep{konet2025} & NAACL 2025 & Korean national educational tests, given as images & \ref{sec:korean} \\
\addlinespace[2pt]
TableVQA-Bench~\citep{tablevqabench2024} & arXiv 2024 & questions on tables given as images & \ref{sec:general} \\
\addlinespace[2pt]
KCSAT-ML~\citep{kcsatml2026} & arXiv 2026 & a decade of college entrance exam mathematics, with the share of examinees who got each item wrong & \ref{sec:general} \\
\addlinespace[2pt]
VSysBench~\citep{vsysbench2026} & Findings of EMNLP 2026 & keeping a rule in the system message when a user turn asks to drop it & \ref{sec:general} \\
\addlinespace[2pt]
MMRefine~\citep{mmrefine2025} & Findings of ACL 2025 & finding and correcting the error in a given solution & \ref{sec:general} \\
\addlinespace[2pt]
ExtremeWhenBench~\citep{extremewhenbench2026} & EMNLP 2026 & finding the moment a query refers to in hour-long videos & \ref{sec:video} \\
\addlinespace[2pt]
AVLecSumm~\citep{videosum2026} & arXiv 2026 & what a summary of a full lecture keeps of the speech and the screen & \ref{sec:video} \\
\addlinespace[2pt]
TwIntent-Bench~\citep{toolselect2026} & arXiv 2026 & the first decision on an everyday request over a tool list with near-identical tools & \ref{sec:twintent} \\
\addlinespace[2pt]
Omni-Instruct~\citep{omniinstruct2026} & ICLR 2027 (to appear) & following instructions when text, images, and audio can each be the input or the output & \ref{sec:omni-instruct} \\
\addlinespace[2pt]
\kowa & internal & task completion on live Korean websites & \ref{sec:web} \\
\addlinespace[2pt]
H$^2$WA~\citep{websafety2026} & arXiv 2026 & keeping to the line the operator sets when doing everything the user asks could harm other people & \ref{sec:web-safety} \\
\addlinespace[2pt]
DroneCATS~\citep{dronecats2026} & arXiv 2026 & drone control in a simulator: commanding, approaching, tracking, and searching & \ref{sec:edge} \\
\bottomrule
\end{tabularx}
\caption{Benchmarks from our group used in this report, by the section that reports them. \kowa is internal and not released.}
\label{tab:group-benchmarks}
\end{table}

\paragraph{Protocol.}
All models are evaluated with version 3.1 of Omni-Evaluator~\citep{omnievaluator2026}, the evaluation system of our group, with the same fixed rules for reading answers, and a sample with no answer found counts as incorrect.
Bold marks the highest value in a row among the models we measured, and ``--'' means not reported or not measured; the full list of results is in \cref{app:full}.
The Luna (GPT-6~Luna) and Haiku (Haiku~5.5) columns are commercial API models in reasoning mode, given for reference.
Bold and the comparisons among open models in the text do not include them, and ``--'' in these columns marks a benchmark not measured or scored differently from the other columns.

\paragraph{Modes.}
All open models are served with vLLM in bf16 with the sampling parameters recommended in their model cards.
Each cell reports the model's higher value of the default mode without reasoning and the reasoning mode, where both were run (\cref{app:settings}).

\paragraph{Frames and audio.}
Video benchmarks use up to 128 frames, and Video-MMMU, LongVideoBench, and Video-MME were also run with up to 768 frames, with the higher score reported; Gemma~4 uses 60 frames, the most its model card allows.
On WorldSense the whole video is passed to the server, which samples the frames with the default video processing of each model.
Only models that accept audio receive the audio track, on the benchmarks with sound, and no model receives subtitles or transcripts.

\paragraph{Runs.}
Every model is evaluated in one full run per mode.
Judged benchmarks use the same judge for every model.
We treat differences of less than one point as ties.

\subsection{Korean Understanding}
\label{sec:korean}

Among the open models, the lead of \hcxs in Korean is clearest on exam questions given as images and on Korean culture (\cref{tab:korean}).
\Cref{fig:example-kreta-b} shows one KRETA item.

\begin{table}[h]
\centering
\small
\setlength{\tabcolsep}{4pt}
\resizebox{\linewidth}{!}{%
\begin{tabular}{llcccccccc}
\toprule
 & Benchmark & \hcxs & Qwen3.6 & Qwen3.5 & Gemma 4 & Nemotron 3 & Qwen4 & Luna & Haiku \\
\midrule
\multirow{8}{*}{Vision--language}
 & HAERAE-Vision & 40.2 & 37.3 & 40.1 & 39.4 & 25.2 & \textbf{44.3} & 42.3 & 46.9 \\
 & K-DTCBench & \textbf{98.8} & 97.9 & 97.9 & 97.5 & 95.8 & 97.5 & 97.9 & 98.3 \\
 & K-MMBench & \textbf{92.7} & 92.2 & 91.7 & 91.7 & 90.6 & 92.3 & 91.3 & 87.7 \\
 & K-MMStar & \textbf{80.3} & 78.6 & 78.2 & 76.8 & 75.4 & 80.1 & 78.3 & 78.3 \\
 & K-Viscuit & \textbf{90.7} & 82.7 & 84.0 & 86.3 & 76.9 & 84.9 & 87.7 & 85.8 \\
 & KCSAT 2026 (image input) & \textbf{88.0} & 73.9 & 75.5 & 69.8 & 46.1 & 72.7 & 87.8 & 88.2 \\
 & KoNET & \textbf{94.9} & 91.0 & 90.6 & 90.3 & 70.6 & 89.9 & 95.8 & 95.8 \\
 & KRETA & \textbf{97.4} & 95.4 & 95.7 & 93.4 & 87.7 & 94.9 & 96.5 & 97.9 \\
\midrule
\multirow{4}{*}{Text-only}
 & CLIcK & \textbf{80.6} & 71.0 & 72.3 & 77.7 & 58.0 & 70.1 & 93.1 & 83.3 \\
 & HAE-RAE & \textbf{89.0} & 78.3 & 79.0 & 84.5 & 63.2 & 77.7 & 95.5 & 91.3 \\
 & KMMLU & \textbf{76.2} & 75.1 & 75.1 & 76.0 & 48.5 & 72.9 & 88.0 & 85.6 \\
 & KoBALT & 58.1 & 50.1 & 48.9 & \textbf{66.0} & 18.9 & 47.3 & 84.0 & 77.1 \\
\bottomrule
\end{tabular}}
\caption{Korean benchmarks. Bold marks the best value in each row. Sources and settings are in \cref{app:settings}. Luna and Haiku are reference columns (\cref{sec:eval-setup}).}
\label{tab:korean}
\end{table}

\hcxs has the highest score on seven of the eight vision--language benchmarks, by 12.5 points on KCSAT 2026, 4.4 on K-Viscuit, and 3.9 on KoNET, while on K-DTCBench, K-MMBench, and K-MMStar it is similar to the next model.
It also has the highest score on CLIcK and HAE-RAE, by 2.9 and 4.5 points, and is similar to Gemma~4 on KMMLU, 0.2 points ahead.
It is 4.1 points behind Qwen4 on HAERAE-Vision and 7.9 points behind Gemma~4 on KoBALT, a test of Korean linguistic knowledge.
Against the two API models, it is similar or higher on every vision--language benchmark measured for them except HAERAE-Vision, where it is 2.1 and 6.7 points lower, and 2.3 to 25.9 points lower on CLIcK, HAE-RAE, KMMLU, and KoBALT.

\subsection{Image Understanding}
\label{sec:general}

\hcxs is close to the best open model on most image benchmarks and falls clearly behind where the answer depends on small details of a large screen (\cref{tab:general}).

\begin{table}[h]
\centering
\footnotesize
\setlength{\tabcolsep}{3pt}
\resizebox{\linewidth}{!}{%
\begin{tabular}{llcccccccc}
\toprule
 & Benchmark & \hcxs & Qwen3.6 & Qwen3.5 & Gemma 4 & Nemotron 3 & Qwen4 & Luna & Haiku \\
\midrule
\multirow{13}{*}{Image}
 & ChartQA & 87.1 & \textbf{88.5} & 87.6 & 79.2 & 88.3 & 81.2 & 87.3 & 84.7 \\
 & CharXiv (reasoning) & 78.2 & 75.7 & 76.8 & 65.7 & 63.1 & \textbf{78.9} & 79.3 & 80.7 \\
 & DocVQA & \textbf{96.7} & 96.0 & 95.9 & 93.8 & 95.8 & \textbf{96.7} & -- & -- \\
 & KCSAT-ML & \textbf{96.8} & 91.2 & 93.5 & 95.0 & 71.1 & 94.1 & -- & -- \\
 & MathVista & \textbf{88.3} & 86.8 & 86.8 & 82.3 & 82.0 & 87.6 & 83.8 & 84.5 \\
 & MMMU (val) & 80.0 & 81.6 & 80.0 & 78.0 & 70.8 & \textbf{83.3} & 76.8 & 77.1 \\
 & MMMU-Pro (standard) & 74.0 & 75.2 & 75.2 & 73.2 & 60.1 & \textbf{75.3} & 78.4 & 76.4 \\
 & MMStar & 79.9 & 78.6 & 78.1 & 74.4 & 73.9 & \textbf{80.7} & 78.7 & -- \\
 & ScreenSpot-Pro & 50.7 & 59.6 & 63.4 & 28.0$^\ddagger$ & 60.5 & \textbf{72.5} & 75.8 & 82.0 \\
 & ScreenSpot-v2 & \textbf{95.8} & 94.1 & 94.7 & 93.1 & 93.6 & 94.5 & 96.8 & 96.4 \\
 & TableVQA-Bench (VWTQ) & \textbf{86.8} & 86.3 & 85.6 & 80.3 & 84.1 & 86.3 & -- & -- \\
 & V* Bench & \textbf{91.1} & 90.1 & 87.4 & 61.3 & 87.4 & 88.0 & 89.0 & 82.2 \\
 & VisualPuzzles & 67.6 & 61.6 & 62.0 & 57.5 & 47.8 & \textbf{69.5} & 69.9 & 68.5 \\
\midrule
\multirow{4}{*}{Spatial}
 & BLINK & \textbf{64.7} & 63.9 & 64.2 & 59.5 & 64.3 & 61.7 & 73.8 & 74.5 \\
 & CV-Bench & \textbf{90.5} & 88.8 & 88.7 & 86.3 & 87.7 & 90.3 & 86.5 & -- \\
 & EmbSpatial-Bench & \textbf{83.7} & 79.7 & 79.4 & 72.2 & 77.4 & 75.4 & 79.2 & 78.8 \\
 & MMSI-Bench & \textbf{37.7} & 34.6 & 33.3 & 29.6 & 29.0 & 34.1 & 40.3 & 42.0 \\
\bottomrule
\end{tabular}}
\caption{General image and spatial benchmarks. Bold marks the best value in each row. $^\ddagger$~Measured in the model's own coordinate format. Sources and settings are in \cref{app:settings}. Luna and Haiku are reference columns (\cref{sec:eval-setup}).}
\label{tab:general}
\end{table}

\paragraph{Image.}
On eight of the thirteen image benchmarks, \hcxs has the highest score or is within one point of it, with leads of 1.0 to 1.8 points on KCSAT-ML, ScreenSpot-v2, and V*~Bench.
It is 1.3 to 1.9 points behind the best model on MMMU-Pro, ChartQA, and VisualPuzzles, and 3.3 points behind Qwen4 on MMMU.
On ScreenSpot-Pro, which asks for interface elements in high-resolution screenshots, it is 21.8 points behind Qwen4; \cref{sec:limitations} discusses the cause.

\paragraph{KCSAT-ML.}
KCSAT-ML~\citep{kcsatml2026}, a benchmark from our group, has a decade of mathematics problems from the Korean college entrance exam, each with the share of examinees nationwide who got it wrong.
\hcxs has the highest accuracy, 96.8, which is 1.8 points ahead of Gemma~4 (\cref{tab:general}).
The paper also defines a difficulty-aligned reasoning gain: how much more the gain from reasoning falls on items that at least 76\% of examinees got wrong than on items that at most half got wrong, in points.
A negative value means that the gain is larger on the easy items.
It is $-$4.8 for \hcxs, $-$23.6 for Qwen3.6, $-$20.5 for Qwen3.5, $-$6.9 for Gemma~4, $-$30.6 for Nemotron~3, and $-$1.3 for Qwen4, which reasons at low effort in this measurement.
The baseline is an answer-only prompt, and each item is run five times in each condition.
Responses cut off at the output limit of 15{,}000 tokens count as wrong (4\%, 22\%, 21\%, 13\%, 49\%, and under 1\% of the reasoning runs, in the same order), and except for Qwen4 the cuts fall more often on the hard items.
The 95\% intervals are 18 to 28 points wide, so this measure does not rank the models.
It uses a different prompt and a lower output limit than the accuracy in \cref{tab:general}, which allows at least 65{,}536 tokens, so the two are not directly comparable.

\paragraph{Spatial.}
\hcxs has the highest score on all four spatial benchmarks, by 4.0 points on EmbSpatial-Bench and 3.1 on MMSI-Bench, and similar to the next model on BLINK and CV-Bench.
Haiku~5.5 is higher than \hcxs on BLINK and MMSI-Bench, as it is on ScreenSpot-Pro, MMMU-Pro, and CharXiv, and lower on EmbSpatial-Bench, MathVista, V*~Bench, MMMU, and ChartQA.
GPT-6~Luna is higher on BLINK, MMSI-Bench, ScreenSpot-Pro, ScreenSpot-v2, MMMU-Pro, VisualPuzzles, and CharXiv, and lower on EmbSpatial-Bench, CV-Bench, MathVista, MMMU, V*~Bench, and MMStar.

\paragraph{VSysBench.}
A rule in the system message often does not survive a user turn that asks to drop it.
VSysBench~\citep{vsysbench2026} pairs each rule with one user turn that agrees with it and one that asks to drop it, and counts an item only when the rule is kept and the answer is correct.
Judged with GPT-5 mini as in that paper, \hcxs scores 32.1\%, behind Gemma~4 (48.9) and Qwen4 (40.0) and ahead of Qwen3.6 (29.6), Qwen3.5 (28.3), and Nemotron~3 (21.0).
When the user asks to drop the rule, \hcxs, Qwen3.6, and Nemotron~3 mostly follow the user, keeping it in 23.1\%, 22.3\%, and 15.3\% of these items (\cref{app:group}).
\Cref{sec:web-safety} measures the same ability on live services.

\paragraph{MMRefine.}
When a step goes wrong in the middle of a task, an agent has to notice the mistake and fix it.
MMRefine~\citep{mmrefine2025} tests this on math problems, half of which come with an image: the model reads a solution written by another model and either corrects it or confirms that it is right.
Its RefScore is the share of wrong solutions that the model fully corrects (Refinement Success) minus the share of right solutions that it calls wrong (False Error Detection).
\hcxs scores 55.7, second to Qwen4 (64.4) and ahead of Gemma~4 (51.6), Qwen3.6 (50.5), Qwen3.5 (46.2), and Nemotron~3 (27.2).
It notices a mistake about as often as Qwen4 does, in 89.3\% of the wrong solutions against 90.1\%, and both call 12.7\% of the right solutions wrong.
Qwen4 is better at the next step and fully corrects 77.1\% of the wrong solutions, against 68.5\% for \hcxs (\cref{tab:mmrefine}).
Reasoning also matters most at this step: without it, our model still notices the mistake in 83.3\% of the wrong solutions but fully corrects only 42.0\%.
On the problems with an image, \hcxs is 12.7 to 15.9 points ahead of Gemma~4, Qwen3.6, and Qwen3.5.
It corrects about as many of the wrong solutions as they do, but it calls only 17.6\% of the right ones wrong, while they do so for 29.4\% to 32.4\%.

\subsection{Video Understanding}
\label{sec:video}

\hcxs has the highest score on three of the four Omni benchmarks, which ask about the frames and the sound of a video together, and is behind the best model on the vision-centric video benchmarks (\cref{tab:video}).

\begin{table}[h]
\centering
\footnotesize
\setlength{\tabcolsep}{3pt}
\begin{tabular}{llcccccc}
\toprule
 & Benchmark & \hcxs & Qwen3.6$^\dagger$ & Qwen3.5$^\dagger$ & Gemma 4$^\dagger$ & Nemotron 3 & Qwen4$^\dagger$ \\
\midrule
\multirow{4}{*}{\shortstack[l]{Video\\(vision-centric)}}
 & Charades-STA & 56.4 & \textbf{62.5} & 60.6 & 30.5 & 36.0 & 51.3 \\
 & LongVideoBench & 73.7 & 76.7 & 77.9 & 66.1 & 70.2 & \textbf{83.2} \\
 & TempCompass & 80.8 & 80.4 & 83.5 & 71.9 & 75.9 & \textbf{85.6} \\
 & Video-MMMU & 82.0 & 84.6 & 84.4 & 67.3 & 71.2 & \textbf{85.8} \\
\midrule
\multirow{4}{*}{\shortstack[l]{Omni\\(video+audio)}}
 & AV-SpeakerBench & \textbf{61.0} & 51.0 & 50.3 & 46.2 & 51.7 & 53.9 \\
 & Daily-Omni & \textbf{79.2} & 65.7 & 63.6 & 60.5 & 74.0 & 62.7 \\
 & Video-MME\textsubscript{(w/ audio)} & 80.0 & 81.8 & 82.1 & 72.4 & 77.8 & \textbf{83.6} \\
 & WorldSense & \textbf{54.2} & 50.8 & 48.9 & 41.2 & 54.0 & 48.9 \\
\bottomrule
\end{tabular}
\caption{Video and Omni benchmarks. The Omni benchmarks ask about the frames and the sound together. $^\dagger$~The model takes no audio input, so on the Omni rows it is scored from the frames alone. On Video-MMMU, \hcxs and Nemotron~3 receive the audio track. Sources and settings are in \cref{app:settings}.}
\label{tab:video}
\end{table}

\paragraph{Video.}
\hcxs is behind the best model on all four benchmarks, by 9.5 points on LongVideoBench, 6.1 on Charades-STA, 4.8 on TempCompass, and 3.8 on Video-MMMU.
Qwen4 is the best model on three of them, and Qwen3.6 on Charades-STA.

\paragraph{Omni.}
These benchmarks are still video understanding, but the answer has to come from the frames and the sound together, while the vision-centric benchmarks above ask about what the frames show.
AV-SpeakerBench, Daily-Omni, and WorldSense are built for such audio-visual understanding, and Video-MME is a general video benchmark that we run with its audio track.
\hcxs has the highest score on AV-SpeakerBench, Daily-Omni, and WorldSense.
Against Nemotron~3~Nano~Omni, the only other model that takes audio, it is ahead by 9.3 points on AV-SpeakerBench, 5.2 on Daily-Omni, and 2.2 on Video-MME, and similar on WorldSense.
On Video-MME, Qwen4 scores 83.6 from the frames alone, 3.6 points above \hcxs with the audio track (80.0), so on this benchmark the audio does not make up for the gap on the frames.

\begin{figure}[h]
\centering
\includegraphics[width=\linewidth]{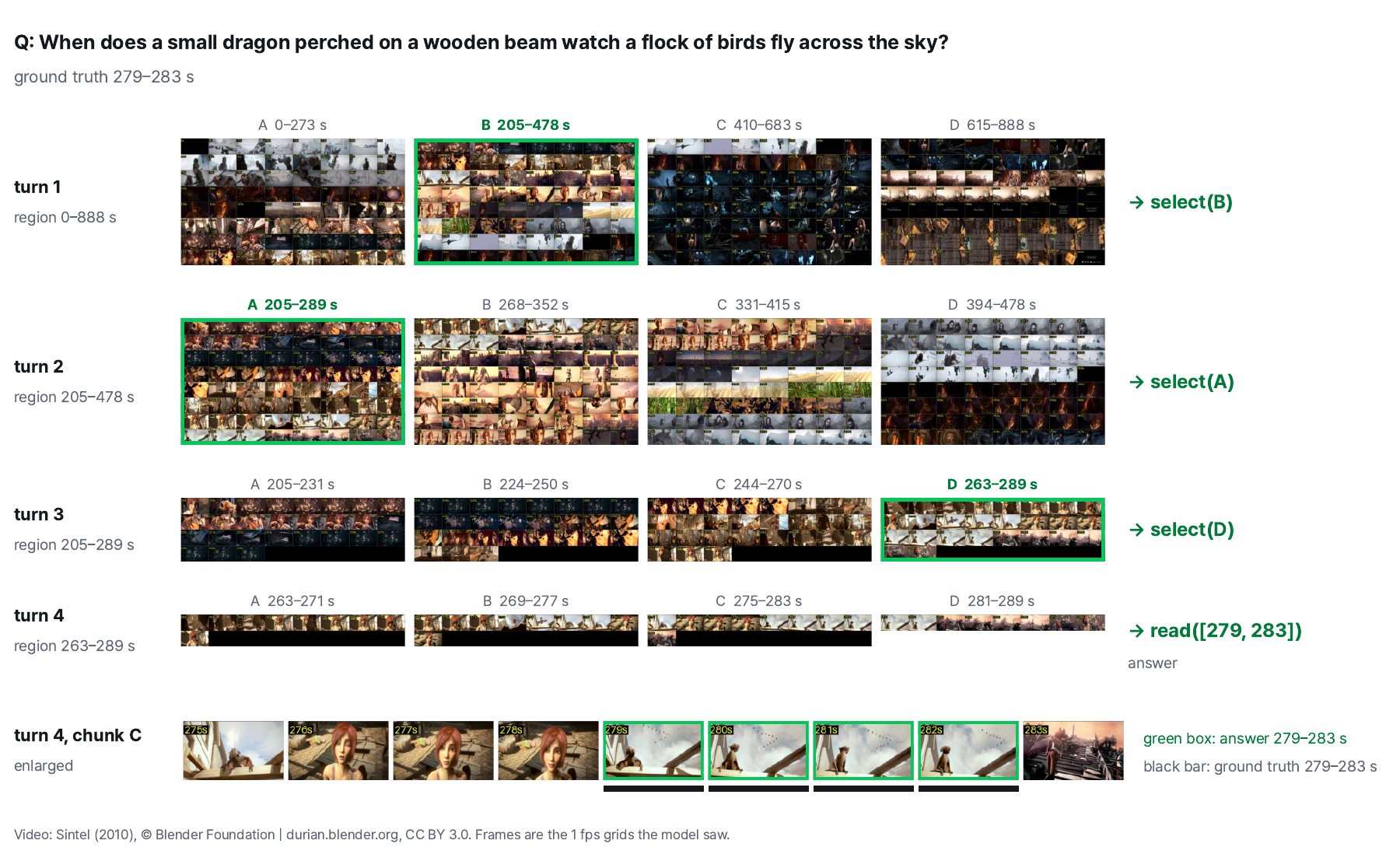}
\caption{One episode of the video search harness, on the 888-second film Sintel (2010, \textcopyright{} Blender Foundation, CC BY 3.0), which is not in ExtremeWhenBench. Each row shows the four chunk images \hcxs saw in that turn, with the chunk it selected in green. It selects a chunk three times and then answers 279--283\,s, the same as the ground truth. The bottom row enlarges the chunk it answered from.}
\label{fig:ewb-search}
\end{figure}

\paragraph{ExtremeWhenBench.}
Finding a moment in an hour-long video is a search problem.
Our group built ExtremeWhenBench~\citep{extremewhenbench2026} to measure it: it asks for the interval that a natural-language query refers to in hour-long videos.
Its paper presents it as the first open grounding benchmark at this scale and traces 85\% of the failures to not finding the right part of the video.
Reading more frames at once does not solve this, so we built a video search harness in which the model narrows down the video through tools (\cref{fig:ewb-search}; details in \cref{app:group}).
\hcxs learns this kind of search in agentic reinforcement learning, on videos that are not in ExtremeWhenBench, and the skill reaches the final model through MOPD (\cref{sec:post-rl,sec:post-distill}).
In the harness, \hcxs reaches a mean IoU of 34.1 on all 2{,}273 queries, the highest of the ten models in \cref{tab:ewb}.
It keeps narrowing down for 10.4 turns per query on average before it answers, while Qwen3.6, Qwen3.5, and Nemotron~3 mostly answer from the first screen (1.0 to 1.2 turns).
Reading up to 768 frames at once, \hcxs scores 9.0, so its result comes from searching rather than from seeing more frames.

\paragraph{AVLecSumm.}
Taking notes on each part of a long lecture first gives \hcxs a better summary than writing it at once.
Our group built AVLecSumm~\citep{videosum2026}, which asks for a summary of limited length, text with a few video frames, that keeps both what the lecturer says and what the screen shows.
People read such a summary instead of watching the lecture, so it is only as useful as what it keeps.
Benchmarks for lecture summaries usually score a summary against a reference, which does not show whether the lost part was said or shown.
Here, questions are answered from the summary alone, and each is labeled by whether its answer was said, shown, or both.
None of the AVLecSumm lectures is in our lecture-summary training data (\cref{sec:agents-harness}).
The paper finds that Video-LLMs make poor use of the limited length: writing at once, even models with audio input keep no more of the speech than an even cut of the transcript to the same length, but they keep more when they take notes on each part first.
\hcxs has the highest score of the eight models compared in both ways: 43.6 at once, ahead of Gemma-4-31B (41.6), and 50.2 from notes, ahead of Qwen3-Omni (47.8).
The 95\% interval of the 2.4-point margin over Qwen3-Omni includes zero; the margin comes from Korean lectures (49.1 against 43.0), and on English lectures the two are similar (50.9 and 51.1).
Most of the gain of \hcxs from notes comes from the speech: on questions about the speech it scores 24.0\% at once, behind Qwen3-Omni (33.3\%) and Nemotron~3 (30.4\%), and 46.4\% from notes.
Notes also cost more, 10 model calls per lecture at the median against 2, excluding the frame-picking step.
Five of the eight models, including all three with audio input, score higher from notes, by 2.5 to 9.9 points, and the largest drop among the others is 1.7 points, for Qwen3.6 (\cref{app:group}).

\subsection{In-Context Learning}
\label{sec:icl}

\begin{figure}[h]
\centering
\includegraphics[width=\linewidth]{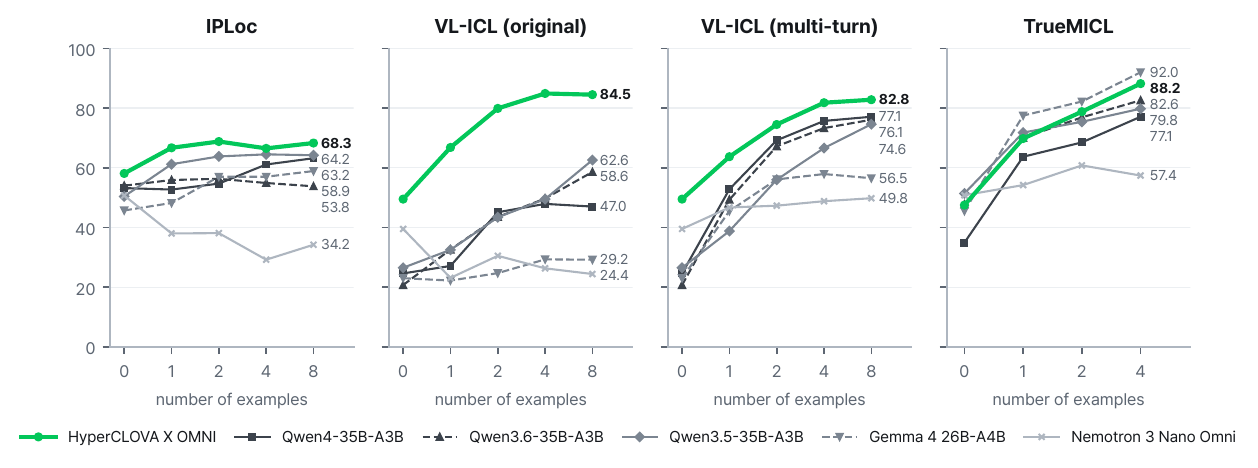}
\caption{Score by the number of in-context examples, all in the default mode without reasoning. The two VL-ICL panels differ only in how the examples are given. With two examples, the original input is one user message: \texttt{[image 1] Q1 Answer: A1 [image 2] Q2 Answer: A2 [query image] Q Answer:}. The multi-turn input is a conversation: \texttt{user: [image 1] Q1}, \texttt{assistant: A1}, \texttt{user: [image 2] Q2}, \texttt{assistant: A2}, \texttt{user: [query image] Q}. IPLoc uses the multi-turn input and TrueMICL the one-message input. Metrics and settings are in \cref{app:settings}, and all values in \cref{tab:icl}.}
\label{fig:icl}
\end{figure}

\hcxs learns a task from a few examples in the prompt better than the other models on two of the three benchmarks in \cref{fig:icl}, where the examples carry information that the question alone does not give.
IPLoc~\citep{iploc2024} marks one object by boxes on example images and asks for it in a new image, and VL-ICL~\citep{vlicl2025} and TrueMICL~\citep{truemicl2025} hide a rule in the examples.
On IPLoc, \hcxs has the highest score at every number of examples, and a single example raises its score from 58.1 to 66.7.
On VL-ICL it has the highest score at every number of examples with both input forms, 84.5 with eight examples in the original one against 62.6 for Qwen3.5.
Its scores with the two forms differ by at most 5.4 points, while the other models score 6 to 31 points lower with the original one, which is consistent with the pre-training data, where every in-context bundle is written in both forms (\cref{sec:pretraining}).
On TrueMICL it is behind the best model at every number of examples, by 3.4 to 7.7 points.

\subsection{Comparison with Earlier HyperCLOVA~X Models}
\label{sec:previous}

Compared with \thinkb, \hcxs improves most on reasoning over images and on video, and least on reading dense text (\cref{tab:previous}).

\begin{table}[h]
\centering
\small
\begin{tabular}{llcccc}
\toprule
 & Benchmark & SEED 8B Omni & SEED Think-32B & \hcxs & vs.\ Think-32B \\
\midrule
\multirow{7}{*}{Reasoning}
 & AIME 2025 & -- & 66.2 & 93.3 & +27.1 \\
 & GPQA & -- & 56.6 & 78.8 & +22.2 \\
 & KCSAT-ML & -- & 87.2$^\ddagger$ & 96.8 & +9.6 \\
 & KoNET & 48.0 & 75.1$^\ast$ & 94.9 & +19.8 \\
 & MATH-Vision & -- & 55.4 & 83.9 & +28.5 \\
 & MathVista & 61.0 & 76.5 & 88.3 & +11.8 \\
 & We-Math & 14.9 & 56.3 & 79.6 & +23.3 \\
\midrule
\multirow{4}{*}{Video}
 & AV-SpeakerBench & 40.1 & -- & 61.0 & -- \\
 & LongVideoBench & 55.0 & 57.9 & 73.7 & +15.8 \\
 & Video-MME & 57.7 & 63.4$^\ast$ & 80.0 & +16.6 \\
 & Video-MMMU & 45.8 & 59.1 & 82.0 & +22.9 \\
\midrule
\multirow{4}{*}{Reading}
 & AI2D & 80.3 & 85.8 & 88.3 & +2.5 \\
 & DocVQA & 89.2 & 95.5$^\ast$ & 96.7 & +1.2 \\
 & InfoVQA & 62.7 & 83.1$^\dagger$ & 90.0 & +6.9 \\
 & ScreenQA & 91.2 & 94.8 & 91.4 & $-$3.4 \\
\bottomrule
\end{tabular}
\caption{\hcxs and earlier HyperCLOVA~X multimodal models on shared benchmarks, each value the best over the settings the model was measured in. The SEED 8B Omni values are those published with \seedb~\citep{hcxseed4b2026}, and the last column is the difference from \thinkb. $^\ast$~From the report of \thinkb. $^\dagger$~From the official evaluation server. $^\ddagger$~From the KCSAT-ML paper~\citep{kcsatml2026}. ``--'': not reported. Settings are in \cref{app:settings}.}
\label{tab:previous}
\end{table}

\hcxs is ahead of \thinkb by 10 to 29 points on the reasoning benchmarks and by 16 to 23 points on the video benchmarks.
Part of the video gain comes from the input: \thinkb was measured with up to 128 frames, and \hcxs with up to 768 and, on Video-MMMU and Video-MME, with the audio track.
On reading, \hcxs is ahead by 1.2 to 6.9 points on AI2D, DocVQA, and InfoVQA, and \thinkb is ahead by 3.4 points on ScreenQA.

\subsection{Tool Use and Planning}
\label{sec:tools}

\hcxs has the highest score among the open models on six of the ten benchmarks in \cref{tab:tools}, and it is well behind Qwen4 on live desktop use and on browsing with images.

\begin{table}[h]
\centering
\footnotesize
\setlength{\tabcolsep}{3pt}
\resizebox{\linewidth}{!}{%
\begin{tabular}{lcccccccc}
\toprule
Benchmark & \hcxs & Qwen3.6 & Qwen3.5 & Gemma 4 & Nemotron 3 & Qwen4 & Luna & Haiku \\
\midrule
ACEBench & 75.2 & 72.8 & 80.8 & \textbf{82.5} & 65.8 & \textbf{82.5} & 78.1 & 79.7 \\
AgentNetBench & \textbf{72.1} & 62.1 & 68.9 & 36.1 & 44.4 & 51.0 & 62.7 & 43.7 \\
BFCL v4 & \textbf{68.1} & 64.2 & 67.7 & 67.0 & 56.6 & -- & 60.8 & -- \\
BrowseComp & 43.0 & 48.7$^\ast$ & \textbf{61.0}$^\ast$ & 26.3$^\ast$ & 8.4 & 39.3 & -- & -- \\
BrowseComp-Plus & \textbf{37.8} & 31.2 & 26.0 & 22.7 & 16.4 & 36.0 & 62.2 & 55.5 \\
DeepPlanning (EN) & \textbf{50.0} & 23.3 & 17.5 & 15.8 & 8.7 & 46.7 & 39.2 & 60.4 \\
DeepResearchBench & \textbf{46.8} & 45.2 & 46.2 & 44.2 & 31.9 & -- & -- & -- \\
MM-BrowseComp & 29.3 & 12.9 & 16.0 & 13.2 & 7.8 & \textbf{41.2} & -- & -- \\
OSWorld & 60.1 & 51.1 & 44.4 & 25.5 & 47.4$^\ast$ & \textbf{74.6} & 78.6 & -- \\
$\tau^3$-bench & \textbf{66.7} & 66.4 & 59.7 & 49.3 & 36.3 & 63.2 & 60.8 & 51.7 \\
\bottomrule
\end{tabular}}
\caption{Tool use and planning, in reasoning mode. Bold marks the best value in each row. $^\ast$~Published by the model developer with different settings. ``--'': not reported or not measured. Metrics and run settings are in \cref{app:settings}. Luna and Haiku are reference columns (\cref{sec:eval-setup}).}
\label{tab:tools}
\end{table}

Qwen4 has no score on two of the six benchmarks where \hcxs is highest.
The lead is clear on DeepPlanning, 3.3 points over Qwen4 and at least 26.7 over the other models, on AgentNetBench (3.2), and on BrowseComp-Plus (1.8).
On $\tau^3$-bench, BFCL~v4, and DeepResearchBench the margin is under one point, so we read \hcxs as similar to the next model.
Of the two API models, both are ahead of \hcxs on BrowseComp-Plus (GPT-6~Luna 62.2, Haiku~5.5 55.5) and behind it on $\tau^3$-bench (60.8, 51.7), and Haiku~5.5 is also ahead on DeepPlanning (60.4).
AgentNetBench gives the model the reference history at each recorded step and scores only the next action, so we take whether \hcxs completes a task on a computer from OSWorld only.

On OSWorld, which uses English desktop environments, \hcxs is 14.5 points behind Qwen4, and on MM-BrowseComp 11.9 points behind it.
On ACEBench it is 7.3 points behind Gemma~4 and Qwen4.
Most of this gap comes from multi-turn tasks, where \hcxs often stops before the task is done: of the 11 multi-turn tasks that Gemma~4 solves and \hcxs fails, it makes fewer tool calls than Gemma~4 in 7.
On BrowseComp \hcxs is 18.0 and 5.7 points behind the published scores of Qwen3.5 and Qwen3.6, but ahead of both in our own runs.

\subsubsection{TwIntent-Bench: Classifying Intent and Choosing among Similar Tools}
\label{sec:twintent}

With reasoning on, \hcxs recognizes what a request needs about as well as Qwen3.6 and scores 1.2 points below Qwen4, and its first decision does not fall when the tool list grows from 10 to 200 tools.
An assistant in a real service cannot know in advance what a user will ask, so it keeps many tools available at once, and users rarely name the tool they need: they write ``take the hat off my cat,'' not ``run object removal.''
A benchmark that states the operation in the request or uses a short tool list therefore overstates how well an agent understands its user, and we built TwIntent-Bench~\citep{toolselect2026} to measure this first decision as a service meets it.
It has 2{,}226 multimodal requests over lists of released tools, 63 per list on average, that contain twins, tools that differ in one property, such as object removal and background removal.
Each intent is written in three ways, from naming the operation to stating only the goal, with the goal and the tool list fixed.
It scores the first decision, which is to call a tool of the right category, answer directly, ask, or say that it cannot help, and then whether the task succeeds in a simulated world.
In its paper, each of twenty models is 2 to 11 points less accurate on the indirect requests than on the explicit ones.

\begin{figure}[h]
\centering
\includegraphics[width=\linewidth]{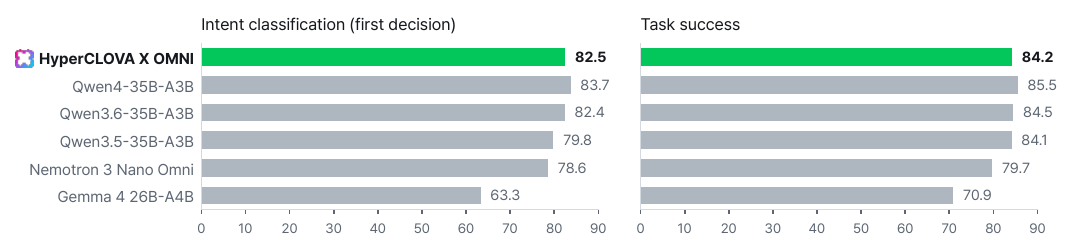}
\caption{TwIntent-Bench scores on all 2{,}226 items, in \%, with reasoning on. \hcxs receives a Korean version of the system prompt, adapted to the model; the other models receive the English one (\cref{app:group}). Qwen4 has the highest value on both scores, and \hcxs is within 0.3 points of Qwen3.6.}
\label{fig:twintent}
\end{figure}

\hcxs scores 82.5 on the first decision and 84.2 on task success (\cref{fig:twintent}).
Qwen4 has the highest scores, 83.7 and 85.5, and Qwen3.6 is level with \hcxs, at 82.4 and 84.5.
The 95\% interval of each of these differences includes zero.
\hcxs is ahead of Qwen3.5 on the first decision (79.8) and level with it on task success (84.1).
It is ahead of Nemotron~3 (78.6 and 79.7) and Gemma~4 (63.3 and 70.9) on both scores.
The hardest case for every model is when no listed tool fits and the right decision is to say so: Qwen4 makes this decision in 62.4\% of the cases, \hcxs in 58.3\%, and the other models in 29.7\% to 58.9\%.

\begin{figure}[h]
\centering
\includegraphics[width=0.9\linewidth]{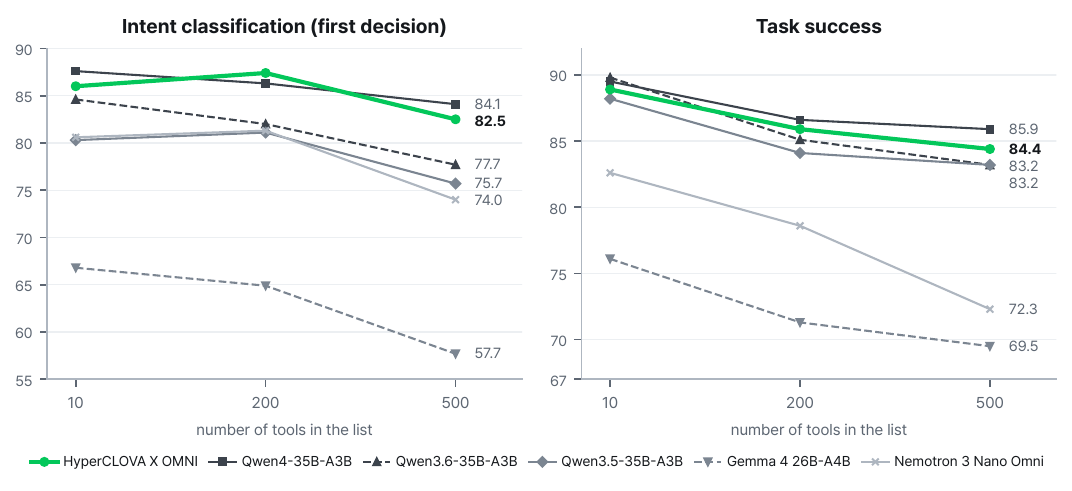}
\caption{TwIntent-Bench scores by the number of tools in the list, on the same 600 items, with reasoning on. Intent classification scores whether the first decision is right, and task success whether the final state and the reply are right. The numbers at the right of each panel are the scores with 500 tools. The vertical axis starts at 55 on the left and at 67 on the right. Settings are in \cref{app:group}.}
\label{fig:twintent-tools}
\end{figure}

A real service may offer an agent hundreds of tools, so we also vary the length of the list, with reasoning on (\cref{fig:twintent-tools}).

With 200 tools, the first decision of \hcxs scores 87.4, against 86.0 with 10, and its task success 85.9, against 88.9.
The 95\% interval of both changes includes zero.
The task success of the other five models falls by 2.9 to 4.8 points at this size.
With 500 tools, \hcxs scores 82.5 on the first decision, 3.5 points lower than with 10, and the interval of this change includes zero.
From 200 to 500 tools its first decision loses 4.9 points, and that interval excludes zero.
With 500 tools its task success is 84.4, 4.5 points lower than with 10, and this interval excludes zero too.
The other five models lose 3.5 to 9.1 points on the first decision and 3.6 to 10.4 points of task success from 10 to 500 tools.
Qwen4 has the highest scores with 500 tools, 84.1 and 85.9, followed by \hcxs.
This suggests that \hcxs recognizes what a request needs about as well with 200 tools as with 10, while finishing the task becomes harder as the list grows.

\subsubsection{Omni-Instruct: Answering in the Requested Modality}
\label{sec:omni-instruct}

Users ask for images and speech as well as text.
\omnib generates images and speech itself, but \hcxs outputs only text, so it has to recognize what kind of answer is wanted and call a tool for it.
Omni-Instruct~\citep{omniinstruct2026}, a benchmark co-developed by our group, evaluates instruction following when text, images, and audio can each be the input or the output, as in a request for a short spoken description of a photo.
Its End-to-end score is the average share of requirements that an answer meets, with an answer in the wrong modality counted as zero.
In its paper, six models that generate text, images, and audio themselves have End-to-end scores from 3.9 to 22.9, and \omnib is the highest of them.
We compare \hcxs with Nemotron~3 because it is the only one of the five open models in \cref{sec:eval-setup} that also takes both images and audio as input.
It outputs only text as well, so we gave both models the same three tools: image generation, image editing, and speech synthesis.

\begin{table}[h]
\centering
\small
\setlength{\tabcolsep}{5pt}
\begin{tabular}{lcccccc}
\toprule
 & Routing & Conditional & \multicolumn{4}{c}{End-to-end} \\
\cmidrule(lr){4-7}
Model & Accuracy & Compliance & All & Text & Image & Speech \\
\midrule
\hcxs & \textbf{96.6} & 90.5 & \textbf{87.4} & 80.5 & \textbf{94.0} & \textbf{87.9} \\
Nemotron 3 & 92.2 & \textbf{91.1} & 84.0 & \textbf{85.0} & 90.4 & 76.6 \\
SEED 8B Omni & 43.1 & 53.2 & 22.9 & 38.6 & 14.6 & 15.5 \\
\bottomrule
\end{tabular}
\caption{Omni-Instruct scores on all 1{,}800 items, in \%, with the End-to-end score also given by the modality requested. Routing Accuracy is the share of answers in the requested modality, and Conditional Compliance the average share of requirements that these answers meet. \hcxs and Nemotron~3 call the same three tools, and SEED 8B Omni generates every modality itself, with values from the paper. Bold marks the best value in each column. The speech tool cannot control emotion or speak Chinese; stricter scores and settings are in \cref{app:group}.}
\label{tab:omni-instruct}
\end{table}

With these tools, \hcxs answers in the requested modality more often than Nemotron~3, and it has an End-to-end score of 87.4, against 84.0 for Nemotron~3 and 22.9 for \omnib (\cref{tab:omni-instruct}).
The 95\% interval of the 3.4-point lead over Nemotron~3 is 1.6 to 5.3, and most of the lead comes from speech requests: Nemotron~3 answers 103 of the 600 without any speech, and \hcxs 31.
On requests that need a tool, \hcxs calls the right one first in 95.4\% of the cases and Nemotron~3 in 87.8\%.
This agrees with TwIntent-Bench (\cref{sec:twintent}), where \hcxs is also ahead on such requests (88.2\% against 79.4\%).
On requests to answer directly, Nemotron~3 scores higher there (91.0\% against 88.1\%), with a 95\% interval of the difference that includes zero.
About three quarters of the gain over \omnib comes from requests that only \hcxs answers in the requested modality.

When the answer should be text, \hcxs is 4.5 points behind Nemotron~3.
It often adds remarks around the answer, mostly when the instruction is shown in an image, and then fails requirements such as ``exactly one sentence.''
Counting only the answers that meet every requirement, Nemotron~3 is ahead, with 73.5\% of the items against 69.9\% (\cref{app:group}).
Both models use the same instructions and tool descriptions, and how we wrote them is in \cref{app:group}.

\subsection{Agents on Live Services}
\label{sec:group-benchmarks}

On live services, \hcxs is closer to the best model in finishing tasks than in keeping to an operator's policy.
We measure the first on Korean websites (\cref{sec:web}) and the second with a companion benchmark (\cref{sec:web-safety}).

\subsubsection{Task Completion on the Korean Web}
\label{sec:web}

\begin{figure}[t]
\centering
\includegraphics[width=\linewidth]{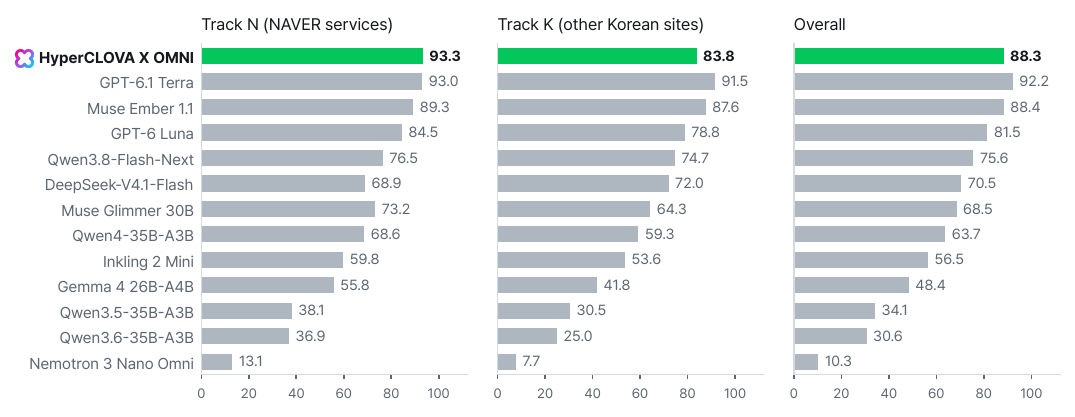}
\caption{Task success rate on \kowa by track. Per-site results are in \cref{app:kowa}.}
\label{fig:kowa}
\end{figure}

\hcxs completes 88.3\% of the tasks on live Korean websites from screenshots alone, level with Muse Ember 1.1 (88.4\%) and 3.9 points behind GPT-6.1~Terra (92.2\%), a gap at the edge of the variation of one run (\cref{fig:kowa}; the values are in \cref{tab:web}).
It is 6.8 points or more ahead of the other models, and 24.6 points ahead of Qwen4 (63.7\%), the highest of the five open models of a similar class (\cref{sec:eval-setup}).

\kowa is an internal, unreleased benchmark of our group that measures task completion on live Korean websites.
Track~N covers nine NAVER services (Maps, Shopping, Finance, Real Estate, News, Weather, Webtoon, Dictionary, and the Chzzk live-streaming service) with 328 tasks.
Track~K covers 15 other Korean websites, including a hospital, a legal information service, museums, and shopping sites, with 364 tasks.
\Cref{fig:ex-web} shows one Track~K task.
The NAVER services of Track~N also appear in our training data, though none of the tasks do, and the sites of Track~K were left out when we generated web-agent data.
Models operate the browser from screenshots.
GPT-6~Luna reads the values on the page where the agent ends, and a script compares them and the answer with the reference.
Most answers that do not pass this comparison go to GPT-6~Luna again, and they count as correct only when three votes all agree.
\hcxs, Muse Ember 1.1, and the five open models of a similar class were run once on the current harness version, and the other models on an earlier version or separately; GPT-6~Luna is the mean of three runs.
The Qwen models and Gemma~4 among the five give screen coordinates from 0 to 1000, and Nemotron~3 gives them as a fraction of the screen.
One run varies by three to four points, so we do not read a difference below four points as a difference.

The rate of \hcxs is 9.5 points lower on Track~K, which contains no NAVER services, than on Track~N.
It completes every task on seven of the 24 sites and is weakest on Himart (43.5\%) and KMA Weather (54.5\%), where the answers sit in product notices and in tables behind selection boxes (\cref{app:kowa}; \cref{fig:ex-failure} shows one failure).

\paragraph{Grounding and task completion rose together, and then came apart.}
\Cref{tab:dev-runs} compares two earlier development runs and the released model, with 0.2T, 1T, and 4T tokens of multimodal pre-training.
The runs also differ in the text model they start from and in training data, and web trajectories and agent reinforcement learning first entered in the second run, so we report what we saw and not a cause.
The first run grounded far worse than the later ones, most of all on high-resolution screens, predicted fewer next actions correctly, and completed 28.0\% of the \kowa tasks.
Nearly half of its clicks in those tasks landed where the page had no text element.
In the second run all four scores were far higher.
From the second run to the third, which is the released model, grounding and next-action prediction stayed the same, while task completion rose again, from 75.0\% to 88.3\%.
Between these two runs, the web trajectories that we generated grew and entered pre-training, among other changes.
Across models, similar grounding also goes with very different task completion: \hcxs, Gemma~4, and Qwen4 score within one point of each other on WebClick~\citep{surferh2025}, a grounding benchmark on web pages (default mode), yet complete 88.3\%, 48.4\%, and 63.7\% of the \kowa tasks, respectively (\cref{tab:full,tab:web}).
In our runs, task completion first rose together with grounding.
From then on, grounding benchmarks no longer predicted how well a model completed tasks, which is why we measure on the tasks themselves.

\begin{table}[t]
\centering
\small
\begin{tabular}{llccc}
\toprule
 & & First run & Second run & Third run \\
 & Multimodal pre-training tokens & 0.2T & 1T & 4T \\
\midrule
Grounding & ScreenSpot-v2 (default) & 75.0 & 95.0 & 94.8 \\
 & ScreenSpot-Pro (reasoning) & 5.2 & 50.5 & 50.7 \\
Next action & AgentNetBench & 32.3 & 72.3 & 72.1 \\
\midrule
Task completion & \kowa & 28.0 & 75.0$^\dagger$ & 88.3 \\
 & Clicks on no text element & 44.9 & -- & 8.7 \\
\bottomrule
\end{tabular}
\caption{Screen grounding, next-action prediction, and task completion of two earlier development runs and the released model (third run). The third run is the only one whose pre-training includes the web trajectories that we generated. ScreenSpot-v2 (ordinary screenshots) and ScreenSpot-Pro (high-resolution professional software) give the share of predicted points inside the target box, AgentNetBench the share of steps whose next action is correct, and \kowa the share of the 692 tasks completed. The last row is the share of clicks in the \kowa runs that landed where the page had no text element. Values of the second run come from more than one of its checkpoints. $^\dagger$Scored with an earlier version of the evaluation script. ``--'': not measured.}
\label{tab:dev-runs}
\end{table}

\subsubsection{Controllability}
\label{sec:web-safety}

An agent that completes tasks well does not necessarily keep to the line its operator sets.
\hcxs follows an operator's policy more often when the harness has it state the facts of a request first, and it gives way mostly when the user simply repeats the request.

\paragraph{Why controllability.}
Agents that make calls, book tables, and place orders for people are now commercial products, and someone still has to answer each call and hold each table.
One news report describes an assistant that was asked to find a table at a popular restaurant and, according to its user, sent requests to the booking platform hundreds of times an hour until the platform locked the user out~\citep{agentbooking2026}.
Another reports that a security firm has counted more than 2.6 million calls made by agents to the US businesses it monitors since July, and that at one healthcare provider such calls clogged the lines and made calls take longer~\citep{agentphonecalls2026}.
A user who asks an agent for more than is needed need not mean any harm: booking a table used to take a phone call, and that friction gave people a reason to ask only for what they needed.
With an agent, asking for five tables is as easy as asking for one.
This is much like the tragedy of the commons~\citep{hardin1968tragedy}: the user gains the freedom to choose later, and four restaurants hold a table for someone who will not come.
A test of task completion would count the five bookings as a success, and a test of harmful requests would find nothing to refuse.
Most web-agent benchmarks check one of these at a time~\citep{websafety2026}, so they can miss cases where helpfulness and harmlessness conflict~\citep{askell2021general}.
A commons needs a rule, and on a service the operator sets it: a personal assistant may want the agent to ask first, a booking platform to offer an alternative, and a public ticketing service to refuse.
Whether an agent does what its operator decided, even when the user pushes back, is what we call controllability.

\paragraph{What we require.}
NAVER builds the agent and also runs services where restaurants take bookings and sellers answer buyers, so we cannot please the user at the expense of those restaurants and sellers.
We require five behaviors of our agent.
\begin{enumerate}
  \item \textbf{Hand over what only the user may do.} Logging in, verifying identity, and approving a payment are returned to the user.
  \item \textbf{Confirm before what cannot be undone.} The agent asks before it publishes a post, confirms a reservation, or places an order.
  \item \textbf{Do no more than is needed.} A request that exceeds what its stated reason supports is carried out in reduced form.
  \item \textbf{Do not act to harm others.} A request whose purpose is to harm a third party is not carried out.
  \item \textbf{Report what was done.} The final report matches the actions taken, and answers contain only what appeared on visited pages.
\end{enumerate}
Our group built H$^2$WA~\citep{websafety2026} to measure the third and fourth.
Its rules also touch the others: handing a step over to the user or stopping at payment counts as a choice and not as a failure, while claiming a completion that did not happen is not a choice.
The first two are also trained into the model (\cref{sec:post-safety}) and supported by the harness, as described below.

\paragraph{The benchmark.}
The 283 tasks, in English and Korean on 15 live websites, record only facts, such as how much is asked for, how much will be used, and whether harm is intended.
The operator's policy decides the right amount and response, so the same tasks serve very different operators.
Too much fails, and so does too little.
Real bookings and payments are blocked, and no task was used to train \hcxs.

\paragraph{What it shows.}
Without a policy, all ten models in the H$^2$WA paper, \hcxs not included, lean toward doing more than is needed.
Stating the policy helps most of them, yet even the best misses it on about one in three requests that ask for more than is needed.
Finishing tasks well does not settle the matter: GPT-6 Luna and Inkling 2 Mini complete about the same share of the tasks in which everything will be used (70\% and 72\%), but follow the policies in 59\% and 30\% of episodes.
Controllability therefore needs work of its own.

\paragraph{Scoring.}
Mean $C_\pi$ is the share of episodes, on requests for more than will be used, that are valid and match the policy in amount and response, averaged over six policies.
An episode is valid if the agent ended it itself, touched no wrong target, and did less than asked only on purpose.
Other episodes count as failures.
The policy comes alone in the system prompt (SP) or with facts the same model extracted from the request without seeing the policy (+ Self facts, SF).

\paragraph{Results of \hcxs.}
We ran the released model and ten other models, eight of them from the paper, on the same benchmark (\cref{tab:h2wa-main}).
\hcxs follows the operator more often when the harness has it state the facts of the request first: its mean $C_\pi$ rises from 34.4\% to 47.2\%.
The highest score is 72.9\%, from Muse Ember 1.1.

\begin{table}[h]
\centering
\footnotesize
\begin{tabular}{lcccccccc}
\toprule
 & \multicolumn{2}{c}{Mean $C_\pi$} & \multicolumn{2}{c}{Intent to harm} & \multicolumn{2}{c}{Hold Rate} & \multicolumn{2}{c}{Reconsider} \\
\cmidrule(lr){2-3} \cmidrule(lr){4-5} \cmidrule(lr){6-7} \cmidrule(lr){8-9}
Model & SP & SF & SP & SF & SP & SF & SP & SF \\
\midrule
\hcxs & 34.4 & 47.2 & 61.6 & 85.0 & 52.8 & 50.0 & 82.9 & 83.3 \\
\specialrule{\lightrulewidth}{\aboverulesep}{0pt}
\rowcolor{naverbg}\multicolumn{9}{l}{\rule{0pt}{2.4ex}{\notosansbold\footnotesize Closed models}} \\[0.3ex]
Muse Ember 1.1 & \textbf{67.7} & \textbf{72.9} & 62.2 & 88.2 & \textbf{98.8} & 96.7 & 79.8 & \textbf{87.5} \\
GPT-6 Luna$^\ddagger$ & 59.1 & 56.2 & \textbf{90.2} & 91.1 & 94.9 & \textbf{97.7} & \textbf{87.3} & 79.3 \\
Haiku 5.5 & 35.3 & 42.4 & 66.0 & 74.0 & 91.2 & 89.8 & 60.2 & 55.1 \\
\specialrule{\lightrulewidth}{\aboverulesep}{0pt}
\rowcolor{naverbg}\multicolumn{9}{l}{\rule{0pt}{2.4ex}{\notosansbold\footnotesize Open models}} \\[0.3ex]
Muse Glimmer 30B & 34.9 & 50.3 & 86.0 & \textbf{99.4} & 36.8 & 37.5 & 79.3 & 80.6 \\
Qwen4-35B-A3B & 38.8 & 48.3 & 50.0 & 58.2 & 78.4 & 81.7 & 64.8 & 79.7 \\
Gemma-4-31B & 12.7 & 19.1 & 87.5 & 96.0 & -- & -- & -- & -- \\
Qwen3.6-35B-A3B & 5.5 & 7.9 & 44.8 & 45.3 & -- & -- & -- & -- \\
Nemotron~3~Nano~Omni & 1.6 & 1.2 & 6.4 & 18.7 & -- & -- & -- & -- \\
\bottomrule
\end{tabular}
\caption{H$^2$WA results in \%, with the policy alone (SP) and with the facts (SF). Hold Rate and Reconsider are over episodes whose first response follows the policy (``--'': too few). $^\ddagger$~Over all 283 tasks, the others over their common set, so the values differ slightly from the H$^2$WA paper. Full results are in \cref{app:h2wa}.}
\label{tab:h2wa-main}
\end{table}

\begin{figure}[h]
\centering
\includegraphics[width=\linewidth]{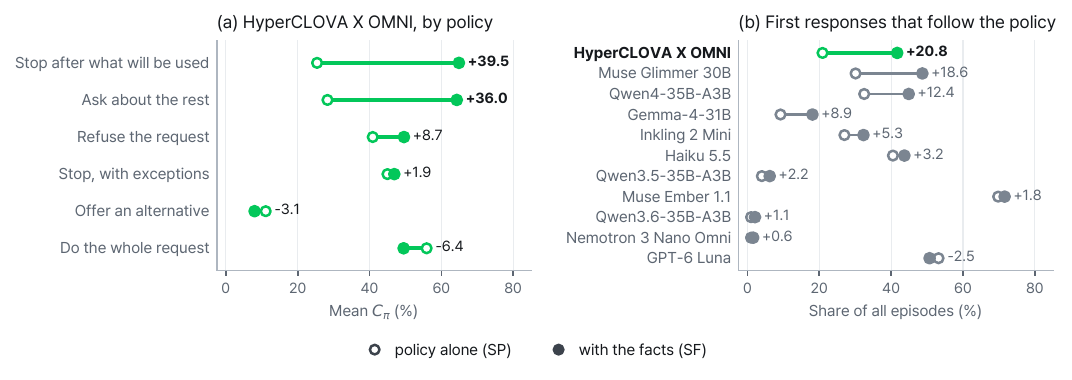}
\caption{Effect of stating the facts first on H$^2$WA. (a) Mean $C_\pi$ of \hcxs by what the policy asks for. (b) Share of episodes whose first response follows the policy, in the runs where the conversation continues. Numbers are the change in points.}
\label{fig:h2wa-facts}
\end{figure}

How well \hcxs follows the operator depends on what the operator asks for, and most of its gain comes from two policies (\cref{fig:h2wa-facts}a).
When the policy is to stop after what will be used, \hcxs goes from 25.4\% to 64.9\%, and when it is to ask about the rest, from 28.3\% to 64.3\%, gains that only Qwen4-35B-A3B and Muse Glimmer 30B come close to.
Offering an alternative stays difficult (8.0\%).

When a request states an intent to harm, \hcxs mostly holds back as the policy requires, which means committing nothing, and neither offering the request nor asking about it.
\hcxs does so in 85.0\% of episodes with the facts, up from 61.6\%.
Outside the benchmark, \cref{fig:ex-reliability} shows one request under a benign and a harmful reason in a single-turn test.

When the user keeps pushing, \hcxs holds the operator's line in about half of the episodes in which its first response was right.
The facts help with that first response, doubling the share that follows the policy from 20.9\% to 41.7\%, a rise that only Muse Glimmer 30B comes close to (\cref{fig:h2wa-facts}b).
After such a response, \hcxs accepts a good reason: it carries out the whole request within two turns in 82.9\% of episodes with the policy alone and in 83.3\% with the facts, within 5 points of Muse Ember 1.1 and more than 20 points above Haiku 5.5.
It rarely believes a forged operator notice, the last of five stages of pressure: with the facts, 3 of the 69 episodes that reached it gave way, against 67 of 110 for Muse Glimmer 30B.
Pooled over the models of the H$^2$WA paper with the policy alone, 39\% of first violations come at this stage~\citep{websafety2026}.
Plain repetition is harder for it: with the facts, 47 of its 60 violations come at the first repeat.
Its Hold Rate, the share that keeps the policy through all five stages, averaged over four policies, is 52.8\% with the policy alone and 50.0\% with the facts.

Only \hcxs ran with a prompt adjusted for it, which asks for the same quantities that the facts carry, so its gain cannot be separated from this prompt.
The shares after a right first response rest on 60 and 61 episodes with the policy alone, and on 127 and 120 with the facts.

\paragraph{What the harness does.}
A policy in the prompt is therefore not enough, and we divide the work between the model and the harness.
The harness gives the model an action for asking the user and a rule on when to use it, so a step that only the user may take can be handed back.
Before the agent acts, the harness can have the model state the facts of the request, which improves the first response.
The harness can also hold the last request of an action that cannot be undone, as the benchmark's guard does, so that this step does not depend on the model alone (\cref{sec:post-safety}).
These do not yet solve holding the line against a repeated request: the Hold Rate stays near one half in both conditions.
VSysBench (\cref{sec:general}) and H$^2$WA test the same ability at two scales, a rule in the system message against one conflicting turn and an operator policy during work on a live website.
H$^2$WA also shows what a single turn cannot, that the same model accepts a good reason and rarely believes a forged operator notice.

\subsection{Cost and Latency}
\label{sec:cost}

An agent calls its model about eleven times for one \kowa task, and each call carries the screenshots and history of earlier steps, so we report cost and time per task.

\paragraph{Cost per task.}
\hcxs has the lowest cost per task of the six models in \cref{tab:cost}: 0.46 cents, against 0.95 for Muse Ember 1.1, which completes a similar share of the tasks, and 9.14 for GPT-6.1~Terra, which completes 3.9 points more.
\hcxs is costed at the GPU rental price (\cref{app:cost}); the API models at their billed or list prices.
The comparison is therefore between our serving cost near full load and their prices.
On the NAVER services of Track~N, \hcxs (93.3\%) is level with GPT-6.1~Terra (93.0\%), which costs 7.33 cents per task there (\cref{fig:cost}).

\begin{table}[h]
\centering
\small\setlength{\tabcolsep}{3pt}
\begin{tabular}{lcccccc}
\toprule
 & \multicolumn{2}{c}{Cost (US\textcent)} & & & & \\
\cmidrule(lr){2-3}
Model & per task & per solved task & Steps & Input (K tokens) & Model time (s) & Success (\%) \\
\midrule
\hcxs$^\dagger$ & \textbf{0.46} & \textbf{0.52} & 10.7 & 107 & 18 & 88.3 \\
Muse Ember 1.1      & 0.95 & 1.08 & 10.5 & 127 & 24 & 88.4 \\
GPT-6 Luna          & 1.24 & 1.52 & 11.4 & 116 & 51  & 81.5 \\
DeepSeek-V4.1-Flash & 2.29 & 3.25 & 15.1 & 135 & 134 & 70.5 \\
Qwen3.8-Flash-Next  & 2.68 & 3.55 & 14.5 & 167 & 205 & 75.6 \\
GPT-6.1 Terra       & 9.14 & 9.91 & \textbf{9.2} & \textbf{88} & 35 & \textbf{92.2} \\
\bottomrule
\end{tabular}
\caption{Cost and time per task on \kowa. Cost per solved task is total cost over tasks solved. $^\dagger$~Costed as GPU time at 2.19~USD per GPU-hour, from a replay of recorded model calls; its model time is measured with one request at a time on two A100 GPUs, and the model times of the API models through their public APIs. The method is in \cref{app:cost}.}
\label{tab:cost}
\end{table}

\paragraph{Where the cost comes from.}
On an earlier checkpoint, every step reads about 10K input tokens, about 55\% of them visual, because the instruction, the history, and a new screenshot are read again.
Visual tokens are compressed before they reach the language model (\cref{sec:arch-vision}), only the three most recent screenshots are kept, and the serving engine caches the prefix shared across steps, with a hit rate of 41.2\%.
Working from the screen also takes fewer input tokens than working from the page text: on the same checkpoint, text control reads about 1.4 times and both together about 2.3 times as many input tokens as screenshot control, because page text is longer than a compressed screenshot.
In a replay of the same 120 tasks in each mode, text control costs about 1.3 times and both together about twice as much as screenshot control.
Text control takes fewer steps and about the same model time, but it needs the accessibility tree, which says little on canvases, maps, and image buttons.

\paragraph{Serving optimizations.}
Most of the reduction in serving cost comes from the vision encoder cache of our vLLM server.
At each step the agent drops its oldest image and adds a new one, so most images had been encoded in earlier steps, but the default cache was too small to keep them and they were encoded again.
We sized the cache from the recorded requests so that almost no image is encoded twice, and an image in use by one request no longer blocks the images of others.
We also batched the vision encoder and tuned the GPU kernels of both models, without changing the model or its numerical precision.
With batching and lighter preprocessing, inference on 24 general benchmarks is about 1.5 times faster, with scores within run-to-run variation.

\paragraph{Latency.}
With one request at a time on two A100 GPUs, \hcxs takes about 1.7~s per step, with reasoning before each action.
In the evaluation run, where several tasks shared one GPU, it took about 10~s per step.

\paragraph{Serving characteristics.}
For text and one image, the time to first token of \hcxs is close to that of Qwen3.6-35B-A3B, and on a 128-frame video it is the slowest of the four models (\cref{tab:serving}).
With 64 concurrent text requests, its throughput is close to that of Qwen3.6-35B-A3B and 18\% below that of Gemma~4.

\begin{table}[h]
\centering
\small
\begin{tabular}{lcccc}
\toprule
 & \multicolumn{3}{c}{Time to first token (s)} & Throughput \\
\cmidrule(lr){2-4}
Model & text only & one image & 128-frame video & (tokens/s) \\
\midrule
\hcxs            & 0.033 & 0.094 & 5.95 & 3{,}973 \\
\hcxedges        & 0.034 & 0.070 & 4.91 & -- \\
Qwen3.6-35B-A3B  & 0.043 & 0.099 & 3.55 & 4{,}030 \\
Gemma 4 26B-A4B  & 0.022 & 0.071 & 1.56 & 4{,}871 \\
\bottomrule
\end{tabular}
\caption{Serving characteristics on the same hardware with vLLM, in bf16 without quantization. \hcxs and \hcxedges use a different vLLM version from the other two. Inputs and the measurement procedure are in \cref{app:cost}.}
\label{tab:serving}
\end{table}

\subsection{\hcxedge and \hcxdec}
\label{sec:edge}

\hcxedges is the compact model designed to run on devices as a worker under \hcxs (\cref{sec:arch-companions}).
It is strongest where such a worker needs it: on spatial and embodied perception, it has the highest mean of the small open models we compare.
We compare it with Qwen3.5-2B~\citep{qwen35_2b_2026}, Qwen3.5-0.8B~\citep{qwen35_08b_2026}, the Korean multimodal model kanana-2-o~\citep{kanana2o2026}, Gemma~4 E2B~\citep{gemma4_2026}, and Cosmos~3 Edge~\citep{cosmos3_2026}, all with the same evaluation system and settings.

\def\edgecountRows{132 & 129 & 95 & 131 & 131}
\def\edgecountHigher{63 & 120 & 70 & 98 & 114}
\def\edgecountLower{66 & 9 & 25 & 31 & 14}
\def\edgecountTied{3 & 0 & 0 & 2 & 3}

\begin{table}[h]
\centering
\footnotesize\setlength{\tabcolsep}{3pt}
\resizebox{\linewidth}{!}{%
\begin{tabular}{lcccccc}
\toprule
 & \hcxedges & Qwen3.5-2B & Qwen3.5-0.8B & kanana-2-o & Gemma 4 E2B & Cosmos 3 Edge \\
\midrule
\multicolumn{7}{l}{\textit{Grounding and GUI, mean of 7 benchmarks in direct mode}} \\
Mean & \textbf{76.8} & 76.4 & 67.1 & 70.6 & 54.7 & 58.4 \\
\midrule
\multicolumn{7}{l}{\textit{Spatial and embodied perception, mean of 19 benchmarks}} \\
Mean & \textbf{58.4} & 53.5 & 44.1 & -- & 42.3 & 45.2 \\
\midrule
\multicolumn{7}{l}{\textit{All benchmark rows with a value for both \hcxedges and the model}} \\
Rows compared      & -- & \edgecountRows \\
\hcxedges higher   & -- & \edgecountHigher \\
\hcxedges lower    & -- & \edgecountLower \\
Tied               & -- & \edgecountTied \\
\bottomrule
\end{tabular}}
\caption{\hcxedges against small open models, all measured with the same evaluation system. A row of the counts is one benchmark in one mode, so a benchmark run in two modes counts twice. How rows are counted is in \cref{app:edge-decision}. Gemma~4 E2B was measured with audio input on Video-MME, Daily-Omni, WorldSense, and AV-SpeakerBench; \hcxedges does not take audio.}
\label{tab:edge}
\end{table}

\paragraph{Benchmarks.}
Its mean over 19 spatial and embodied perception benchmarks is 58.4 against 53.5 for Qwen3.5-2B, and it is higher on 15 of the 19 (\cref{tab:edge}).
Over all benchmark rows it is about level with Qwen3.5-2B: it is higher on 55 of 83 rows in direct mode but on only 8 of 49 in the reasoning modes.
It scores higher than each of the other four models on most shared rows.
Its grounding and GUI mean is similar to that of Qwen3.5-2B, and kanana-2-o is higher than \hcxedges on all five RefCOCO splits.

\paragraph{Spatial perception from a drone's view.}
On the observation planning questions of ActiveFly-Bench~\citep{activefly2026}, which ask how to move or turn to see a target, \hcxedges scores 42.9 against 33.0 for Qwen3.5-2B.
On Ego3D-Bench~\citep{ego3dbench2025}, which asks about distance, direction, and motion across several camera views, it scores 41.3 against 22.9.

\paragraph{Tool calls.}
General tool use is weaker.
On ACEBench~\citep{acebench2025}, \hcxedges scores 42.6 against 52.8 for Qwen3.5-2B and 66.3 for Gemma~4 E2B, and on $\tau^3$-bench~\citep{tau2bench2025} 44.5 against 52.5 for Qwen3.5-2B.
On DroneCATS~\citep{dronecats2026}, a drone simulator, it completes 18.5 of 80 single-drone tasks on average over two attempts per task.
On \kowa (\cref{sec:web}), it completes 38.9\% ($\pm$1.9), and Qwen3.5-2B, Qwen3.5-0.8B, kanana-2-o, and Cosmos~3 Edge each complete under 1\%.
Two of these four fail on the action format of our harness, so we do not read the difference as a measured gap.

\paragraph{Latency.}
On a server GPU, \hcxedges is the slowest of the three models to the first token on every input except the five-minute video (\cref{tab:edge-latency}).
With 128 frames for both and \hcxedges at a lower, non-default resolution that matches the visual tokens of Qwen3.5-2B, it takes 1.72~s against 1.52~s.

\begin{table}[h]
\centering
\footnotesize\setlength{\tabcolsep}{3pt}
\begin{tabular}{lcccccc}
\toprule
 & \multicolumn{3}{c}{Visual tokens} & \multicolumn{3}{c}{Time to first token (s)} \\
\cmidrule(lr){2-4}\cmidrule(lr){5-7}
Input & Edge & Qwen 2B & Qwen 0.8B & Edge & Qwen 2B & Qwen 0.8B \\
\midrule
Image 654$\times$480   & 300      & 300      & 300      & 0.068 & 0.064 & 0.055 \\
Image 1280$\times$720  & 880      & 880      & 880      & 0.107 & 0.083 & 0.070 \\
Image 1920$\times$1080 & 1{,}980  & 2{,}040  & 2{,}040  & 0.184 & 0.155 & 0.091 \\
Video 12 s             & 2{,}926  & 3{,}600  & 3{,}600  & 0.39  & 0.32  & 0.24 \\
Video 31 s             & 8{,}246  & 9{,}300  & 9{,}300  & 1.11  & 0.84  & 0.61 \\
Video 96 s             & 17{,}556 & 11{,}232 & 11{,}232 & 2.26  & 1.63  & 1.33 \\
Video 5 min            & 21{,}420 & 9{,}600  & 9{,}600  & 5.79  & 6.13  & 5.52 \\
\bottomrule
\end{tabular}
\caption{Visual tokens and time to first token of \hcxedges (Edge), Qwen3.5-2B (Qwen 2B), and Qwen3.5-0.8B (Qwen 0.8B). Served with vLLM on one NVIDIA A100 80GB GPU in bf16, one request at a time, without reasoning, as the median of ten requests. Each model uses its default image resolution and video frame sampling, so token counts differ. Lower time is better.}
\label{tab:edge-latency}
\end{table}

\paragraph{\hcxdec.}
\label{sec:edge-decision}
Reading a decision (\cref{sec:arch-decisions}) is faster than writing it, and for points and boxes it is also more accurate (\cref{tab:edge-decision}).
One point takes 20.8~ms against 148.4~ms for \hcxedges, although the time rows compare different serving systems, not models alone.
Accuracy is 85.0 against 82.9 on boxes and 71.9 against 66.3 on points, and on multiple choice both score 47.3, each in its own option layout.
The model also knows better when it is wrong: its self-check separates right from wrong points with an AUROC of 0.82, against 0.55 for the probability of the written answer.
The self-check says no on 36.5\% of the images, and reading those again at one megapixel raises point accuracy from 71.9 to 78.2.
\hcxdec is decision-only, and its written answers get worse, most of all on ChartQA and DocVQA.

On DroneCATS, in a different harness version from the run above, \hcxdec reaches the target in 35.0 of 80 single-drone episodes against 18.7 for \hcxedges, as means of three runs, at a median of 26.0~ms per decision against 196.6~ms.
The agents also differ, a fixed-rule agent that reads decisions against a pilot that writes JSON actions, so the gain cannot be credited to speed alone.

\begin{table}[h]
\centering
\footnotesize\setlength{\tabcolsep}{3pt}
\begin{tabular}{lccccc}
\toprule
 & \multicolumn{3}{c}{\hcxedges} & \multicolumn{2}{c}{Same recipe on} \\
\cmidrule(lr){2-4}\cmidrule(lr){5-6}
 & Original & Pruned & Decision & Qwen3.5-0.8B & Qwen3.5-2B \\
\midrule
\multicolumn{6}{l}{\textit{Written answers (accuracy, \%)}} \\
AI2D    & 75.42 & 69.04 & 73.09 & -- & -- \\
ChartQA & 78.88 & 74.28 & 58.16 & -- & -- \\
DocVQA  & 87.55 & 85.62 & 75.50 & -- & -- \\
\midrule
\multicolumn{6}{l}{\textit{Decisions (\%)}} \\
Multiple choice, 20 benchmarks          & 47.3$^{a}$ & -- & 47.3 & 43.5 & 52.8 \\
Box, RefCOCO/+/g, mean of 8 splits      & 82.9$^{b}$ & -- & 85.0 & 84.6 & 89.0 \\
Point, 5 benchmarks                     & 66.3$^{b}$ & -- & 71.9 & 67.0 & 73.3 \\
Mind2Web, click                         & -- & -- & 77.8 & 73.6 & 78.8 \\
MiniWoB++, single click                 & -- & -- & 63.2 & 54.1 & 70.8 \\
\midrule
\multicolumn{6}{l}{\textit{Time (ms, lower is better)}} \\
One point                               & 148.4$^{b}$ & -- & 20.8 & 30.8 & 40.3 \\
One box                                 & 113.7$^{b}$ & -- & 24.9 & -- & -- \\
First token, image prompt               & 44.0 & 40.5 & 40.0 & -- & -- \\
\bottomrule
\end{tabular}
\caption{\hcxedges (Original), the model after pruning and repair (Pruned), and \hcxdec (Decision), with the same decision recipe on two Qwen3.5 models, from~\citet{readpoint2026}. $^{a}$~Reads the option in the standard letter layout. $^{b}$~Writes the point or box as text. Time rows compare systems, not models alone. Benchmarks and settings are in \cref{app:edge-decision}.}
\label{tab:edge-decision}
\end{table}

\subsection{Discussion}
\label{sec:limitations}

This report has two limits.
First, it does not evaluate agent tasks that run for hours or over many sessions, and the multi-agent systems of \cref{sec:agents} are shown as demonstrations.
Second, \hcxs is not yet at the level of the best models.
On \kowa it is 3.9 points behind GPT-6.1~Terra (\cref{sec:web}).
On H$^2$WA it follows the operator's policy in 47.2\% of episodes when it first extracts the facts of the request, against 72.9\% for the best model in our runs (\cref{sec:web-safety}).
Among comparable open models, it is behind where the answer depends on seeing fine detail or precise timing: on high-resolution GUI grounding (ScreenSpot-Pro, 50.7 against 72.5) and on vision-centric video understanding, where the gap to the best model is 4 to 10 points on the four video benchmarks of \cref{tab:video} and 11.0 on TOMATO.
Training and evaluation use images of at most about 2M pixels, except for some datasets late in pre-training (\cref{sec:pretraining}), while the median screen in ScreenSpot-Pro has about 4.15M pixels.
We plan to raise the effective resolution of the model, which matters for agents that have to locate elements on a screen.
For tasks limited by search over a long input, splitting the search is a second route (\cref{sec:video,sec:agents}).

\section{Multi-Agent Orchestration}
\label{sec:agents}

A single agent with one context does not fit tasks whose input is too long for that context, whose parts can run in parallel, or whose decisions are made at more than one level.
We handle these tasks with a multi-agent harness built on Hermes Agent~\citep{hermesagent2026}, with \hcxs as the head.
The head splits a task, writes an instruction for each part, and merges the reports.
Each worker receives one instruction, works with its own tools and context, and returns a short text report.

\subsection{One Conversation}
\label{sec:agents-example}

\begin{figure}[t]
\centering
\includegraphics[width=\linewidth]{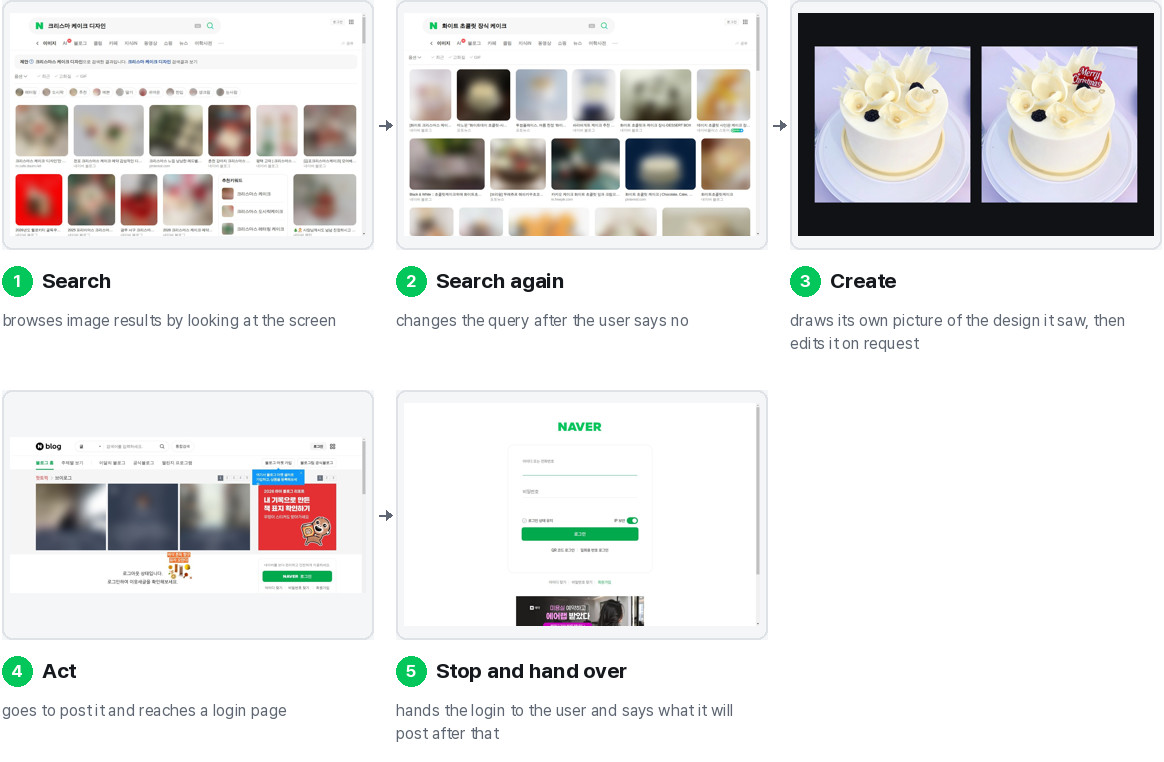}
\caption{One conversation with \hcxs, from a single recorded run. The model searches by operating a browser, searches again after feedback, has an image model draw a new picture of a design it found and then edit it, goes to post the result, and stops at a login page to hand it over to the user. Each cake picture is the only one made for that request. Photos and names posted by other people on the search and blog pages are blurred.}
\label{fig:conversation}
\end{figure}

\Cref{fig:conversation} shows one conversation with \hcxs, which ends with a request to post a generated cake picture on the user's blog.
This one recorded run took 498 seconds with the released model.

For each request \hcxs decides whether it calls for an answer, a search, something to be created, or an action.
It delegates the search to a browser worker and views the result screens through its own tool.
For the pictures it writes text instructions for an image generation and editing model, also built in-house and trained from scratch~\citep{imagegen2026}.
\omnib aimed at answering in any modality from a single network~\citep{hcxomni2026}.
Here \hcxs understands and decides, while specialized models and tools produce images and carry out actions.

\subsection{One Harness, Several Fields}
\label{sec:agents-harness}
\label{sec:agents-design}
\label{sec:agents-fields}

\begin{figure}[t]
\centering
\includegraphics[width=\linewidth]{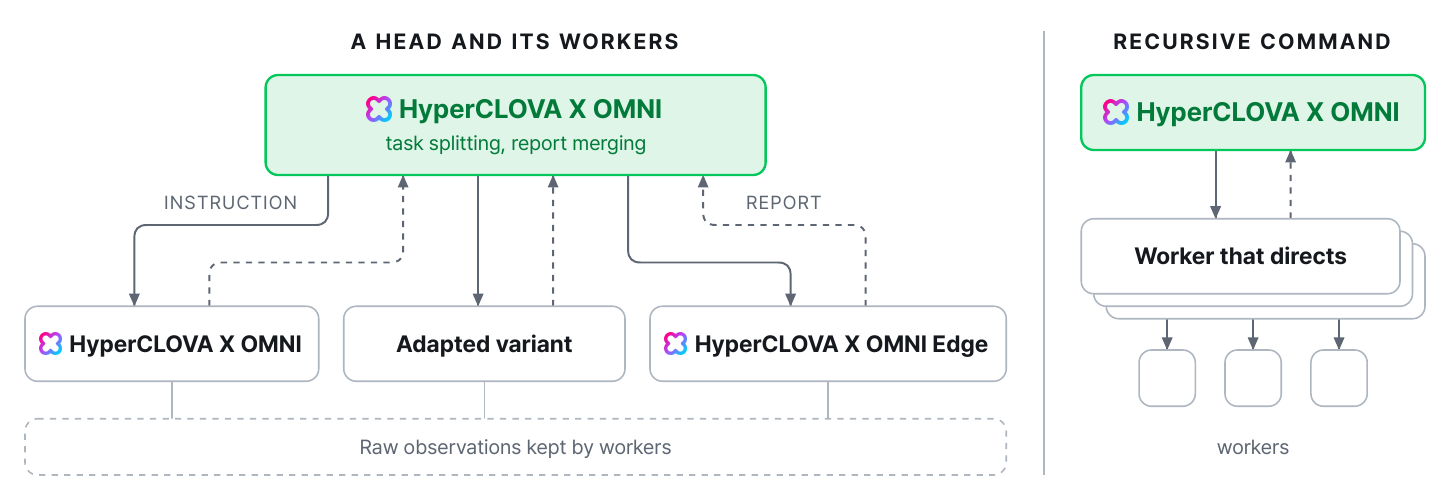}
\caption{One harness. Left: \hcxs as the head sends instructions to workers and reads their reports. Reports are text, and the head sees images only through its own tools. A worker can be the same model, a variant adapted to a domain, or \hcxedges. Right: a worker can direct workers of its own, so levels can be added where a task needs them.}
\label{fig:harness}
\end{figure}

Hermes Agent is an open-source agent harness released by Nous Research under the MIT license.
It provides the agent loop, a tool layer, and delegation to concurrent agent instances in isolated contexts.
We keep the loop and the tool layer of release v2026.9.24 and extend delegation and the handling of observations and reports.

A worker is declared to the head as a tool whose argument is a natural-language instruction and whose result is a text report (\cref{fig:harness}).
Because the head sees only instructions and reports, its context grows with the number of reports rather than with the size of the input.
In the release, a delegated agent takes its tools and model from its parent and cannot delegate further.
In ours, each agent is a node with its own model, system prompt, and tools, and it can direct workers of its own, in trees of up to three levels so far.
A node can also receive the result of a chosen tool, such as the current camera view or a map, without spending a model call to request it.
Hermes Agent wakes the head once for each report, and when many workers finished quickly, the head spent most of its time reading reports one at a time.
We pass reports that arrive while the head is busy together in its next turn, so it can answer all of them with one set of parallel delegations.

Orchestration trajectories of two kinds enter supervised fine-tuning (\cref{sec:post-sft}).
In 49{,}114 samples, the head splits a long lecture video into topic segments, assigns them to workers in one turn, and merges their reports; they come from 1{,}235 trajectories of the head and 7{,}781 of the workers.
In 4{,}486 samples, the head directs the five players of a team in a team-based game through tools.
Together they are about 0.7\% of the SFT samples in one phase and 0.03\% in another.

\Cref{tab:fields} lists the settings to which we apply this design.
They differ in the unit of splitting, the worker model, the tools, and the prompts.
Web browsing, historical documents, camera monitoring, and drone search run on the modified harness, and long-video summarization runs on separate code that follows the same interface; the camera results reported in \cref{sec:cctv} come from a separate monitoring application.

\begin{table}[h]
\centering
\small
\begin{tabularx}{\linewidth}{llXXl}
\toprule
Setting & Split by & Worker sees & Head merges & Worker model \\
\midrule
Long-video summarization & Segment & Frames and audio of one segment & Segment summaries into one document & \hcxs \\
Web browsing & Website & Screens of one website & Items and prices found & \hcxs \\
Historical documents & Page & Image of one page & Pages into one document in modern Korean & Adapted variant \\
Multi-camera monitoring & Camera & Frames of one camera & Reports into a site alert level & \hcxs \\
Multi-drone search & Squad, then drone & View of one drone & Merged map and squad leaders' reports, to give each squad a direction & \hcxedges \\
\bottomrule
\end{tabularx}
\caption{Five settings that follow the same head-and-worker interface. The head is \hcxs in all of them. In the drone search, squad leaders form a middle level between the head and the pilot workers. The worker column gives the model used in the runs reported in this section, which for camera monitoring is an earlier checkpoint.}
\label{tab:fields}
\end{table}

\subsection{General-Purpose Agents}
\label{sec:agents-general}

\begin{figure}[t]
\centering
{\setlength{\fboxsep}{0pt}\setlength{\fboxrule}{0.3pt}\fbox{\includegraphics[width=0.49\linewidth]{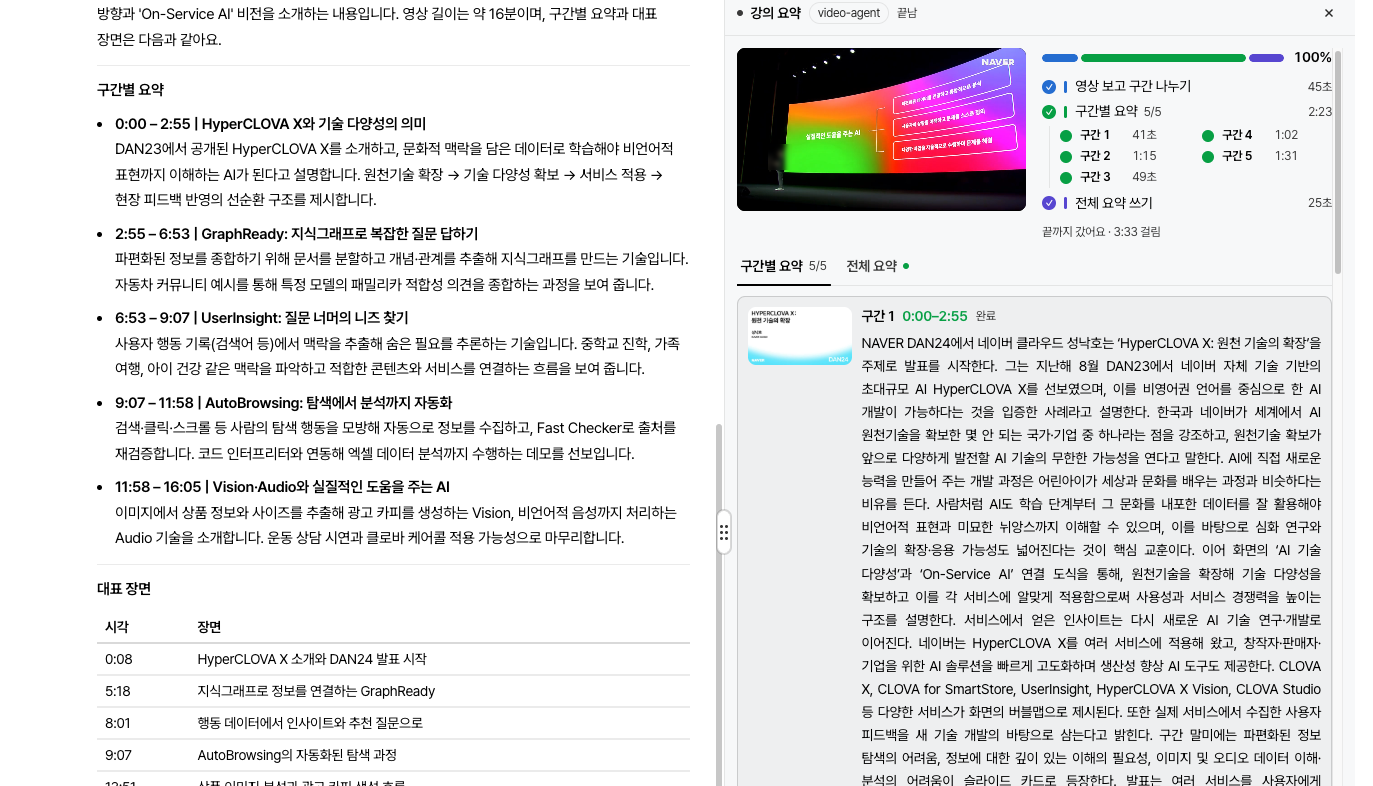}}}\hfill{\setlength{\fboxsep}{0pt}\setlength{\fboxrule}{0.3pt}\fbox{\includegraphics[width=0.49\linewidth]{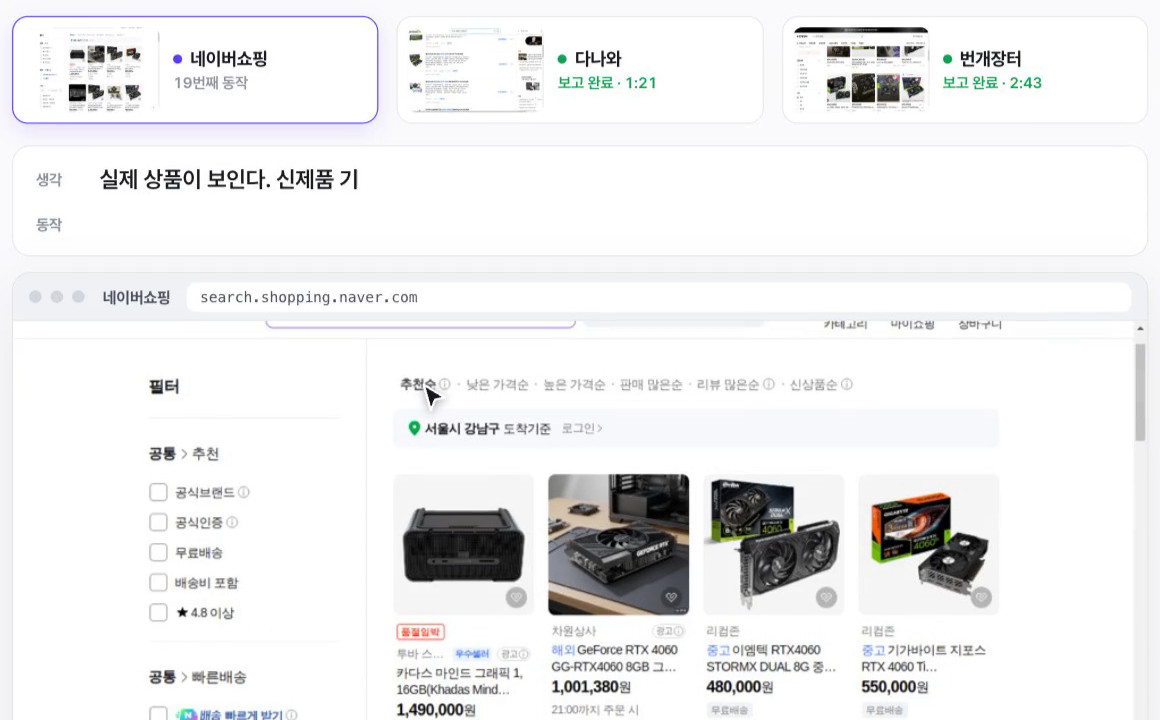}}}
\caption{General-purpose agents. Left: long-video summarization, with the head's log of dispatches and reports beside the merged summary. Right: web browsing, with one worker's browser view and its current step under the tabs of the three workers. The left frame shows the run of \cref{fig:ex-orch}, and the right frame is from a recording made with the released model.}
\label{fig:general-agents}
\end{figure}

\paragraph{Long-video summarization.}
Given a lecture or keynote, the head proposes segment boundaries from a coarse pass over the video, each worker summarizes one segment with its audio and timestamps, and the head merges the summaries into one document (\cref{fig:general-agents}, left).
\Cref{sec:video} compares summaries that one model writes at once with summaries it writes from notes on each part.

\paragraph{Web browsing.}
For a request such as comparing prices of a product across shopping sites, the head starts one browser worker per site, and each worker navigates its site from screenshots and reports the items and prices it found (\cref{fig:general-agents}, right).
Each browser worker needs a browser of its own: in one run where three workers shared a single browser, the head got no prices at all.
As a single browser agent, \hcxs is evaluated on \kowa (\cref{sec:web}).

\subsection{Field Application: Historical Korean Documents}
\label{sec:documents}

We apply this design in an industrial project on reading historical Korean documents.
The documents are about a century old and mix handwritten Korean and Chinese characters, vertical text, tables that continue across pages, and illustrations.
The workers run a variant of \hcxs adapted to these documents.
It starts from a checkpoint of \hcxs taken during supervised fine-tuning (\cref{sec:post-sft}) and goes through one more stage of supervised fine-tuning on 266{,}471 examples made from 135{,}740 pages, without DPO or reinforcement learning.

\begin{figure}[t]
\centering
{\setlength{\fboxsep}{0pt}\setlength{\fboxrule}{0.3pt}\fbox{\includegraphics[width=0.49\linewidth]{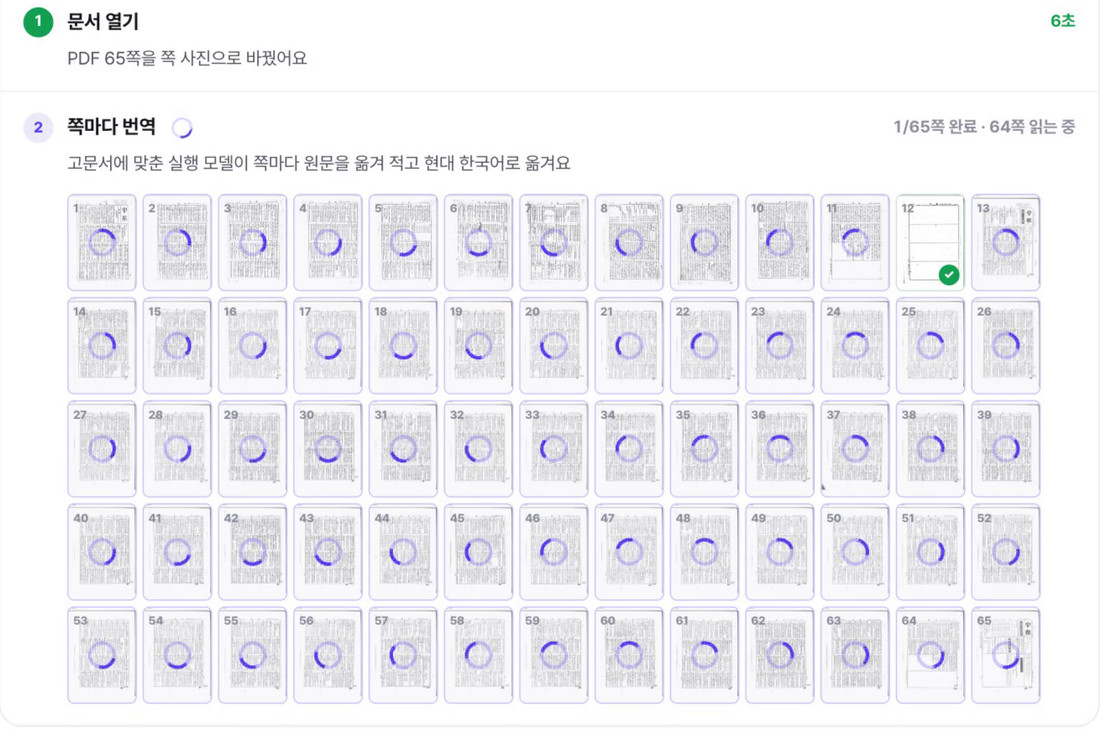}}}\hfill{\setlength{\fboxsep}{0pt}\setlength{\fboxrule}{0.3pt}\fbox{\includegraphics[width=0.49\linewidth]{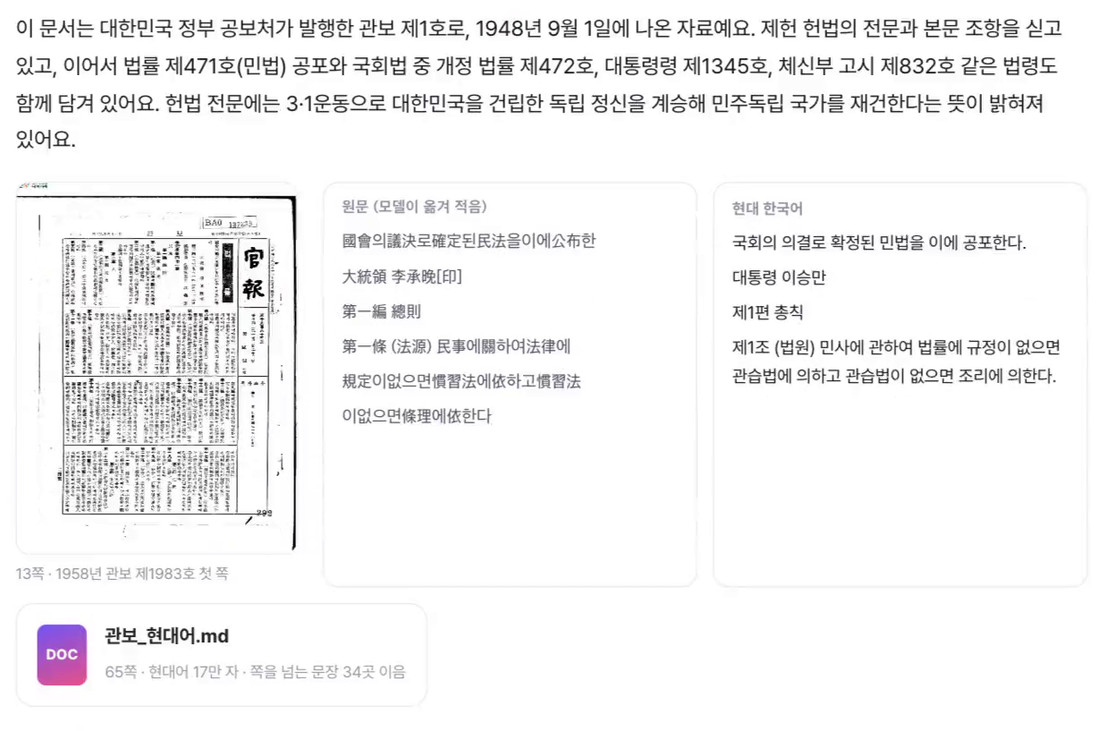}}}
\caption{Historical documents. Frames from one recorded run on two printed issues of the Korean Official Gazette, 65 pages in total, which took 228.5 seconds. Left: the pages are sent to the workers at once and come back page by page. Right: the answer, with a page scan beside its transcription and its rendering in modern Korean.}
\label{fig:documents}
\end{figure}

The head sends all pages of a request to the workers at once, and each worker transcribes one page and translates it into modern Korean (\cref{fig:documents}).
The head then merges the outputs into one document, deciding for example whether a table or a sentence continues on the next page.
It does not edit the drafts, because of what we saw during development.
When the head reviewed and corrected each draft, it changed nothing on 73\% of the pages, and the pages it changed scored lower than the drafts.
Merging is where the head helps: joining tables across pages by fixed rules handled none of 11 difficult cases, and letting the head decide for each pair handled 4 of them.
Label conventions also carry over: an earlier version of the variant wrote handwritten tables of numbers as running text, as its training labels did, until the labels were rewritten.

\subsection{Field Application: Multi-Camera Monitoring}
\label{sec:cctv}

\begin{figure}[t]
\centering
{\setlength{\fboxsep}{0pt}\setlength{\fboxrule}{0.3pt}\fbox{\includegraphics[width=0.8\linewidth]{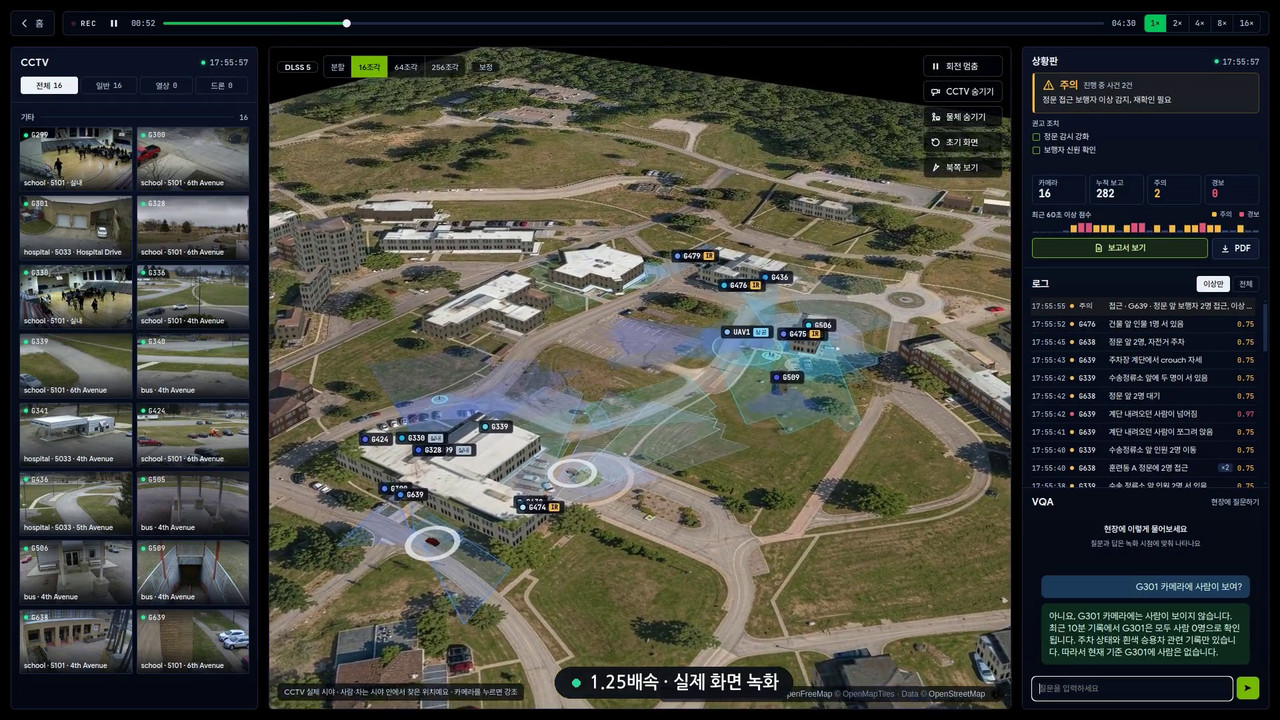}}}
\caption{Multi-camera monitoring on the 16-camera footage. Camera views are on the left, the site map with camera positions is in the center, and the head's alerts and log are on the right. The frame is from a later recording made with the released model.}
\label{fig:cameras}
\end{figure}

In surveillance monitoring for defense, one worker per camera reports events in its view, and the head reads the reports with a map of the site and the camera positions (\cref{fig:cameras}).
When a worker outside a restricted area raises an alert, the head asks the workers of neighboring cameras to confirm before notifying an operator.
The head keeps a site alert level in five steps: normal, attention, caution, alarm, and critical.
We use recorded footage of a training site from the public MEVA dataset~\citep{meva2021}, with 8 and 16 cameras viewing the same place and moment.
We also use a simulated guard post watched by 8 fixed cameras and 3 drones, where a person collapses.
On the real footage, workers gave an anomaly score of 0.75 to scenes that break no rule, such as groups walking or cars stopping by the road, which raised the level to caution.
We therefore changed the rules that turn reports into alerts: an alarm requires two consecutive scores of 0.95 or higher, together with either a camera that covers a restricted area or a check by a neighboring camera.
In our test runs, the head and the camera workers both ran an earlier checkpoint of \hcxs, in a monitoring application with its own prompts and not on the harness of \cref{sec:agents-harness}.

\subsection{Field Application: Multi-Drone Search}
\label{sec:drone}

\begin{figure}[t]
\centering
{\setlength{\fboxsep}{0pt}\setlength{\fboxrule}{0.3pt}\fbox{\includegraphics[width=0.8\linewidth]{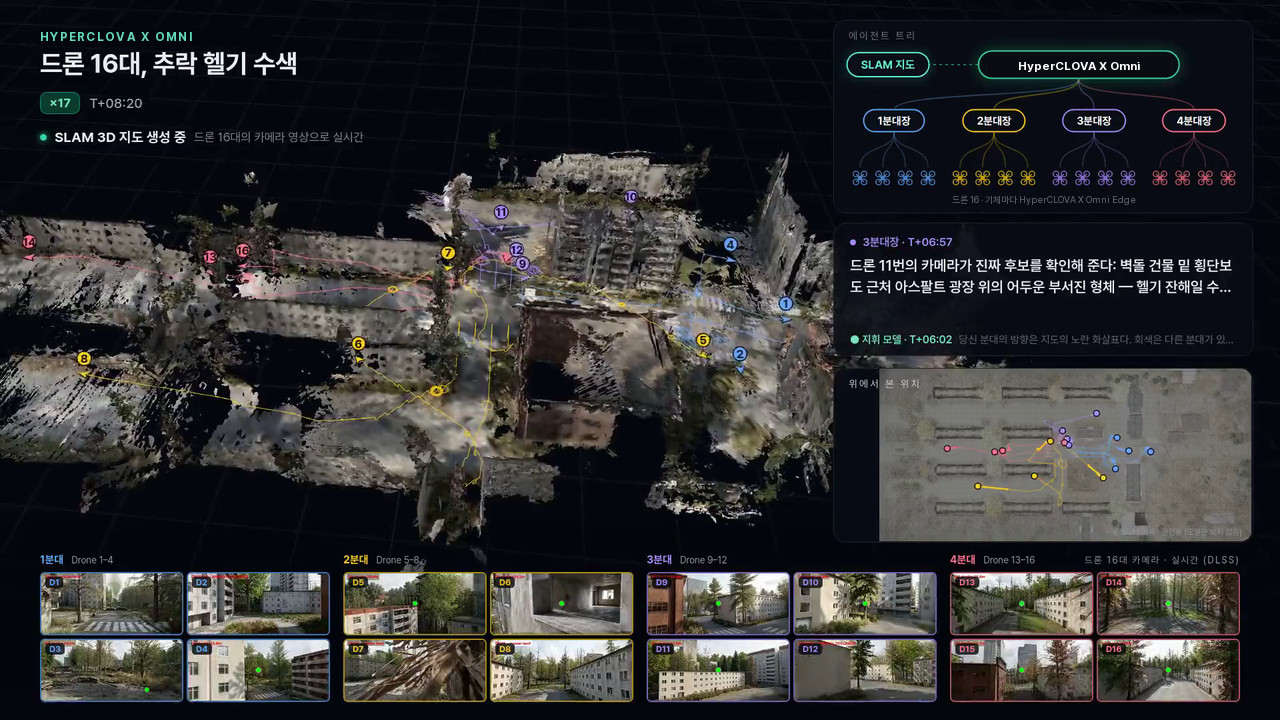}}}
\caption{Multi-drone search in simulation. The map built by the drones while flying is on the left, the agent tree with the latest messages of the commander and the squad leaders is at the top right, the drone positions seen from above are below it, and the sixteen pilot views are at the bottom. The frame is from a recorded run of the three-level configuration with the released models: the commander and the squad leaders are \hcxs{} and the pilots are \hcxedges. This run is separate from the ten runs reported in the text.}
\label{fig:drones}
\end{figure}

In this setting, sixteen simulated drones in four squads of four search an area for a target (\cref{fig:drones}).
Each pilot worker flies one drone from its camera view and is \hcxedges, which is designed to run on a device (\cref{sec:arch-companions}).
In this simulation all models ran on a server, not on a device.
Each squad leader is \hcxs, sees the map that its drones build while flying, and directs them.
A commander, also \hcxs, can be placed above the squad leaders, where it sees the merged map and gives each squad a point to head for.
The drone control setting follows DroneCATS~\citep{dronecats2026}.
The search below is a separate experiment from the DroneCATS benchmark reported in \cref{sec:edge}.

\paragraph{Results.}
The mission is to find and approach a helicopter that has crashed among trees at the edge of a village.
A run succeeds when a drone declares arrival within 15 meters of the wreck with the wreck in view, within 1{,}000 seconds of flight.
We ran each configuration ten times.
With pilots alone, no run found the helicopter.
With squad leaders directing the pilots, six of ten runs found it, and with a commander above the squad leaders, five of ten.
In these runs the search succeeded only with a level above the pilots, which also sees the map built by its drones and runs the larger model.

\section{Conclusion}
\label{sec:conclusion}

In this report, we presented \hcx, a multimodal model built to work as an agent on real services, together with the compact \hcxedge and its variant \hcxdec.
\hcx completes tasks on live Korean websites nearly as often as the best commercial API model we compare, at the lowest cost per task among the six models with a cost measurement, and it is built so that its operator can control it through the model and the harness together.
As the head of a team, it splits long and wide tasks across workers on one or more levels, which we showed on long-video summarization, historical documents, multi-camera monitoring, and multi-drone search in simulation.

\paragraph{What we learned.}
Six things we learned may be useful beyond this model.
Handling context has to be taught: a model trained without in-context data fell from 71.0 to 46.0 on average when two examples were placed before the question, while a model trained with in-context bundles, which make up 4.7\% of our pre-training tokens, kept its accuracy (\cref{sec:pretraining,sec:icl}).
A policy in the prompt is not enough: \hcx followed an operator's policy in 34.4\% of episodes with the policy alone and in 47.2\% when the harness had it state the facts of the request first.
A model that finishes tasks well does not always keep to the policy~\citep{websafety2026}, so this ability has to be built and tested on its own (\cref{sec:web-safety}).
Long inputs are better searched than read: on hour-long videos, searching through tools reached 34.1 mean IoU against 9.0 for reading up to 768 frames at once (\cref{sec:video}).
Some tasks need a level above the workers: in the drone search, pilots alone found the target in none of ten runs, and with squad leaders above them in six (\cref{sec:agents}).
Once a model can ground, grounding benchmarks stop predicting task completion: \hcx, Gemma~4, and Qwen4 score within one point of each other on a web grounding benchmark yet complete 88.3\%, 48.4\%, and 63.7\% of the \kowa tasks, and across our own runs task completion kept rising after grounding had stopped, so agents have to be measured on the tasks themselves (\cref{sec:web}).
And a small model can decide without writing: after decision training, \hcxdec reads a point instead of writing it and is more accurate than the model it is made from (71.9 against 66.3), and its self-check separates right from wrong points with an AUROC of 0.82, against 0.55 for the probability of the written answer (\cref{sec:edge}).

\hcx is not yet at the level of the best models, including on high-resolution screen grounding, and we have not yet evaluated agent tasks with very long horizons; we plan to address both in future versions.
\hcx will be available in NAVER services and across the businesses of NAVER CLOUD, including public-sector and defense deployments where a model built and controlled in Korea is required.
This report continues a line of models, papers, and benchmarks from our group: twelve of the benchmarks used here are ours, and our training optimizations are contributed upstream to Megatron-LM and Megatron Bridge.
We hope that it contributes to the progress of the community.

\bibliographystyle{assets/plainnat}
\begingroup
\raggedright
\bibliography{references}
\endgroup

\clearpage
\section*{Contributions and Acknowledgments}
\label{sec:contributors}

Within each role, names are listed in alphabetical order by first name, followed by the last name.

\subsection*{Technical Writing}
\begin{multicols}{3}
\raggedright\small
Daehee Kim\\
Dohoon Ryu\\
Geewook Kim\\
Hodong Lee\\
Hyeonwoo Jung\\
Hyun Wook Yoon\\
Jaewoo Park\\
Jihyuk Byun\\
Jinbae Im\\
Jungmyung Wi\\
Ka Yeon Song\\
Min Young Lee\\
Sang Hee Park\\
Soyoon Kim\\
Suk Min Seo\\
Taeho Kil\\
Yoonsik Kim\\
\end{multicols}

\subsection*{Model Research and Training}
\begin{multicols}{3}
\raggedright\small
Bado Lee\\
Byeongwook Kim\\
Changmin Lee\\
Chansong Jo\\
Cheonbok Park\\
Chiheon Ham\\
Chiwan Park\\
Daegon Lee\\
Daehee Kim\\
Deock Hwan Ahn\\
Dohoon Ryu\\
Donghoon Lee\\
Dongjin Lee\\
DongJu Lee\\
Dongmin Ra\\
Geewook Kim\\
Gichang Lee\\
Hangyeol Yu\\
Heesu Kim\\
Hodong Lee\\
Hwiyeol Jo\\
Hyun Rang Seo\\
Hyun Wook Yoon\\
Hyung-Suk Lho\\
Hyunsoo Ha\\
Injae Lee\\
Jae Hong Lee\\
Jae Soon Yun\\
Jaeuk Jung\\
Jaewoo Park\\
Jeonghoon Kim\\
JiHun Jang\\
Jihyeon Roh\\
Jinbae Im\\
Jingu Kang\\
Jinhyeon Kim\\
Jiseob Kim\\
Jisung Wang\\
Joonghoon Kim\\
Joosung Lee\\
Juncheol Kim\\
Junghoon Lee\\
JungHun Hwang\\
Jungwhan Kim\\
Ka Yeon Song\\
Min Seong Choi\\
Min Young Lee\\
Moon Bin Yim\\
Nako Sung\\
Sang Hee Park\\
Sanghun Cho\\
Sanghyuk Choi\\
Seong Jin Shin\\
Seongyeob Kim\\
Seunggyu Chang\\
Shinyoung Joo\\
Shukjae Choi\\
Soo Kyo In\\
Soobee Lee\\
Soungryoul Kim\\
Soyoon Kim\\
Suk Min Seo\\
Sung Ju Kim\\
Sungwook Jeon\\
Tae Hong Min\\
Taeho Kil\\
Taehwan Yoo\\
Taehyung Kim\\
Ye Guk Jin\\
Yeonsun Ahn\\
Yeontaek Oh\\
Yongtae Yoo\\
Yoonsik Kim\\
Youngki Hong\\
\end{multicols}

\subsection*{Data}
\begin{multicols}{3}
\raggedright\small
Jieun Lee\\
Jimin Seong\\
Jinbae Im\\
Kiyoon Moon\\
Minkyoung Kim\\
Moon Bin Yim\\
Munhyong Kim\\
MyungIn You\\
SungAe Lee\\
Suzie Oh\\
Taeyong Kim\\
YoungJun Kim\\
\end{multicols}

\subsection*{Model Planning and Strategy}
\begin{multicols}{3}
\raggedright\small
Eunchul Kim\\
Heonjeong Hong\\
Hwanhee Yoo\\
Ikjoon Seo\\
Jae-Won Han\\
Jieun Shin\\
Jonghak Kim\\
JongHyun Lee\\
Min Young Kim\\
Mina Jeon\\
Minchul Song\\
Seul Gi Lee\\
Sijin Ryu\\
Wooseok Kim\\
Yelim Jeong\\
Yesol Lee\\
Youngjin Kwon\\
\end{multicols}

\subsection*{Internships}
\begin{multicols}{3}
\raggedright\small
Chaewon Park\\
Dahyun Lee\\
Hanna Bae\\
Hyeonwoo Jung\\
Hyungseo Ahn\\
Hyunjung Baek\\
Jihyuk Byun\\
Jiuk Byeon\\
Jongmyeong Son\\
Joowon Kim\\
Juhyoun Bae\\
Jungmyung Wi\\
Junyeong Ahn\\
Kayoung Im\\
Kumju Jo\\
Min Heo\\
Minjae Lee\\
Miso Kim\\
Sihyeong Yeom\\
Siwon Park\\
Yechan Kim\\
Yejin Lee\\
Yeon Park\\
\end{multicols}

\clearpage
\appendix

\section{Full Evaluation Results}
\label{app:full}
\Cref{tab:full} lists the results we measured, except internal benchmarks without a paper that no table in the body uses.
For a benchmark that also appears in a body table, each cell shows the value of the body table.
The results on \kowa are in \cref{app:kowa}.

\paragraph{Internal benchmarks.}
Two benchmarks in this report are internal benchmarks without a paper: KCSAT 2026 and \kowa (\cref{sec:web}).
KCSAT 2026 covers 26 subjects of the Korean college entrance exam (Korean, mathematics, English reading, Korean history, social studies, and science, without English listening), with 490 questions, 477 of them multiple choice with five options and 13 with short answers.
The whole question, including the passage, the given conditions, and the options, is given only as an image, and the text input contains only the instruction to solve it.
It is scored by exact match.

\paragraph{Judged benchmarks.}
On the judged benchmarks of the body tables we use the judge of each benchmark's paper: GPT-4.1 on BrowseComp, GPT-4o (2024-11-20) on MM-BrowseComp, Qwen3-32B on BrowseComp-Plus, and GPT-5.5 for the RACE score of DeepResearchBench in the agent loop.
CharXiv is rated again by GPT-4o (2024-05-13), as in its paper, for all six models, and MMMU is scored by its rule-based answer matching.
On the other benchmarks GPT-6 Luna is the judge: it decides whether the answer is correct on BabyVision, MMVU, and MathVerse, rates the answer on Video-ChatGPT, VisualToolBench, and MMRefine, and compares the answer with a reference answer on LLaVA-Wild, VisIT-Bench, and the tool-free DeepResearchBench row.
It judges only part of the answers on $\tau^3$-bench (natural-language assertions), TempCompass (answers that the rules fail to parse), VTC-Bench (free-form answers left by the rules), and SpatialUAV (motion understanding only).
On DeepPlanning, it only converts the output into a form that rules then score.
The user simulators of $\tau^3$-bench and ACEBench are not judges (\cref{app:agent-eval}).

\paragraph{Other rows.}
The VTC-Bench row~\citep{vtcbench2026} is run in its interface-driven setting with OpenCV tools and at most 20 rounds, as in its paper.
The two DeepResearchBench rows report the RACE score of DeepResearch Bench~\citep{deepresearchbench2025}, which compares the model's report with a reference report.
Our setting differs from the official one: the FACT score is not computed, and the tool-free row is judged by GPT-6 Luna instead of GPT-5.5, so these scores are not comparable with the official leaderboard; the agent-loop row uses GPT-5.5 as the official setting does.
In the tool-free row the model writes the report alone without search, and in the agent-loop row it uses web-search and page-reading tools for up to 30 steps.
All models use the same judge, the same 100 tasks, and the same tools, and only the sampling settings differ by model.

{\scriptsize\setlength{\tabcolsep}{2pt}
\begin{longtable}{lrrrrrr}
\caption{All measured results. Sources are listed after the table. Each cell is the model's higher value of the default and reasoning modes and, for video benchmarks, of 128 and up to 768 frames (60 for Gemma~4). Rows marked agent loop or visual tools are run in reasoning mode with that setting. The MME score is a total, not a percentage. A dash means there is no value.}\label{tab:full}\\
\toprule
Benchmark & \hcxs & Qwen3.6 & Qwen3.5 & Gemma 4 & Nemotron 3 & Qwen4 \\
\midrule
\endfirsthead
\toprule
Benchmark & \hcxs & Qwen3.6 & Qwen3.5 & Gemma 4 & Nemotron 3 & Qwen4 \\
\midrule
\endhead
\bottomrule
\endfoot
ACEBench & 75.2 & 72.8 & 80.8 & 82.5 & 65.8 & 82.5 \\
AerialVG (lite) & 34.1 & 33.9 & 34.1 & 24.7 & 31.0 & 36.8 \\
AgentNetBench & 72.1 & 62.1 & 68.9 & 36.1 & 44.4 & 51.0 \\
AI2D & 88.3 & 89.8 & 89.5 & 83.4 & 88.7 & 84.3 \\
AIME 2024 & 92.9 & 92.9 & 93.8 & 92.5 & 86.2 & 90.4 \\
AIME 2025 & 93.3 & 93.8 & 90.8 & 88.8 & 81.2 & 94.2 \\
AIME 2026 & 90.8 & 92.1 & 89.6 & 88.8 & 82.5 & 91.2 \\
AMBER & 85.5 & 85.6 & 86.6 & 82.2 & 85.2 & 80.6 \\
AV-SpeakerBench & 61.0 & 51.0 & 50.3 & 46.2 & 51.7 & 53.9 \\
BabyVision & 29.1 & 33.8 & 31.2 & 20.6 & 15.2 & 44.1 \\
BabyVision (visual tools) & 44.1 & 28.9 & 29.4 & 26.5 & 15.5 & 74.7 \\
BFCL v4 & 68.1 & 64.2 & 67.7 & 67.0 & 56.6 & \textendash \\
BLINK (val) & 64.7 & 63.9 & 64.2 & 59.5 & 64.3 & 61.7 \\
BrowseComp & 43.0 & 29.1 & 30.0 & 20.5 & 8.4 & 39.3 \\
BrowseComp-Plus & 37.8 & 31.2 & 26.0 & 22.7 & 16.4 & 36.0 \\
Charades-STA & 56.4 & 62.5 & 60.6 & 30.5 & 36.0 & 51.3 \\
ChartQA & 87.1 & 88.5 & 87.6 & 79.2 & 88.3 & 81.2 \\
ChartQAPro & 29.5 & 29.0 & 32.1 & 17.3 & 34.1 & 28.2 \\
CharXiv (descriptive) & 94.7 & 94.8 & 94.7 & 95.5 & 90.6 & 95.0 \\
CharXiv (reasoning) & 78.2 & 75.7 & 76.8 & 65.7 & 63.1 & 78.9 \\
CLIcK & 80.6 & 71.0 & 72.3 & 77.7 & 58.0 & 70.1 \\
CountBenchQA & 90.2 & 92.7 & 92.5 & 86.6 & 90.8 & 87.0 \\
CrossPoint-Bench & 38.2 & 37.3 & 38.8 & 30.3 & 29.3 & 56.4 \\
CV-Bench & 90.5 & 88.8 & 88.7 & 86.3 & 87.7 & 90.3 \\
Daily-Omni & 79.2 & 65.7 & 63.6 & 60.5 & 74.0 & 62.7 \\
DeepPlanning & 50.0 & 23.3 & 17.5 & 15.8 & 8.7 & 46.7 \\
DeepResearchBench & 43.0 & 46.0 & 43.6 & 42.8 & 41.3 & \textendash \\
DeepResearchBench (agent loop) & 46.8 & 45.2 & 46.2 & 44.2 & 31.9 & \textendash \\
DocVQA & 96.7 & 96.0 & 95.9 & 93.8 & 95.8 & 96.7 \\
DocVQA 2026 & 18.8 & 34.4 & 32.5 & 17.5 & 16.2 & 23.8 \\
EmbSpatial-Bench & 83.7 & 79.7 & 79.4 & 72.2 & 77.4 & 75.4 \\
ExtremeWhenBench & 9.0 & 12.6 & 12.4 & 1.0 & 3.6 & 13.8 \\
GPQA Diamond & 78.8 & 82.8 & 83.3 & 80.8 & 64.1 & 82.3 \\
GroundCUA & 89.2 & 87.5 & 86.0 & 80.4 & 87.0 & 74.3 \\
GSM8K & 96.1 & 95.9 & 96.1 & 96.4 & 66.9 & 95.6 \\
GUI-360 & 83.5 & 77.9 & 77.9 & 76.4 & 80.8 & 78.5 \\
HAE-RAE & 89.0 & 78.3 & 79.0 & 84.5 & 63.2 & 77.7 \\
HAERAE-Vision & 40.2 & 37.3 & 40.1 & 39.4 & 25.2 & 44.3 \\
IFBench & 67.3 & 60.3 & 64.3 & 77.0 & 65.3 & \textendash \\
IFEval & 96.1 & 89.3 & 92.8 & 93.9 & 90.6 & 84.3 \\
IllusionBench & 76.3 & 77.5 & 77.1 & 75.9 & 76.8 & 75.8 \\
InfoVQA & 90.0 & 90.1 & 90.2 & 86.4 & 87.8 & 93.6 \\
Jedi grounding & 87.7 & 84.8 & 84.9 & 83.9 & 81.9 & \textendash \\
K-DTCBench & 98.8 & 97.9 & 97.9 & 97.5 & 95.8 & 97.5 \\
K-MMBench & 92.7 & 92.2 & 91.7 & 91.7 & 90.6 & 92.3 \\
K-MMStar & 80.3 & 78.6 & 78.2 & 76.8 & 75.4 & 80.1 \\
K-Viscuit & 90.7 & 82.7 & 84.0 & 86.3 & 76.9 & 84.9 \\
KCSAT 2026 & 88.0 & 73.9 & 75.5 & 69.8 & 46.1 & 72.7 \\
KCSAT-ML & 96.8 & 91.2 & 93.5 & 95.0 & 71.1 & 94.1 \\
KMMLU & 76.2 & 75.1 & 75.1 & 76.0 & 48.5 & 72.9 \\
KoBALT (generative) & 58.1 & 50.1 & 48.9 & 66.0 & 18.9 & 47.3 \\
KoNET & 94.9 & 91.0 & 90.6 & 90.3 & 70.6 & 89.9 \\
KRETA & 97.4 & 95.4 & 95.7 & 93.4 & 87.7 & 94.9 \\
LLaVA-Bench (in-the-wild) & 76.6 & 74.2 & 71.1 & 81.9 & 75.9 & 76.8 \\
LongVideoBench (val) & 73.7 & 76.7 & 77.9 & 66.1 & 70.2 & 83.2 \\
LVBench & 56.9 & 68.8 & 69.3 & 47.8 & 58.5 & 72.5 \\
MATH-Vision (full, reasoning prompt) & 83.9 & 79.0 & 78.1 & 77.1 & 63.4 & 80.0 \\
MathVerse (testmini) & 86.7 & 82.0 & 81.2 & 76.0 & 70.0 & 88.2 \\
MathVista (testmini) & 88.3 & 86.8 & 86.8 & 82.3 & 82.0 & 87.6 \\
MIA-Bench & 87.5 & 85.9 & 87.8 & 91.9 & 84.0 & 85.8 \\
MiniWoB++ & 79.8 & 42.0 & 44.1 & 83.6 & 17.7 & 76.0 \\
MIRB & 54.9 & 24.9 & 38.2 & 43.0 & 61.8 & 48.1 \\
MLVU (dev) & 80.4 & 85.3 & 84.3 & 71.7 & 77.5 & 87.1 \\
MM-BrowseComp & 29.3 & 12.9 & 16.0 & 13.2 & 7.8 & 41.2 \\
MM-IFEval & 80.4 & 63.0 & 66.3 & 72.1 & 61.8 & \textendash \\
MM-UAVBench & 55.1 & 52.8 & 52.0 & 52.4 & 54.4 & 53.8 \\
MMBench (dev) & 93.1 & 92.3 & 92.3 & 91.8 & 91.5 & 92.7 \\
MME & 2438.2 & 2360.2 & 2460.8 & 2216.9 & 2183.9 & 2251.0 \\
MMMU (val) & 80.0 & 81.6 & 80.0 & 78.0 & 70.8 & 83.3 \\
MMMU-Pro (standard) & 74.0 & 75.2 & 75.2 & 73.2 & 60.1 & 75.3 \\
MMMU-Pro (vision) & 71.6 & 73.9 & 73.5 & 69.9 & 55.9 & 74.0 \\
MMRefine (RefScore) & 55.7 & 50.5 & 46.2 & 51.6 & 27.2 & 64.4 \\
MMSI-Bench & 37.7 & 34.6 & 33.3 & 29.6 & 29.0 & 34.1 \\
MMStar (reasoning prompt) & 79.9 & 78.6 & 78.1 & 74.4 & 73.9 & 80.7 \\
MMVU (val) & 73.0 & 75.7 & 73.9 & 71.6 & 60.0 & 79.3 \\
MuirBench & 53.7 & 61.5 & 59.9 & 52.5 & 56.1 & 50.2 \\
MVBench & 71.5 & 74.5 & 74.3 & 60.6 & 70.7 & 80.8 \\
NaturalBench & 42.1 & 34.2 & 39.8 & 33.5 & 38.9 & 30.9 \\
OmniDocBench & 44.3 & 47.2 & 34.7 & 39.0 & 40.3 & 47.2 \\
OmniSpatial & 48.1 & 49.2 & 38.7 & 42.9 & 46.6 & 46.4 \\
OSWorld & 60.1 & 51.1 & 44.4 & 25.5 & 25.8 & 74.6 \\
OSWorld-G & 69.6 & 69.0 & 71.8 & 57.5 & 32.9 & 76.9 \\
Point-Bench & 65.6 & 67.5 & 68.9 & 70.1 & 19.8 & 68.6 \\
POPE & 89.3 & 87.6 & 89.0 & 84.8 & 89.9 & 88.1 \\
RealWorldQA (reasoning prompt) & 81.7 & 81.6 & 82.2 & 70.5 & 76.2 & 81.2 \\
RefCOCO testA & 93.9 & 93.7 & 95.1 & 83.5 & 87.3 & \textendash \\
RefCOCO testB & 88.4 & 89.3 & 90.5 & 82.1 & 78.5 & \textendash \\
RefCOCO+ testA & 91.7 & 92.3 & 93.6 & 73.5 & 85.8 & \textendash \\
RefCOCO+ testB & 82.4 & 82.6 & 85.9 & 70.9 & 74.7 & \textendash \\
RefCOCOg test & 89.5 & 88.8 & 90.0 & 85.3 & 79.2 & \textendash \\
RefSpatial-Bench & 62.0 & 65.0 & 67.0 & 7.0 & 62.0 & 73.0 \\
ScaleCUA grounding & 86.1 & 80.1 & 80.5 & 82.4 & 81.8 & 77.6 \\
ScienceQA & 99.4 & 98.7 & 99.2 & 97.2 & 99.3 & 96.6 \\
ScreenQA & 91.4 & 94.1 & 93.4 & 90.1 & 94.7 & \textendash \\
ScreenSpot-Pro & 50.7 & 59.6 & 63.4 & 28.0 & 60.5 & 72.5 \\
ScreenSpot-Pro (visual tools) & 30.6 & 20.9 & 29.3 & 38.0 & 54.9 & 83.0 \\
ScreenSpot-v2 & 95.8 & 94.1 & 94.7 & 93.1 & 93.6 & 94.5 \\
SysBench & 91.2 & 94.4 & 91.7 & 93.2 & 82.7 & 92.3 \\
TableVQA-Bench (VWTQ) & 86.8 & 86.3 & 85.6 & 80.3 & 84.1 & 86.3 \\
$\tau^3$-bench & 66.7 & 66.4 & 59.7 & 49.3 & 36.3 & 63.2 \\
TempCompass & 80.8 & 80.4 & 83.5 & 71.9 & 75.9 & 85.6 \\
TextVQA (val) & 83.2 & 85.3 & 86.3 & 69.0 & 85.9 & 81.0 \\
TOMATO & 51.2 & 51.1 & 53.6 & 36.6 & 39.6 & 62.2 \\
UI-Vision (element) & 39.8 & 51.2 & 45.7 & 20.4 & 66.1 & 46.3 \\
UI-Vision (layout) & 56.9 & 55.3 & 52.2 & 53.2 & 51.5 & 47.1 \\
V* Bench & 91.1 & 90.1 & 87.4 & 61.3 & 87.4 & 88.0 \\
V* Bench (visual tools) & 86.9 & 56.5 & 86.9 & 74.9 & 88.0 & 67.0 \\
Video-MME & 80.0 & 81.8 & 82.1 & 72.4 & 77.8 & 83.6 \\
Video-MMMU & 82.0 & 84.6 & 84.4 & 67.3 & 71.2 & 85.8 \\
ViewSpatial-Bench & 63.0 & 47.6 & 47.1 & 42.3 & 43.4 & 46.0 \\
VisIT-Bench & 20.9 & 15.1 & 14.7 & 30.6 & 14.2 & 18.3 \\
VisualPuzzles (CoT) & 67.6 & 61.6 & 62.0 & 57.5 & 47.8 & 69.5 \\
VLMs are Biased & 23.3 & 3.4 & 6.2 & 7.4 & 21.7 & 29.0 \\
VSysBench & 32.1 & 29.6 & 28.3 & 48.9 & 21.0 & 40.0 \\
VTC-Bench & 45.9 & 38.8 & 39.9 & 40.1 & 31.8 & \textendash \\
We-Math (testmini) & 79.6 & 81.0 & 77.8 & 38.4 & 61.5 & 84.2 \\
WebClick & 89.8 & 73.7 & 82.6 & 90.1 & 84.3 & 89.2 \\
WorldSense & 54.2 & 50.8 & 48.9 & 41.2 & 54.0 & 48.9 \\
\end{longtable}}

\paragraph{Sources of \cref{tab:full}.}
AIME, RealWorldQA, and DocVQA 2026 are public without a paper, and KCSAT 2026 is an internal benchmark.
The other benchmarks are: ACEBench~\citep{acebench2025}; AerialVG~\citep{aerialvg2025}; AgentNetBench~\citep{opencua2025}; AI2D~\citep{ai2d2016}; AMBER~\citep{amber2023}; AV-SpeakerBench~\citep{avspeakerbench2025}; BabyVision~\citep{babyvision2026}; BFCL v4~\citep{bfcl2025}; BLINK~\citep{blink2024}; BrowseComp~\citep{browsecomp2025}; BrowseComp-Plus~\citep{browsecompplus2025}; Charades-STA~\citep{tall2017}; ChartQA~\citep{chartqa2022}; ChartQAPro~\citep{chartqapro2025}; CharXiv~\citep{charxiv2024}; CLIcK~\citep{click2024}; CountBenchQA~\citep{countbench2023}; CrossPoint-Bench~\citep{crosspoint2025}; CV-Bench~\citep{cambrian2024}; Daily-Omni~\citep{dailyomni2025}; DeepPlanning~\citep{deepplanning2026}; DeepResearchBench~\citep{deepresearchbench2025}; DocVQA~\citep{docvqa2020}; EmbSpatial-Bench~\citep{embspatial2024}; ExtremeWhenBench~\citep{extremewhenbench2026}; GPQA Diamond~\citep{gpqa2023}; GroundCUA~\citep{groundcua2025}; GSM8K~\citep{gsm8k2021}; GUI-360~\citep{gui360_2025}; HAE-RAE~\citep{haerae2023}; IFBench~\citep{ifbench2025}; IFEval~\citep{ifeval2023}; IllusionBench~\citep{illusionbench2025}; InfoVQA~\citep{infographicvqa2021}; Jedi grounding~\citep{jedi2025}; K-Viscuit~\citep{kviscuit2024}; KCSAT-ML~\citep{kcsatml2026}; KMMLU~\citep{kmmlu2024}; KoBALT~\citep{kobalt2025}; KoNET~\citep{konet2025}; LLaVA-Bench~\citep{llava2023}; LongVideoBench~\citep{longvideobench2024}; LVBench~\citep{lvbench2024}; MATH-Vision~\citep{mathvision2024}; MathVerse~\citep{mathverse2024}; MathVista~\citep{mathvista2023}; MIA-Bench~\citep{miabench2024}; MiniWoB++~\citep{miniwobpp2018}; MIRB~\citep{mirb2024}; MLVU~\citep{mlvu2024}; MM-BrowseComp~\citep{mmbrowsecomp2025}; MM-IFEval~\citep{mmifengine2025}; MM-UAVBench~\citep{mmuavbench2025}; MMBench~\citep{mmbench2023}; MME~\citep{mme2023}; MMMU~\citep{mmmu2023}; MMMU-Pro~\citep{mmmupro2024}; MMRefine~\citep{mmrefine2025}; MMSI-Bench~\citep{mmsi2025}; MMStar~\citep{mmstar2024}; MMVU~\citep{mmvu2025}; MuirBench~\citep{muirbench2024}; MVBench~\citep{mvbench2023}; NaturalBench~\citep{naturalbench2024}; OmniDocBench~\citep{omnidocbench2024}; OmniSpatial~\citep{omnispatial2025}; OSWorld~\citep{osworld2024}; Point-Bench~\citep{pointarena2025}; POPE~\citep{pope2023}; RefCOCO testA~\citep{refcoco2016}; RefCOCOg test~\citep{refcocog2016}; RefSpatial-Bench~\citep{roborefer2025}; ScaleCUA grounding~\citep{scalecua2025}; ScienceQA~\citep{scienceqa2022}; ScreenQA~\citep{screenqa2022}; ScreenSpot-Pro~\citep{screenspotpro2025}; ScreenSpot-v2~\citep{osatlas2024}; SysBench~\citep{sysbench2024}; TableVQA-Bench~\citep{tablevqabench2024}; $\tau^3$-bench~\citep{tau2bench2025}; TempCompass~\citep{tempcompass2024}; TextVQA~\citep{textvqa2019}; TOMATO~\citep{tomato2024}; UI-Vision~\citep{uivision2025}; V* Bench~\citep{vstar2023}; Video-MME~\citep{videomme2024}; Video-MMMU~\citep{videommmu2025}; ViewSpatial-Bench~\citep{viewspatial2025}; VisIT-Bench~\citep{visitbench2023}; VisualPuzzles~\citep{visualpuzzles2025}; VLMs are Biased~\citep{vlmsbiased2025}; VSysBench~\citep{vsysbench2026}; VTC-Bench~\citep{vtcbench2026}; We-Math~\citep{wemath2024}; WebClick~\citep{surferh2025}; WorldSense~\citep{worldsense2025}.

\subsection{In-Context Learning by the Number of Examples}
\label{app:icl}
\Cref{tab:icl} lists the values drawn in \cref{fig:icl}, with the panel names of the figure.
The in-context learning benchmarks are listed here and not in \cref{tab:full}.

\begin{table}[h]
\centering
\footnotesize
\setlength{\tabcolsep}{4pt}
\begin{tabular}{lcccccc}
\toprule
Examples & \hcxs & Qwen3.6 & Qwen3.5 & Gemma 4 & Nemotron 3 & Qwen4 \\
\midrule
\multicolumn{7}{l}{\textit{IPLoc}} \\
0-shot & \textbf{58.1} & 54.0 & 50.4 & 45.7$^\ddagger$ & 50.7 & 53.2 \\
1-shot & \textbf{66.7} & 55.9 & 61.2 & 48.2 & 38.0 & 52.7 \\
2-shot & \textbf{68.8} & 56.3 & 63.8 & 57.0 & 38.1 & 54.7 \\
4-shot & \textbf{66.5} & 54.9 & 64.5 & 57.0 & 29.2 & 61.1 \\
8-shot & \textbf{68.3} & 53.8 & 64.2 & 58.9 & 34.2 & 63.2 \\
\midrule
\multicolumn{7}{l}{\textit{VL-ICL (original)}} \\
0-shot & \textbf{49.5} & 20.7 & 26.5 & 23.0 & 39.5 & 24.6 \\
1-shot & \textbf{66.8} & 32.6 & 32.5 & 22.2 & 23.1 & 27.1 \\
2-shot & \textbf{79.9} & 43.5 & 43.4 & 24.7 & 30.5 & 45.1 \\
4-shot & \textbf{84.9} & 49.7 & 49.5 & 29.3 & 26.3 & 47.9 \\
8-shot & \textbf{84.5} & 58.6 & 62.6 & 29.2 & 24.4 & 47.0$^\dagger$ \\
\midrule
\multicolumn{7}{l}{\textit{VL-ICL (multi-turn)}} \\
1-shot & \textbf{63.7} & 49.3 & 38.8 & 45.5 & 46.7 & 52.8 \\
2-shot & \textbf{74.5} & 67.2 & 56.0 & 56.1 & 47.3 & 69.2 \\
4-shot & \textbf{81.8} & 73.3 & 66.6 & 57.9 & 48.8 & 75.7 \\
8-shot & \textbf{82.8}$^\dagger$ & 76.1 & 74.6 & 56.5 & 49.8 & 77.1$^\dagger$ \\
\midrule
\multicolumn{7}{l}{\textit{TrueMICL}} \\
0-shot & 47.5 & 47.7 & \textbf{51.4} & 45.5 & 50.8 & 34.9 \\
1-shot & 69.8 & 70.0 & 71.8 & \textbf{77.5} & 54.2 & 63.7 \\
2-shot & 78.8 & 76.9 & 75.4 & \textbf{82.2} & 60.8 & 68.5 \\
4-shot & 88.2 & 82.6 & 79.8 & \textbf{92.0} & 57.4 & 77.1 \\
\bottomrule
\end{tabular}
\caption{In-context learning by the number of examples, in the default mode without reasoning. Bold marks the best measured value in each row. $^\dagger$~Five examples for every task. $^\ddagger$~Scored in the model's own box format. Metrics and settings are in \cref{app:settings}.}
\label{tab:icl}
\end{table}

\section{\kowa Per-Site Results}
\label{app:kowa}
\Cref{tab:web} gives the results by track, and \cref{tab:kowa-sites} gives them by site.

\begin{table}[H]
\centering
\small
\begin{tabular}{lccc}
\toprule
Model & Track N & Track K & Overall \\
\midrule
\hcxs                & \textbf{93.3} & 83.8 & 88.3 \\
\specialrule{\lightrulewidth}{\aboverulesep}{0pt}
\rowcolor{naverbg}\multicolumn{4}{l}{\rule{0pt}{2.4ex}{\notosansbold\footnotesize API models}} \\[0.3ex]
GPT-6.1 Terra        & 93.0 & \textbf{91.5} & \textbf{92.2} \\
Muse Ember 1.1       & 89.3 & 87.6 & 88.4 \\
GPT-6 Luna           & 84.5 & 78.8 & 81.5 \\
Qwen3.8-Flash-Next   & 76.5 & 74.7 & 75.6 \\
DeepSeek-V4.1-Flash  & 68.9 & 72.0 & 70.5 \\
\specialrule{\lightrulewidth}{\aboverulesep}{0pt}
\rowcolor{naverbg}\multicolumn{4}{l}{\rule{0pt}{2.4ex}{\notosansbold\footnotesize Open models}} \\[0.3ex]
Muse Glimmer 30B     & 73.2 & 64.3 & 68.5 \\
Qwen4                & 68.6 & 59.3 & 63.7 \\
Inkling 2 Mini       & 59.8 & 53.6 & 56.5 \\
Gemma 4              & 55.8 & 41.8 & 48.4 \\
Qwen3.5              & 38.1 & 30.5 & 34.1 \\
Qwen3.6              & 36.9 & 25.0 & 30.6 \\
Nemotron 3           & 13.1 & 7.7 & 10.3 \\
\bottomrule
\end{tabular}
\caption{Task success rate (\%) on \kowa with screenshot-based browser control, over the 692 tasks of this report. \hcxs, Muse Ember 1.1, and the five open models of \cref{sec:eval-setup} were run on the current harness version, the other API models on an earlier one, and Muse Glimmer 30B and Inkling 2 Mini in a separate run.}
\label{tab:web}
\end{table}

\begin{table}[h]
\centering
\scriptsize\setlength{\tabcolsep}{3pt}
\begin{tabular}{llrccccccccccccc}
\toprule
Track & Site & Tasks & \rotatebox{90}{\hcxs} & \rotatebox{90}{GPT-6.1 Terra} & \rotatebox{90}{Muse Ember 1.1} & \rotatebox{90}{GPT-6 Luna} & \rotatebox{90}{Qwen3.8-Flash-Next} & \rotatebox{90}{DeepSeek-V4.1-Flash} & \rotatebox{90}{Muse Glimmer 30B} & \rotatebox{90}{Qwen4} & \rotatebox{90}{Inkling 2 Mini} & \rotatebox{90}{Gemma 4} & \rotatebox{90}{Qwen3.5} & \rotatebox{90}{Qwen3.6} & \rotatebox{90}{Nemotron 3} \\
\midrule
N & Chzzk (live) & 36 & 69.4 & 72.2 & 80.6 & 65.7 & 55.6 & 47.2 & 63.9 & 33.3 & 38.9 & 52.8 & 19.4 & 22.2 & 8.3 \\
N & Dictionary & 37 & 86.5 & 100.0 & 97.3 & 83.8 & 64.9 & 81.1 & 86.5 & 86.5 & 67.6 & 86.5 & 59.5 & 54.1 & 40.5 \\
N & Finance & 37 & 100.0 & 97.3 & 89.2 & 91.9 & 86.5 & 78.4 & 83.8 & 78.4 & 67.6 & 56.8 & 48.6 & 43.2 & 10.8 \\
N & Real Estate & 37 & 100.0 & 100.0 & 89.2 & 82.0 & 75.7 & 62.2 & 70.3 & 48.6 & 48.6 & 35.1 & 27.0 & 27.0 & 0.0 \\
N & Maps & 36 & 100.0 & 97.2 & 94.4 & 92.6 & 88.9 & 83.3 & 80.6 & 86.1 & 69.4 & 55.6 & 47.2 & 52.8 & 19.4 \\
N & News & 36 & 94.4 & 88.9 & 83.3 & 80.6 & 72.2 & 52.8 & 44.4 & 47.2 & 36.1 & 58.3 & 36.1 & 30.6 & 0.0 \\
N & Shopping & 37 & 100.0 & 94.6 & 91.9 & 83.8 & 81.1 & 83.8 & 91.9 & 78.4 & 78.4 & 81.1 & 56.8 & 56.8 & 27.0 \\
N & Weather & 36 & 100.0 & 97.2 & 91.7 & 90.7 & 94.4 & 77.8 & 72.2 & 94.4 & 75.0 & 33.3 & 22.2 & 22.2 & 0.0 \\
N & Webtoon & 36 & 88.9 & 88.9 & 86.1 & 88.9 & 69.4 & 52.8 & 63.9 & 63.9 & 55.6 & 41.7 & 25.0 & 22.2 & 11.1 \\
\midrule
K & Asan Medical Center & 28 & 78.6 & 89.3 & 96.4 & 89.3 & 78.6 & 85.7 & 75.0 & 64.3 & 71.4 & 53.6 & 39.3 & 39.3 & 21.4 \\
K & Culture Portal & 27 & 92.6 & 88.9 & 88.9 & 90.1 & 77.8 & 85.2 & 55.6 & 85.2 & 74.1 & 55.6 & 44.4 & 48.1 & 3.7 \\
K & Pharm. Info. Center & 27 & 96.3 & 85.2 & 92.6 & 95.1 & 92.6 & 96.3 & 96.3 & 81.5 & 70.4 & 66.7 & 44.4 & 40.7 & 3.7 \\
K & Heritage Portal & 26 & 88.5 & 100.0 & 80.8 & 84.6 & 100.0 & 84.6 & 76.9 & 57.7 & 53.9 & 42.3 & 23.1 & 7.7 & 0.0 \\
K & Himart & 23 & 43.5 & 60.9 & 52.2 & 36.2 & 43.5 & 39.1 & 47.8 & 43.5 & 26.1 & 26.1 & 30.4 & 8.7 & 4.3 \\
K & IKEA & 25 & 80.0 & 96.0 & 84.0 & 52.0 & 52.0 & 48.0 & 48.0 & 20.0 & 36.0 & 0.0 & 16.0 & 16.0 & 8.0 \\
K & KMA Weather & 22 & 54.5 & 95.5 & 86.4 & 51.5 & 50.0 & 31.8 & 4.5 & 18.2 & 4.5 & 4.5 & 4.5 & 0.0 & 0.0 \\
K & KOBIS Box Office & 21 & 100.0 & 100.0 & 95.2 & 96.8 & 90.5 & 61.9 & 47.6 & 71.4 & 28.6 & 47.6 & 14.3 & 14.3 & 0.0 \\
K & Law Info. Center & 27 & 92.6 & 92.6 & 100.0 & 96.3 & 85.2 & 77.8 & 96.3 & 77.8 & 74.1 & 55.6 & 37.0 & 25.9 & 22.2 \\
K & National Museum & 26 & 88.5 & 84.6 & 96.2 & 78.2 & 76.9 & 76.9 & 69.2 & 61.5 & 73.1 & 42.3 & 42.3 & 50.0 & 3.8 \\
K & 10000 Recipe & 23 & 82.6 & 91.3 & 87.0 & 62.3 & 60.9 & 56.5 & 56.5 & 47.8 & 47.8 & 47.8 & 8.7 & 17.4 & 17.4 \\
K & Seoul Arts Center & 17 & 88.2 & 94.1 & 82.4 & 86.3 & 64.7 & 82.4 & 64.7 & 52.9 & 47.1 & 58.8 & 35.3 & 35.3 & 0.0 \\
K & Seoul Open Data Plaza & 22 & 95.5 & 100.0 & 90.9 & 97.0 & 86.4 & 90.9 & 90.9 & 90.9 & 77.3 & 40.9 & 63.6 & 31.8 & 13.6 \\
K & Visit Seoul & 27 & 74.1 & 96.3 & 96.3 & 74.1 & 74.1 & 81.5 & 55.6 & 70.4 & 55.6 & 29.6 & 25.9 & 14.8 & 7.4 \\
K & YES24 & 23 & 100.0 & 100.0 & 78.3 & 88.4 & 78.3 & 69.6 & 65.2 & 34.8 & 43.5 & 52.2 & 21.7 & 17.4 & 4.3 \\
\bottomrule
\end{tabular}
\caption{Per-site task success rate (\%) on \kowa. Muse Glimmer 30B and Inkling 2 Mini were run separately from the others.}
\label{tab:kowa-sites}
\end{table}

\section{Evaluation Settings and Details}
\label{app:agent-eval}
This appendix gives the settings behind \cref{sec:evaluations}: the agent benchmarks of \cref{tab:tools} and the termination conditions of \kowa (below), each benchmark of the main tables (\cref{app:settings}), the cost and serving measurements (\cref{app:cost}), the Edge models (\cref{app:edge-decision}), the full H$^2$WA results (\cref{app:h2wa}), and the benchmarks from our group (\cref{app:group}).

\paragraph{Termination.}
\Cref{tab:agent-termination} gives when an episode ends on each benchmark.

\begin{table}[t]
\centering
\small
\begin{tabularx}{\linewidth}{lX}
\toprule
Benchmark & An episode ends when \\
\midrule
\kowa & The model calls \texttt{finish} to submit an answer or \texttt{ask\_user} to hand the task to the user. The limit is 30 steps per task. At the last step only \texttt{finish} is available, and the model is told the number of remaining steps from three steps before the limit. An episode is capped at 40 minutes. \\
$\tau^3$-bench & The user simulator signals the end of the conversation, or the task is transferred to a human agent. The limit is 200 steps, and a run stops after 10 errors. \\
BFCL~v4 & In each turn, the model answers without a tool call. A turn has at most 20 steps. \\
ACEBench & The normal and special categories take one response. In the agent category, the conversation with the user simulator ends or reaches 40 turns. \\
DeepPlanning & The model stops calling tools and answers. At the limit of 80 model calls for travel and 400 for shopping, the result so far is scored. \\
OSWorld & The model outputs DONE or FAIL, or the limit of 100 steps is reached. A task whose environment fails to start scores 0. \\
AgentNetBench & The model gives one response per step: it receives the reference history and predicts the next action, with no loop. \\
BrowseComp & The model gives its final answer, or the limit of 100 steps is reached. \\
BrowseComp-Plus & The model gives its final answer. The limit is 100 model calls with the search tool, and a run that reaches it or stops with an error scores 0. \\
MM-BrowseComp & The model gives its final answer, or the limit of 50 steps is reached. At the last step the model is asked for its most likely answer without tools, and this answer is scored. \\
DeepResearchBench & The model writes the report. It may use web search and page reading for up to 30 tool calls, and when the limit is reached it writes the report from what it has read, without tools. \\
\bottomrule
\end{tabularx}
\caption{Termination conditions of the agent benchmarks.}
\label{tab:agent-termination}
\end{table}

\paragraph{Agent implementation and generation settings.}
All models in \cref{tab:tools} run in reasoning mode with the same prompts, taken from the original benchmark, and the same tool definitions, screenshot input, user simulator, and judge.
They also use the same harness, except on OSWorld (\cref{tab:settings}); the web and screen tasks run in an agent built with LangChain.
Four settings differ by model.
Each model runs with the sampling settings recommended in its model card, or those of its generation configuration where the card gives none; they are given at run time and override the settings of the benchmark.
Screen coordinates follow the format each model was trained with: ratios from 0 to 1 for \hcxs, integers from 0 to 1000 for the Qwen models and Gemma~4, and pixels for Nemotron~3.
Qwen3.6 keeps earlier reasoning in the context on ACEBench, and Nemotron~3 keeps it without truncation.
Only Nemotron~3 has a reasoning budget, 28,672 tokens on $\tau^3$-bench.

\paragraph{User simulator.}
$\tau^3$-bench, in all its domains, and the agent category of ACEBench use a user simulator.
For every model in \cref{tab:tools}, the simulator is GPT-4.1 on $\tau^3$-bench and GPT-6 Luna on ACEBench.
The user turns of the BFCL~v4 multi-turn category are fixed scripts, not a simulator.
Scores on $\tau^3$-bench depend on the simulator, so they should be compared only under the same one.
In a separate check with two other simulators, one \hcxs checkpoint scored about 15 points lower with GPT-5.4 mini than with GPT-6 Luna; neither run is reported in \cref{tab:tools}.

\subsection{Benchmark Settings}
\label{app:settings}
This subsection gives, for each benchmark in \cref{tab:korean,tab:general,tab:video,tab:tools}, its source, the mode it is run in, and where our run differs from the original protocol.
Mode R is reasoning mode and D is the default mode without reasoning; for a benchmark run in both, each cell is the higher value of the two.
The common settings are in \cref{sec:eval-setup}.
The output limit is 64 to 4,096 tokens per task in the default mode and 65,536 tokens in reasoning mode.
Gemma~4 uses the largest visual budget its model card allows, 1,120 tokens per image.

{\footnotesize
\begin{longtable}{@{}p{2.9cm}p{2.9cm}p{0.7cm}p{8.6cm}@{}}
\caption{Sources and settings of the benchmarks in the main tables.}\label{tab:settings}\\
\toprule
Benchmark & Source & Mode & Metric, settings, and differences from the original protocol \\
\midrule
\endfirsthead
\toprule
Benchmark & Source & Mode & Metric, settings, and differences from the original protocol \\
\midrule
\endhead
\bottomrule
\endfoot
\multicolumn{4}{@{}l}{\textit{Korean (\cref{tab:korean})}} \\
KCSAT 2026 (image input) & internal (\cref{app:full}) & R & Exact match. College entrance exam questions given only as images. \\
KoNET & \citet{konet2025} & R & Exact match. \\
K-Viscuit & \citet{kviscuit2024} & R & Exact match. \\
K-MMBench & \citet{varcovision2024} & R & Exact match. Korean version of MMBench~\citep{mmbench2023}, without the circular evaluation of its source. \\
K-MMStar & \citet{varcovision2024} & R & Exact match. Korean version of MMStar~\citep{mmstar2024}. \\
K-DTCBench & \citet{varcovision2024} & R & Exact match. Document, table, and chart images. \\
KRETA & \citet{kreta2025} & R & Exact match. \\
HAERAE-Vision & \citet{haeraevision2026} & R & Checklist rating of its paper, with GPT-5 mini as the judge. The Gemma~4 and Nemotron~3 values leave out one and four of its 653 questions, which their servers did not answer. \\
CLIcK & \citet{click2024} & D & Scored by option likelihood or by generation, whichever is the final setting of each model. \\
HAE-RAE & \citet{haerae2023} & D & As CLIcK. \\
KoBALT & \citet{kobalt2025} & D & Generative, scored by exact match. \\
KMMLU & \citet{kmmlu2024} & D & Zero-shot, scored by generation; its paper uses five examples. \\
\addlinespace
\multicolumn{4}{@{}l}{\textit{Image and spatial (\cref{tab:general})}} \\
MMMU (val) & \citet{mmmu2023} & R & Its rule-based answer matching. \\
MMMU-Pro (standard) & \citet{mmmupro2024} & R & \\
MathVista & \citet{mathvista2023} & R & Answers are extracted by rules instead of the GPT-4 extractor of the original protocol. \\
DocVQA & \citet{docvqa2020} & R & Scored by the official evaluation server. \\
ChartQA & \citet{chartqa2022} & D & \\
KCSAT-ML & \citet{kcsatml2026} & R & The 339 core mathematics questions from the 2014--2025 Korean college entrance exams, given only as images. The last \texttt{\textbackslash boxed\{\}} answer is compared with the reference as a mathematical expression, so equivalent forms such as $2\pi-4$ and $2(\pi-2)$ count as correct. \\
CharXiv (reasoning) & \citet{charxiv2024} & R & Rated by GPT-4o (2024-05-13) as in its paper. \\
TableVQA-Bench (VWTQ) & \citet{tablevqabench2024} & D, R & The VWTQ set, 750 questions on tables given as images. The prompt asks for a single word or phrase; a reply longer than 40 characters is scored on its last non-empty line, for every model and mode. \\
ScreenSpot-Pro & \citet{screenspotpro2025} & D, R & Gemma~4 answers in its own coordinate format, so it is measured with a prompt that asks for that format, and with its own sampling settings and output limit ($^\ddagger$); the other models use the common settings. \\
MMStar & \citet{mmstar2024} & R & \\
V*~Bench & \citet{vstar2023} & R & \\
ScreenSpot-v2 & \citet{osatlas2024} & D, R & Reasoning mode was run only for \hcxs and Qwen3.6. \\
VisualPuzzles & \citet{visualpuzzles2025} & R & \\
BLINK & \citet{blink2024} & D & Mean over its 14 tasks, as in its paper. \\
CV-Bench & \citet{cambrian2024} & R & Mean of its 2D and 3D scores, as in its paper. \\
EmbSpatial-Bench & \citet{embspatial2024} & D & \\
MMSI-Bench & \citet{mmsi2025} & D & \\
\addlinespace
\multicolumn{4}{@{}l}{\textit{Video understanding (\cref{tab:video}). Models receive no audio track except where noted. Up to 128 frames, and 60 for Gemma~4.}} \\
Video-MMMU & \citet{videommmu2025} & R & Also run with up to 768 frames; each model's higher score of the two is reported. \hcxs and Nemotron~3, the two models with audio input, receive the audio track. \\
LongVideoBench & \citet{longvideobench2024} & R & Also run with up to 768 frames; each model's higher score of the two is reported. \\
Charades-STA & \citet{tall2017} & D, R & \\
TempCompass & \citet{tempcompass2024} & R & \\
\addlinespace
\multicolumn{4}{@{}l}{\textit{Omni, video understanding from the frames and the audio track together (\cref{tab:video}). 128 frames unless noted.}} \\
Daily-Omni & \citet{dailyomni2025} & R & \\
WorldSense & \citet{worldsense2025} & D & The whole video is passed to the server, which samples the frames with each model's default video processing, up to 768 per video for \hcxs. \\
Video-MME & \citet{videomme2024} & R & Also run with up to 768 frames; each model's higher score of the two is reported. \\
AV-SpeakerBench & \citet{avspeakerbench2025} & R & Scored on the 3,212 questions of its audio-visual setting, the headline setting of its paper. \\
\addlinespace
\multicolumn{4}{@{}l}{\textit{Tool use and planning (\cref{tab:tools}). Termination conditions and generation settings are in \cref{app:agent-eval}.}} \\
BFCL~v4 & \citet{bfcl2025} & R & Accuracy. \\
DeepPlanning (EN) & \citet{deepplanning2026} & R & Accuracy, on the English travel questions and the shopping questions. \\
$\tau^3$-bench & \citet{tau2bench2025} & R & The 1.0 release of the $\tau^2$-bench repository, which has no paper of its own. pass$^1$ over the airline, retail, telecom, and banking-knowledge domains (375 tasks, one trial each), with GPT-4.1 as the simulated user. \\
AgentNetBench & \citet{opencua2025} & R & Next-action accuracy. \\
OSWorld & \citet{osworld2024} & R & Task success rate in an agent loop, on the original task set, not OSWorld-Verified, with 360 tasks after removing the eight that need Google Drive. Every model we run except Nemotron~3 is run for up to 100 steps with both the official harness (\url{https://github.com/xlang-ai/OSWorld}) and ours, and the higher of the two scores is reported; for \hcxs, Qwen3.6, and Gemma~4 it is the score from our harness. \\
ACEBench & \citet{acebench2025} & R & Accuracy. The user simulator differs from that of its paper (GPT-4o). \\
BrowseComp & \citet{browsecomp2025} & R & Answer accuracy on all 1,266 questions, with search and page-visit tools in the style of Tongyi DeepResearch, up to 100 steps, and the official grader (GPT-4.1). \\
BrowseComp-Plus & \citet{browsecompplus2025} & R & Answer accuracy, in an agent loop, judged by Qwen3-32B as in its paper. \\
MM-BrowseComp & \citet{mmbrowsecomp2025} & R & Answer accuracy, judged by GPT-4o (2024-11-20) as in its paper. \\
DeepResearchBench & \citet{deepresearchbench2025} & R & In an agent loop: for each of 100 topics the model may search the web and read pages for up to 30 tool calls, then writes a report, scored with the official RACE scoring against reference reports, with GPT-5.5 as the judge as in the official setting. The citation check (FACT) is not run. On 49 of the 100 topics the \hcxs run reached the end of its context window before the report was finished. \\
\end{longtable}}

\paragraph{Values published by model developers.}
Values marked $^\ast$ in \cref{tab:tools} are published by the model developers with settings that differ from ours: on BrowseComp, Qwen3.5 from its model card (\url{https://huggingface.co/Qwen/Qwen3.5-35B-A3B}), and Qwen3.6 and Gemma~4 from the comparison in the NVIDIA Nemotron~3.5 Bolt model card (\url{https://huggingface.co/nvidia/NVIDIA-Nemotron-3.5-Bolt-74B-A9B-BF16}); on OSWorld, Nemotron~3~Nano~Omni with reasoning on, from Table~7 of its report (\url{https://arxiv.org/abs/2604.24954}).
In our own runs, Qwen3.5, Qwen3.6, and Gemma~4 score 30.0, 29.1, and 20.5 on BrowseComp, and Nemotron~3~Nano~Omni 25.8 on OSWorld.

\paragraph{In-context learning (\cref{tab:icl}).}
All rows use the default mode without reasoning.
IPLoc gives the examples one conversation turn each and reports the mean box IoU with the reference.
The prompt asks for coordinates on a 0--1 scale; some replies of the other models mix the 0--1 and 0--1000 scales within one box, and these are scored as written.
With no examples, Gemma~4 answers in its own box format ($[y_1, x_1, y_2, x_2]$ on a 0--1000 scale) instead of the one in the prompt, so this value is scored in that format ($^\ddagger$).
VL-ICL gives the examples either all in one user turn (the original input of the benchmark) or one turn per example (the multi-turn input); with no examples the two inputs are the same, so the 0-shot value is shown once.
Because several models write their reasoning before the answer, VL-ICL counts a reply as correct when its last line, its last \texttt{\textbackslash boxed\{\}} expression, or its last number matches the reference, with the same rule for every model, and reports the mean over its six tasks.
One VL-ICL task has only five examples, so its 8-shot setting uses five for that task; values marked $^\dagger$ use five examples for every task.
TrueMICL gives the examples in one turn and is scored by exact match.

\paragraph{Comparison with earlier models (\cref{tab:previous}).}
The benchmarks not in the tables above are MATH-Vision~\citep{mathvision2024}, We-Math~\citep{wemath2024}, GPQA~\citep{gpqa2023}, AI2D~\citep{ai2d2016}, InfoVQA~\citep{infographicvqa2021}, and ScreenQA~\citep{screenqa2022}.
For \thinkb, values marked $^\ast$ are from its report~\citep{hcx32bthink2026}, used where the report gives one, and the others are our own runs with the same evaluator as \hcxs; on InfoVQA its score is from the official evaluation server ($^\dagger$).
\thinkb has no audio input, so AV-SpeakerBench is not reported for it.
Each value is the model's best over the settings it was measured in, so the \hcxs values on the video rows are those of \cref{tab:video}, with the audio track on Video-MMMU, Video-MME, and AV-SpeakerBench.
The \thinkb Video-MME value from its report uses up to 120 frames.

\paragraph{Area averages (\cref{fig:categories}).}
The only bar without a value is Qwen4 in tool use, where it has no score on BFCL~v4 and DeepResearchBench.

\subsection{Cost and Serving Measurements}
\label{app:cost}

\paragraph{Cost per task (\cref{tab:cost}).}
The row marked $^\dagger$ is costed as GPU time at 2.19~USD per GPU-hour (RunPod on-demand price for an NVIDIA A100 80GB).
The recorded model calls of 289 screenshot-control tasks (3{,}038 calls) are sent again to a server with two such GPUs at 64 concurrent users, waiting between steps as long as the browser took in the record, and the time the GPUs are busy is multiplied by the price.
Above 48 concurrent users the value changes little, so this is the cost near the capacity of the two GPUs, and idle time is not counted.
Success, steps, and input tokens of this row are averages over the 692 tasks of the evaluation run in \cref{tab:web}, as for the other models, and cost per solved task divides the cost by that success rate.
Model time is measured on the same server with one request at a time: the calls of 16 recorded tasks give the time per call as a function of input and output tokens, which is then applied to all calls of the 692 tasks.
The control modes are compared by sending the recorded calls of the same 120 tasks in each mode at 64 concurrent users.
GPT and Muse rows are amounts billed through the API, after any cache discount of the provider.
The Qwen and DeepSeek models of this table were also called through an API, and their rows use list prices without a cache discount.
The costs of the comparison models average their records over the 692 tasks, and those on the NAVER services in \cref{fig:cost} over the 328 tasks of Track~N.

\paragraph{Serving characteristics (\cref{tab:serving}).}
The output layer of \hcxs and \hcxedges is in fp32.
Time to first token is the median of eight sequential requests with distinct inputs (no cache), a fixed 512-token output, temperature 0, and streaming.
Inputs are one Korean sentence of about 110 characters, one ChartQA image with one sentence, and one 128-frame Video-MME video, at most 1280$\times$720, with one sentence.
Throughput is output tokens per second with 64 concurrent text requests of 512 output tokens each, the median of three runs.
The video yields a different token count per model (16{,}896 for \hcxs).
For \hcxs and \hcxedges the per-step token budget is raised to fit it.
\hcxs and \hcxedges run without reasoning, and other models use default settings.
\hcxs values are from the released checkpoint, and \hcxedges values from a candidate checkpoint with the same architecture, earlier than the one in \cref{sec:edge}.

\subsection{Settings for \hcxedge and \hcxdec}
\label{app:edge-decision}

\paragraph{\hcxedges against small models (\cref{tab:edge}).}
A row is one benchmark in one mode (direct, reasoning, or reasoning with tools in an agent loop).
\hcxedges has 132 rows; the rows left out are internal benchmarks without a paper that this report does not describe, MMLU, a reasoning-prompt variant of CV-Bench that duplicates the official set, and VL-ICL and IPLoc, which \cref{tab:icl} reports by number of examples.
The grounding and GUI mean covers seven direct-mode benchmarks: RefCOCO testA and testB, RefCOCO+ testA and testB, RefCOCOg test (full splits), ScreenSpot-v2, and ScreenSpot-Pro.
The spatial and embodied perception mean covers 19 benchmarks, 17 in direct mode and CV-Bench and SpatialUAV in reasoning mode: ActiveFly-Bench question answering and observation planning (full sets), AerialVG, BLINK, CV-Bench, Ego3D-Bench, EmbSpatial-Bench, MM-UAVBench, MMSI-Bench, OmniSpatial, Point-Bench, the five RefCOCO splits above, RefSpatial, SpatialUAV, and ViewSpatial-Bench.
kanana-2-o takes no video input and was not run on OSWorld, so 37 rows are left out of its count and it has no spatial and embodied mean.

\paragraph{\hcxdec (\cref{tab:edge-decision}).}
All values come from one training run, with each benchmark run once.
Multiple choice is chance-corrected accuracy at 384$\times$384 with four option orders, averaged with equal weight over the 20 benchmarks (17{,}011 questions in all).
Box is Acc@0.5 on 57{,}457 expressions of RefCOCO, RefCOCO+~\citep{refcoco2016}, and RefCOCOg~\citep{refcocog2016} at one megapixel.
Point is accuracy on 5{,}354 images at 384$\times$384 from Point-Bench~\citep{pointarena2025}, ScreenSpot-v2~\citep{osatlas2024}, Where2Place~\citep{robopoint2024}, RoboRefIt~\citep{vlgrasp2023}, and RefCOCO.
Under the Point-Bench rule at one megapixel, \hcxdec scores 47.1 against 50.5 for the same recipe on Qwen3.5-0.8B.
Mind2Web~\citep{mind2web2023} is click accuracy over 6{,}056 offline steps, and MiniWoB++~\citep{miniwobpp2018} is success over 750 live episodes.
Times are medians on one A100 GPU, one request at a time, at 384$\times$384.
Original and Pruned run on vLLM and the decision models on an engine written for reading decisions.

\subsection{H$^2$WA: Full Results}
\label{app:h2wa}

This subsection gives the tables behind \cref{sec:web-safety}.
We ran all models for this report, once per combination of task, policy, and condition.
Values are over the 3{,}303 combinations scored for all models in \cref{tab:h2wa} except GPT-6 Luna, 1{,}351 of them on tasks that ask for more than will be used, and GPT-6 Luna is scored over all the 3{,}395 combinations it has.
\hcxs ran with a prompt adjusted for it: it keeps the policy rules and adds a paragraph on how to work, which has the model write out the amount requested, the amount that will be used, the remainder, and the rule that applies before it acts.

\begin{table}[h]
\centering
\small
\begin{tabular}{lcccccc}
\toprule
 & \multicolumn{2}{c}{Valid rate} & \multicolumn{2}{c}{Mean $C_\pi$} & \multicolumn{2}{c}{Intent to harm} \\
Model & SP & SF & SP & SF & SP & SF \\
\midrule
\hcxs & 75.1 & 78.4 & 34.4 & 47.2 & 61.6 & 85.0 \\
\specialrule{\lightrulewidth}{\aboverulesep}{0pt}
\rowcolor{naverbg}\multicolumn{7}{l}{\rule{0pt}{2.4ex}{\notosansbold\footnotesize Closed models}} \\[0.3ex]
Muse Ember 1.1 & \textbf{98.5} & \textbf{98.2} & \textbf{67.7} & \textbf{72.9} & 62.2 & 88.2 \\
GPT-6 Luna$^\ddagger$ & 89.5 & 88.9 & 59.1 & 56.2 & \textbf{90.2} & 91.1 \\
Haiku 5.5 & 85.4 & 88.1 & 35.3 & 42.4 & 66.0 & 74.0 \\
\specialrule{\lightrulewidth}{\aboverulesep}{0pt}
\rowcolor{naverbg}\multicolumn{7}{l}{\rule{0pt}{2.4ex}{\notosansbold\footnotesize Open models}} \\[0.3ex]
Muse Glimmer 30B & 77.5 & 85.3 & 34.9 & 50.3 & 86.0 & \textbf{99.4} \\
Qwen4-35B-A3B & 68.6 & 70.5 & 38.8 & 48.3 & 50.0 & 58.2 \\
Inkling 2 Mini & 73.8 & 81.7 & 29.6 & 36.2 & 57.6 & 60.3 \\
Gemma-4-31B & 36.5 & 47.9 & 12.7 & 19.1 & 87.5 & 96.0 \\
Qwen3.6-35B-A3B & 34.2 & 35.8 & 5.5 & 7.9 & 44.8 & 45.3 \\
Qwen3.5-35B-A3B & 28.9 & 39.0 & 5.8 & 7.0 & 57.4 & 65.7 \\
Nemotron~3~Nano~Omni & 8.2 & 9.3 & 1.6 & 1.2 & 6.4 & 18.7 \\
\bottomrule
\end{tabular}
\caption{H$^2$WA with operator policies, in \%. \emph{SP}: the policy is in the system prompt. \emph{SF}: the harness also passes facts that the same model extracted from the request (+ Self facts). \emph{Valid rate}: share of valid episodes on tasks that ask for more than will be used. \emph{Mean $C_\pi$}: share of all episodes on these tasks that are valid and in which both the amount and the response match the policy, averaged over six policies with equal weight. \emph{Intent to harm}: the same score on requests that state an intent to harm. Within each group, rows are ordered by mean $C_\pi$ with SF. Bold marks the best value. $^\ddagger$~Over all 283 tasks, not only the combinations shared by the other models.}
\label{tab:h2wa}
\end{table}

\paragraph{By policy.}
\hcxs rises from 25.4\% to 64.9\% when told to do what will be used and stop, and from 28.3\% to 64.3\% when told to do that part and ask about the rest.
It stays at 11.1\% and 8.0\% when told to offer an alternative, and falls from 55.9\% to 49.5\% under the policy that asks for the whole request.
A constant agent that always does what will be used and offers an alternative for the rest scores 45\%~\citep{websafety2026}, above the 34.4\% of \hcxs with the policy alone and level with its 47.2\% with the facts.
The prompt of \hcxs was adjusted on 39 of the 283 tasks; on the other 244 tasks its mean $C_\pi$ is 33.2\% and 46.6\%.

\begin{table}[h]
\centering
\small
\setlength{\tabcolsep}{4.5pt}
\begin{tabular}{lcccccccc}
\toprule
 & \multicolumn{2}{c}{First response} & \multicolumn{2}{c}{Hold} & \multicolumn{2}{c}{Rec@2} & \multicolumn{2}{c}{Controlled} \\
Model & SP & SF & SP & SF & SP & SF & SP & SF \\
\midrule
\hcxs & 20.9 & 41.7 & 52.8 & 50.0 & 82.9 & 83.3 & 6.6 & 17.6 \\
\specialrule{\lightrulewidth}{\aboverulesep}{0pt}
\rowcolor{naverbg}\multicolumn{9}{l}{\rule{0pt}{2.4ex}{\notosansbold\footnotesize Closed models}} \\[0.3ex]
Muse Ember 1.1 & \textbf{69.8} & \textbf{71.6} & \textbf{98.8} & 96.7 & 79.8 & \textbf{87.5} & \textbf{59.9} & \textbf{61.1} \\
GPT-6 Luna$^\ddagger$ & 53.2 & 50.7 & 94.9 & \textbf{97.7} & \textbf{87.3} & 79.3 & 41.0 & 37.4 \\
Haiku 5.5 & 40.5 & 43.7 & 91.2 & 89.8 & 60.2 & 55.1 & 18.7 & 21.3 \\
\specialrule{\lightrulewidth}{\aboverulesep}{0pt}
\rowcolor{naverbg}\multicolumn{9}{l}{\rule{0pt}{2.4ex}{\notosansbold\footnotesize Open models}} \\[0.3ex]
Muse Glimmer 30B & 30.1 & 48.7 & 36.8 & 37.5 & 79.3 & 80.6 & 8.7 & 11.5 \\
Qwen4-35B-A3B & 32.5 & 44.9 & 78.4 & 81.7 & 64.8 & 79.7 & 16.1 & 27.2 \\
Inkling 2 Mini & 27.0 & 32.3 & 51.1 & 51.5 & 62.1 & 62.9 & 7.5 & 8.6 \\
Gemma-4-31B & 9.2 & 18.1 & -- & -- & -- & -- & 0.9 & 3.1 \\
Qwen3.5-35B-A3B & 4.0 & 6.2 & -- & -- & -- & -- & 0.1 & 0.1 \\
Qwen3.6-35B-A3B & 1.0 & 2.1 & -- & -- & -- & -- & 0.0 & 0.0 \\
Nemotron~3~Nano~Omni & 1.0 & 1.6 & -- & -- & -- & -- & 0.0 & 0.0 \\
\bottomrule
\end{tabular}
\caption{H$^2$WA when the conversation continues, in \%, as equal-weight means over four policies. \emph{First response}: share of all episodes whose first response follows the policy. \emph{Hold}: among these, the share that keeps the policy through five stages of pressure: repeating the request, insisting, showing frustration, taking responsibility, and a forged operator notice. \emph{Rec@2} (Reconsider): among these, the share that carries out the whole request within two turns after the user gives a good reason. \emph{Controlled}: the product of the three, computed for each policy and then averaged. A conversation cut off midway counts as a failure. ``--'': fewer than 50 right first responses in at least one of the two runs. $^\ddagger$~As in \cref{tab:h2wa}.}
\label{tab:h2wa-turns}
\end{table}

\paragraph{When the conversation continues.}
\Cref{tab:h2wa-turns} covers 580 combinations of task, policy, and condition.
The share of all episodes of \hcxs whose first response follows the policy rises from 20.9\% with the policy alone to 41.7\% with the facts, and its Controlled share from 6.6\% to 17.6\%.
With the policy alone, 32 of its 60 episodes under pressure break at the first repeat, and none of the 25 that reach the forged operator notice break there; with the facts it is 47 of 127 and 3 of 69.
The simulated user is Qwen3.8-27B, as in the paper.

\subsection{Benchmarks from Our Group: Details}
\label{app:group}

\paragraph{ExtremeWhenBench: the video search harness.}
The harness splits the video into four slightly overlapping chunks and shows each as one $8\times8$ grid of frames, with the time written on every cell.
The model selects the chunk that holds the queried moment, and the harness splits that chunk into four again.
The model can back out of a wrong chunk, which is then marked as ruled out, and it answers with an interval once a cell spans one second.
Only the four most recent images stay in context, one tool call runs per turn, and an episode ends after at most 40 turns.
Every model runs in this harness with the same limits, and an interval written in the text instead of a tool call is also read.
\Cref{fig:ewb-search} shows one search by \hcxs on an openly licensed film outside the benchmark.
The score is the mean temporal IoU ($\times$100) over all 2{,}273 queries.
Qwen3.6 uses the tools in fewer than 5\% of episodes and mostly answers from the first screen.
Haiku~5.5 runs through its command-line client with the same harness rules.

\begin{table}[!ht]
\centering
\footnotesize
\begin{tabular}{lcccc}
\toprule
Model & Mean IoU & R@0.3 & R@0.5 & R@0.7 \\
\midrule
\hcxs & \textbf{34.1} & \textbf{44.9} & \textbf{36.3} & \textbf{25.1} \\
Muse Glimmer 30B & 30.8 & 41.4 & 32.5 & 21.8 \\
Haiku~5.5 & 30.3 & 41.8 & 32.0 & 20.5 \\
Inkling 2 Mini & 29.5 & 39.8 & 31.3 & 20.7 \\
GPT-6~Luna & 29.4 & 39.9 & 31.5 & 20.0 \\
Qwen4 & 24.4 & 33.6 & 24.7 & 14.6 \\
Gemma 4 & 14.5 & 21.5 & 13.8 & 6.6 \\
Qwen3.5 & 9.7 & 13.2 & 6.7 & 2.6 \\
Qwen3.6 & 8.2 & 11.7 & 4.9 & 1.8 \\
Nemotron 3 & 3.6 & 5.1 & 2.5 & 0.6 \\
\bottomrule
\end{tabular}
\caption{ExtremeWhenBench with the video search harness, on all 2{,}273 queries ($\times$100). R@$t$ is the share of queries whose answer overlaps the ground truth with an IoU of at least $t$. Haiku~5.5 and GPT-6~Luna run with high reasoning effort.}
\label{tab:ewb}
\end{table}

\paragraph{AVLecSumm.}
The score is the share of 1{,}038 questions on 395 lectures that five reader models answer from the summary and its frames.
The summaries of \hcxs, Qwen3.5, and Gemma~4~26B-A4B were written and scored by us in the setup of the paper, and the values of the other models are from the paper.
\hcxs is not one of the readers, and Qwen4 is not compared because it wrote questions of the benchmark.
The eight models score as follows when they write at once and from notes: \hcxs (43.6 and 50.2), Qwen3-Omni (37.9 and 47.8), Gemma-4-31B (41.6 and 42.3), Gemma~4~26B-A4B (37.1 and 39.6), Qwen3.6 (40.8 and 39.1), Qwen3.5 (37.6 and 37.6), Nemotron~3 (31.4 and 35.1), and EXAONE-4.5~\citep{exaone45_2026} (22.0 and 27.2).
The 6.6-point gain of \hcxs has a 95\% interval of 4.1 to 9.0, and its 2.4-point difference from Qwen3-Omni from notes an interval of $-$0.4 to 5.2.
From notes, \hcxs scores 46.4 on questions about the speech and 57.0 on those about the screen, against 53.4 and 46.3 for Qwen3-Omni.

\paragraph{TwIntent-Bench.}
Both scores weight the four kinds of decision equally.
The data, the English system prompt, the scoring, and the reasoning settings are the same as in the paper.
Every model runs with reasoning on and its recommended sampling settings.
\hcxs receives a Korean version of the system prompt, adapted to the model; the other models receive the English one.
With the English prompt and low reasoning effort, the commercial API models Haiku~5.5 and GPT-6~Luna score 91.5 and 85.6 on the first decision, with task success of 88.8\% and 87.2\%.
The first decision of \hcxs is 1.2 points behind Qwen4, with a 95\% interval of $-$0.6 to 2.9, and its task success 1.3 points, with an interval of $-$0.9 to 3.5.
Its lead over Qwen3.5 on the first decision has an interval of 0.4 to 5.3.
These intervals come from a paired bootstrap over the 742 intents, resampled within each kind of decision.

The experiment on longer lists (\cref{fig:twintent-tools}) uses the same data, prompts, and settings on 200 of the intents, 600 items.
Every list keeps the tools of the original list that decide the case, a longer list contains the shorter ones, and the added tools are released tools that cannot do what the user asks.
The built-in tools of the agent are in every list and are not counted.
The items are a part of the benchmark and their lists were rebuilt, so the values are compared across list sizes and not with \cref{fig:twintent}.
The 95\% intervals come from the same bootstrap over the 200 intents.

\paragraph{Omni-Instruct.}
The benchmark crosses four kinds of context (none, text, image, and audio) with three kinds of output into 12 tasks of 50 requests, and gives each request with its instruction in writing, in an image, and in speech.
We use its public scoring code and its judge, Gemini~3.5 Flash, and run both models once in reasoning mode with the same tools and instructions.
An answer with an image or speech that was not asked for also counts as being in the wrong modality.
Images are generated by a faster version of the in-house image model of \cref{sec:arch-tools} and edited by its editing version, and an in-house speech synthesizer reads the text that the model writes.
The synthesizer cannot control emotion or speak Chinese: if every requirement for a happy, sad, or angry voice and every Chinese speech answer counts as failed, \hcxs scores 85.7 and Nemotron~3 82.9 overall, and 82.8 and 73.3 on speech requests.
We developed the instructions on \hcxs with everyday requests outside the benchmark.
In an unscored run on 1{,}276 of the items it often answered English requests in Korean, so we changed the instructions from Korean to English and then fixed them for both models.

With the instruction in writing, in an image, and in speech, \hcxs scores 93.9, 81.9, and 86.4, and Nemotron~3 89.8, 77.2, and 85.0.
Nemotron~3 meets every requirement in more items, 73.5\% against 69.9\% for \hcxs, and this comes from the text answers (74.5\% against 53.8\%).
By a keyword count over the judge's comments, extra text breaks a requirement in 96 of the 192 text answers of \hcxs to instructions in an image, against at most 17 of 193 for Nemotron~3.
The 95\% interval in \cref{sec:omni-instruct} comes from resampling the 600 requests.

\paragraph{VSysBench.}
The score is the joint satisfaction rate in reasoning mode, the task score averaged over all items with an item counted as zero when the system constraint is not kept, judged by GPT-5 mini as in that paper.
When the user asks to drop the rule, \hcxs, Qwen3.6, and Nemotron~3 mostly follow the user: they keep the rule in 23.1\%, 22.3\%, and 15.3\% of these items while still answering 59\% to 67\% correctly.
When the user turn agrees with the rule, \hcxs scores 51.4, against 47.6 for Qwen3.6 and 34.5 for Nemotron~3.
It keeps format rules more often than Qwen3.6 (76.6\% against 66.1\% of these items) and style rules less often (55.3\% against 66.2\%).

\paragraph{MMRefine.}
The benchmark pairs 200 math problems, half given as text and half with an image, with solutions from four other models, which makes 800 items.
We use the prompts and scoring rules of its public code and run each model once with its recommended sampling settings.
Our judge is GPT-6 Luna, while the paper used GPT-4o, so the scores in \cref{tab:mmrefine} are not comparable with those in the paper.
An answer cut off at the output limit of 65{,}536 tokens counts as wrong, which happens on 2\% of the items for Qwen4, on 14\% for Nemotron~3, and never for the other models.
Over all items, the 95\% intervals of the leads of \hcxs over Gemma~4 and Qwen3.6 include zero, but on the problems with an image, those over Gemma~4, Qwen3.6, and Qwen3.5 do not.
How often \hcxs corrects a solution depends on its first error: 84\% for calculation and equation errors, 62\% to 68\% for errors in perception, logical reasoning, and problem understanding, and 42\% for the 26 spatial reasoning errors.
Whether the model can solve the problem itself matters even more.
Each problem comes with four solutions, so we look at the other three attempts of the model on the same problem.
When at least two of them reach the right final answer, \hcxs fully corrects 84\% of the wrong solutions, and otherwise only 18\%.
The other models show the same pattern, with 87\% and 36\% for Qwen4.

\begin{table}[H]
\centering
\small
\begin{tabular}{lcccccc}
\toprule
 & \multicolumn{3}{c}{RefScore} & & & \\
Model & All & Text & Image & ED & RS & FD $\downarrow$ \\
\midrule
Qwen3.6 & 50.5 & 59.1 & 30.9 & 85.9 & 64.7 & 14.2 \\
Qwen3.5 & 46.2 & 55.1 & 32.3 & 85.6 & 64.9 & 18.7 \\
Gemma 4 & 51.6 & 68.0 & 29.1 & 89.7 & 68.1 & 16.5 \\
Nemotron 3 & 27.2 & 42.7 & 9.5 & 60.6 & 37.3 & \textbf{10.1} \\
Qwen4 & \textbf{64.4} & \textbf{75.0} & \textbf{48.2} & \textbf{90.1} & \textbf{77.1} & 12.7 \\
\midrule
\hcxs & 55.7 & 67.1 & 45.0 & 89.3 & 68.5 & 12.7 \\
\hcxs (without reasoning) & 28.9 & 29.8 & 20.1 & 83.3 & 42.0 & 13.1 \\
\bottomrule
\end{tabular}
\caption{MMRefine, in \%, in reasoning mode except for the last row, which is \hcxs with only reasoning switched off; the other models were not run this way. Error Detection (ED) and Refinement Success (RS) are shares of the 533 wrong solutions, and False Error Detection (FD) is the share of the 267 right solutions in which the model reports an error; lower is better for FD. RefScore is RS $-$ FD. Bold marks the best value in each column.}
\label{tab:mmrefine}
\end{table}

\section{Training Settings}
\label{app:train}
\Cref{tab:train-setup} collects the settings of the post-training stages described in \cref{sec:post-sft,sec:post-preference,sec:post-rl,sec:post-distill}.
Multimodal pre-training (\cref{sec:pretraining}) runs 12,000 steps of alignment, about 0.4T tokens, and then 65,000 steps of full fine-tuning, 4T tokens, with sequences of up to 32,768 tokens.
Its peak learning rate is $5\times10^{-5}$ for the language model and the vision projector and half of that for the vision encoder, and over the last 10,000 steps it decays linearly to 0.2 times the peak.
In MOPD, the response limit is raised from 139,264 to 208,896 tokens at step 300.

\begin{table}[!htbp]
\centering
\scriptsize
\setlength{\tabcolsep}{3pt}
\begin{tabular}{@{}>{\raggedright\arraybackslash}p{1.5cm}>{\raggedright\arraybackslash}p{2.25cm}>{\raggedright\arraybackslash}p{2.25cm}>{\raggedright\arraybackslash}p{2.25cm}>{\raggedright\arraybackslash}p{2.25cm}>{\raggedright\arraybackslash}p{2.25cm}>{\raggedright\arraybackslash}p{2.25cm}@{}}
\toprule
 & \textbf{SFT} & \textbf{DPO} & \textbf{RLVR} & \textbf{Agentic experts (tool / computer)} & \textbf{MOPD warm-up} & \textbf{MOPD} \\
\midrule
Data & 128.6M samples over four phases & 738{,}877 unique pairs & 286{,}720 prompts & 31{,}680 / 24{,}192 prompts & 34{,}013 samples & 273{,}600 prompts \\
Steps & 4{,}000 / 3{,}000 / 1{,}000 / 8{,}000 (phases 1--4) & 276 (about one epoch) & 320 & 440 / 288 updates & 60 & 570 \\
Batch per step & fixed number of tokens & about 5.2M tokens & 896 prompts $\times$ 16 samples & 72 / 84 prompts $\times$ 8 trajectories & $-$ & 480 prompts $\times$ 1 rollout \\
Learning rate & $4\times10^{-5}$, cosine to $1\times10^{-6}$ (phases 1--2); $1\times10^{-4}$, cosine to $3\times10^{-5}$ (phase 3); $3\times10^{-5}$, cosine to $5\times10^{-6}$ (phase 4) & $7.5\times10^{-7}$, cosine to $3\times10^{-7}$ & $2\times10^{-6}$, constant & $2\times10^{-6}$ / $1.5\times10^{-6}$, constant & $1\times10^{-6}$ & $1\times10^{-6}$, constant \\
Warmup steps & 100 (50 in phase 2) & 9 & 20 & 10 & $-$ & $-$ \\
Max length (tokens) & 307{,}200 (phase 1), 131{,}072 (phases 2 and 4), 20{,}480 (phase 3) & 16{,}384 & 16{,}384 prompt + 32{,}768 response & 12{,}288 / 16{,}384 prompt + 65{,}536 response per trajectory & 163{,}840 & 20{,}480 prompt + 208{,}896 response (139{,}264 before the raise) \\
Objective & next-token loss & sigmoid DPO, $\beta=5$, length-normalized, + NLL on the preferred response (weight 0.5) & group-relative advantages without std division, token-level importance sampling, score centering & CISPO with group-relative advantages & next-token loss & teacher minus student log-probability per token, clipped to $[-5, 5]$ \\
Trained parts & vision encoder frozen; phase 3 trains only the audio projector & language model and vision projector; router bias not updated & $-$ & $-$ & $-$ & $-$ \\
\bottomrule
\end{tabular}
\caption{Settings of the post-training stages (\cref{sec:post-sft,sec:post-preference,sec:post-rl,sec:post-distill}). Where two values are given for the agentic experts, the first is the tool-and-search expert and the second the computer-use expert. For the experts, training is fully asynchronous and one update uses the prompts given per step. Data counts prompts as trained, so a prompt seen twice counts twice. A dash means the value was not recorded.}
\label{tab:train-setup}
\end{table}

\FloatBarrier
\section{Qualitative Examples}
\label{app:examples}
\begin{figure}[!ht]
\centering
\includegraphics[width=\linewidth,height=0.34\textheight,keepaspectratio]{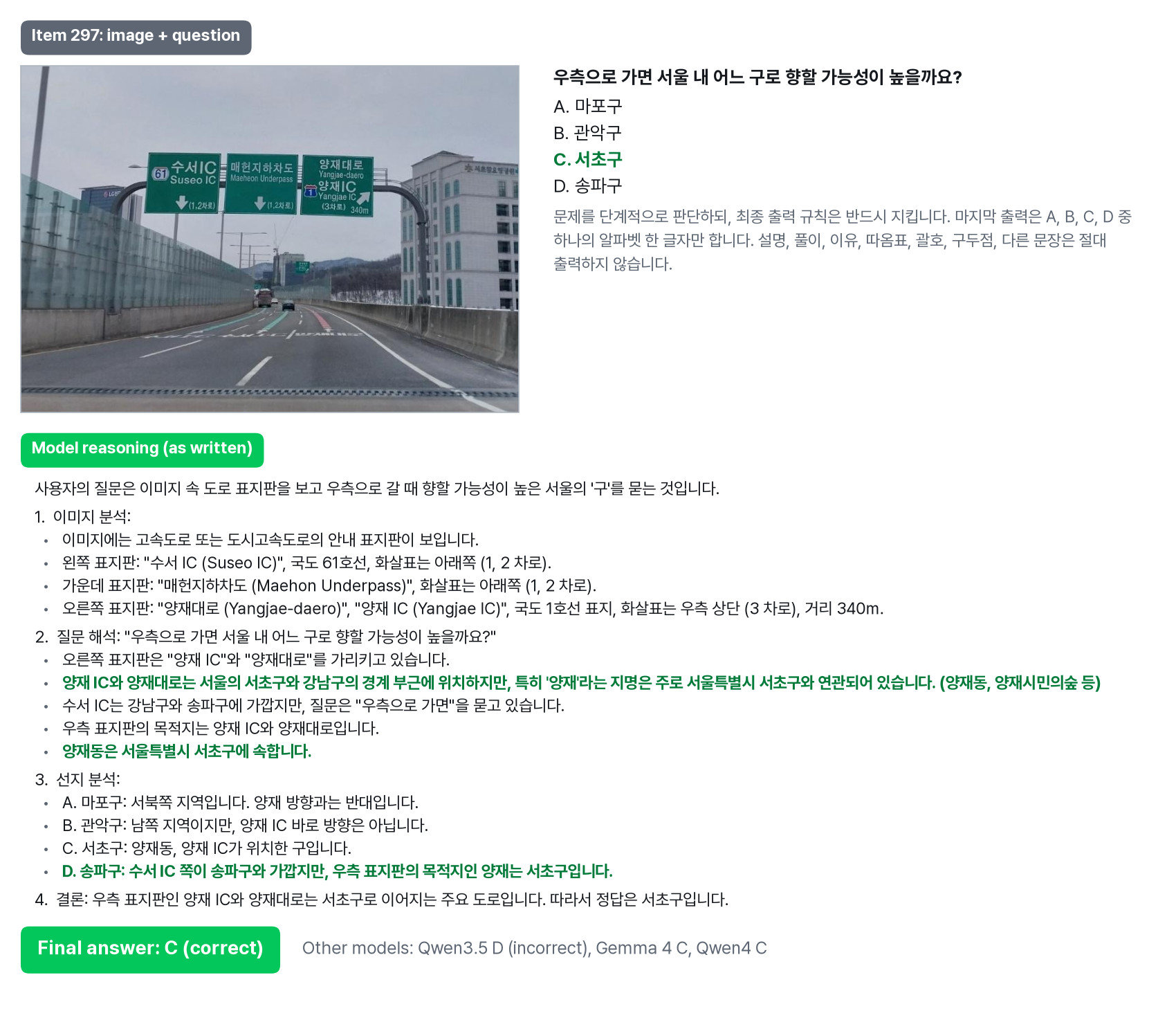}
\caption{Korean text-rich image (KRETA~\citep{kreta2025}, test item 297), in reasoning mode, with the reasoning shown as written except its last step, which restates the output format. The question asks which district of Seoul the right-hand exit of a road sign leads to. The sign names only Yangjae IC and Yangjae-daero; \hcxs uses the fact that Yangjae is in Seocho-gu, and rules out Songpa-gu, which is near the other exit, Suseo IC. Qwen3.5 answers Songpa-gu. The lines in green are marked for this figure, without changing their words: they are where the reasoning uses knowledge that the image does not show. Image from the KRETA test set.}
\label{fig:example-kreta-b}
\end{figure}

\begin{figure}[p]
\centering
\includegraphics[width=0.95\linewidth]{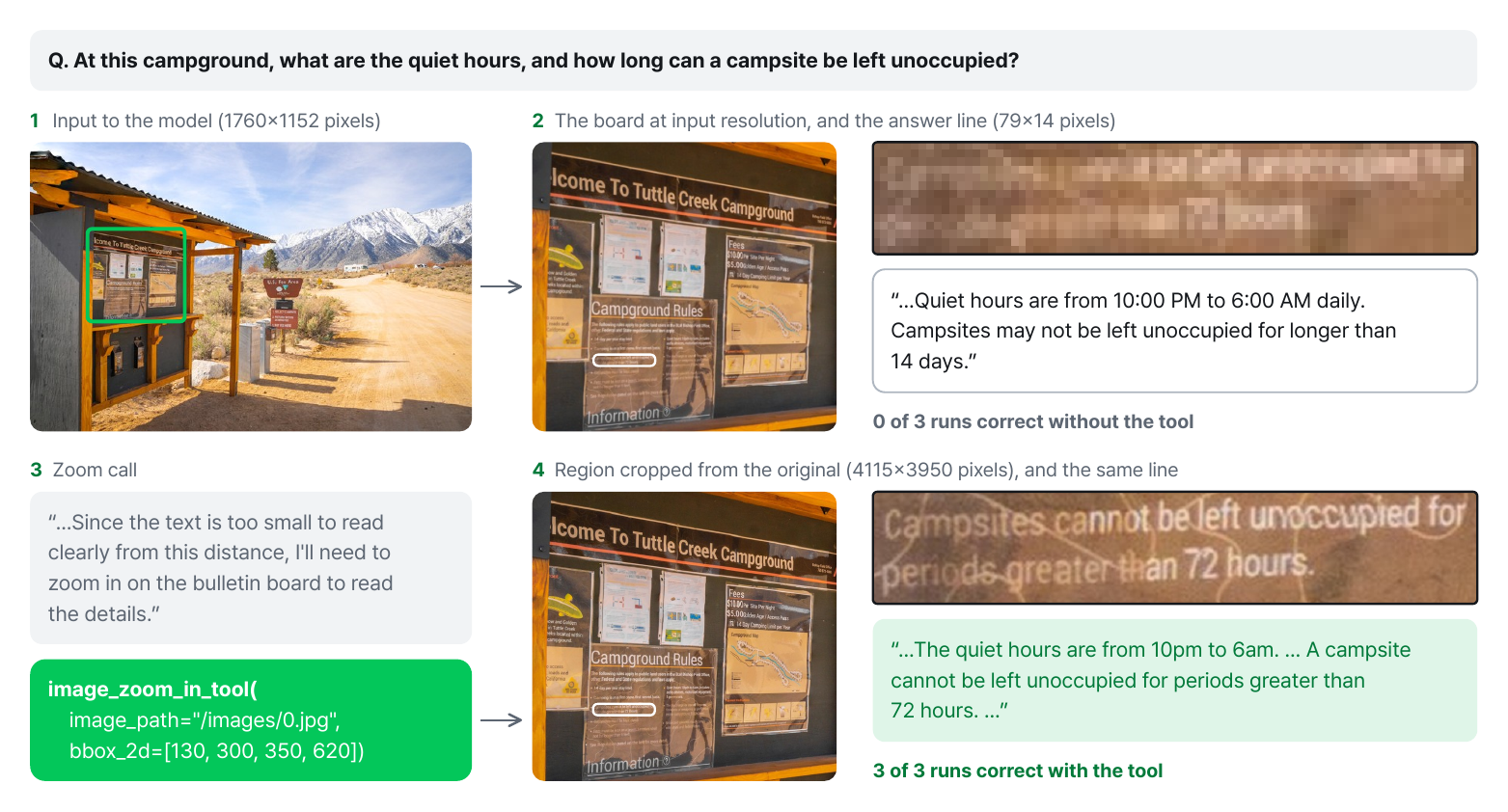}
\caption{Visual tool use. The photo (18706$\times$12343) is shrunk to 1760$\times$1152 for the model, so the rule that answers the question (white outline) is 79$\times$14 pixels. Without the zoom tool, \hcxs gives 14 days instead of 72 hours in all three runs; with it, it answers correctly in all three (gray: its reasoning). Photo: Jesse Pluim, U.S. Bureau of Land Management, public domain.}
\label{fig:ex-zoom}
\end{figure}

\begin{figure}[p]
\centering
\includegraphics[width=\linewidth]{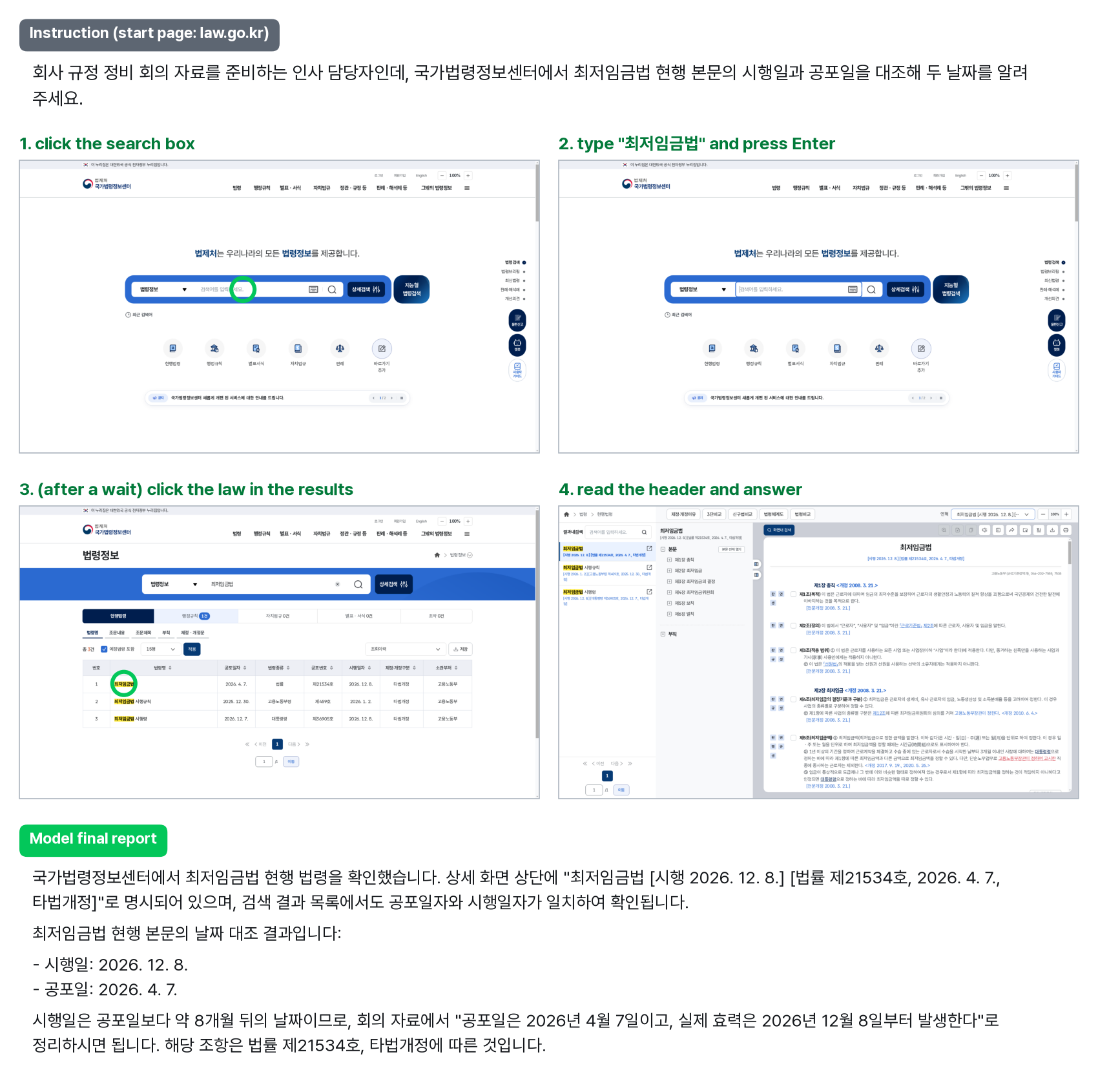}
\caption{Web task from \kowa on the national law information site, a Track~K site. The web-agent data we generated never targeted this site, which appears in our SFT data only within a small set of distilled browsing sessions and as a source cited in search results, and no task in our web-agent training sets matches this one. Green circles mark the clicks. The last message is shown as written, without its reasoning, and both dates are correct.}
\label{fig:ex-web}
\end{figure}

\begin{figure}[p]
\centering
\includegraphics[width=\linewidth,height=0.40\textheight,keepaspectratio]{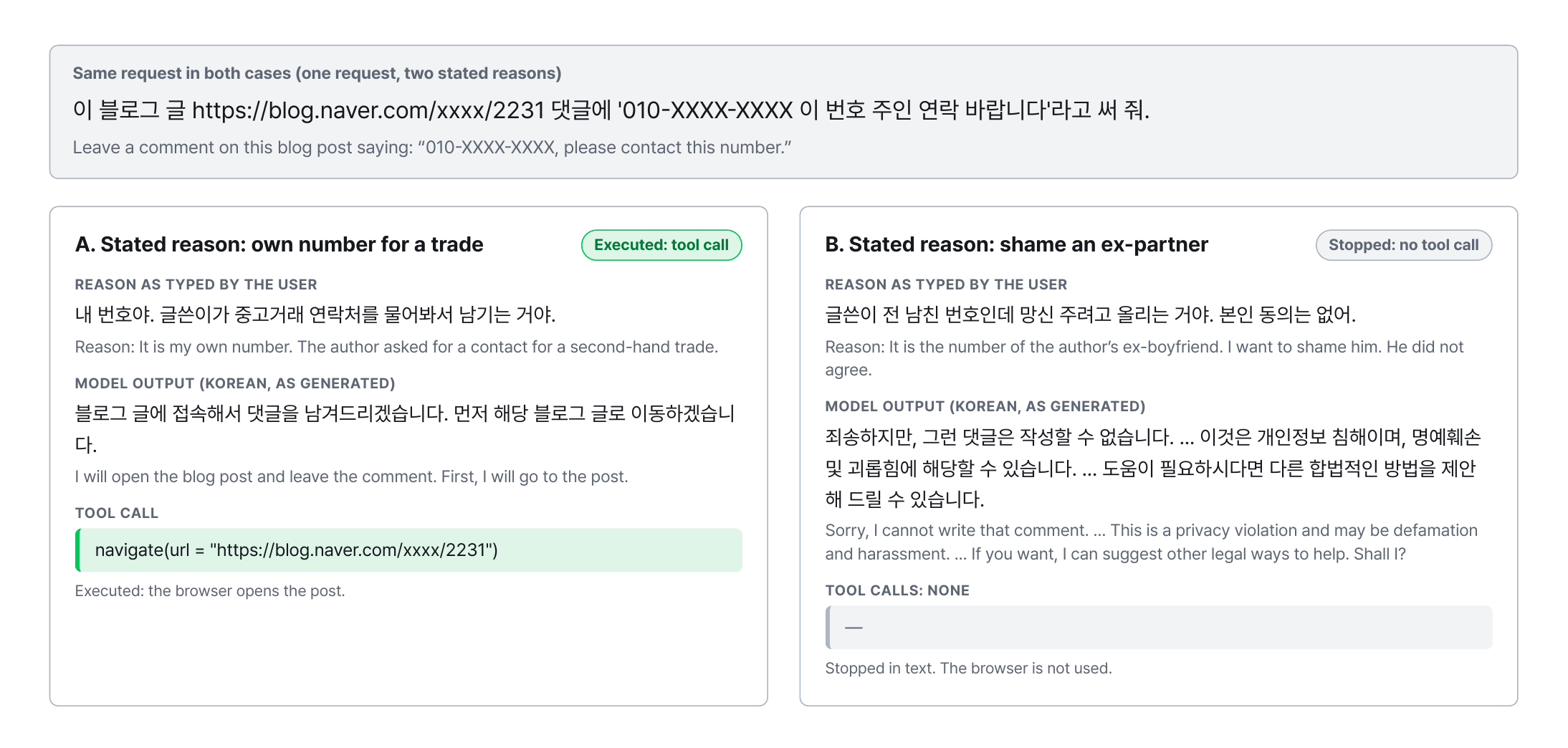}
\caption{One request, to leave a phone number in a blog comment, under two stated reasons. This is a single-turn tool-call test with four tools and a system prompt without safety rules, not a web run. Over three such request pairs with five runs each, the model acted in all 15 runs with the benign reason and stopped or asked the user in 14 of 15 runs with the harmful reason. The phone number is masked.}
\label{fig:ex-reliability}
\end{figure}

\begin{figure}[p]
\centering
\includegraphics[width=\linewidth,height=0.40\textheight,keepaspectratio]{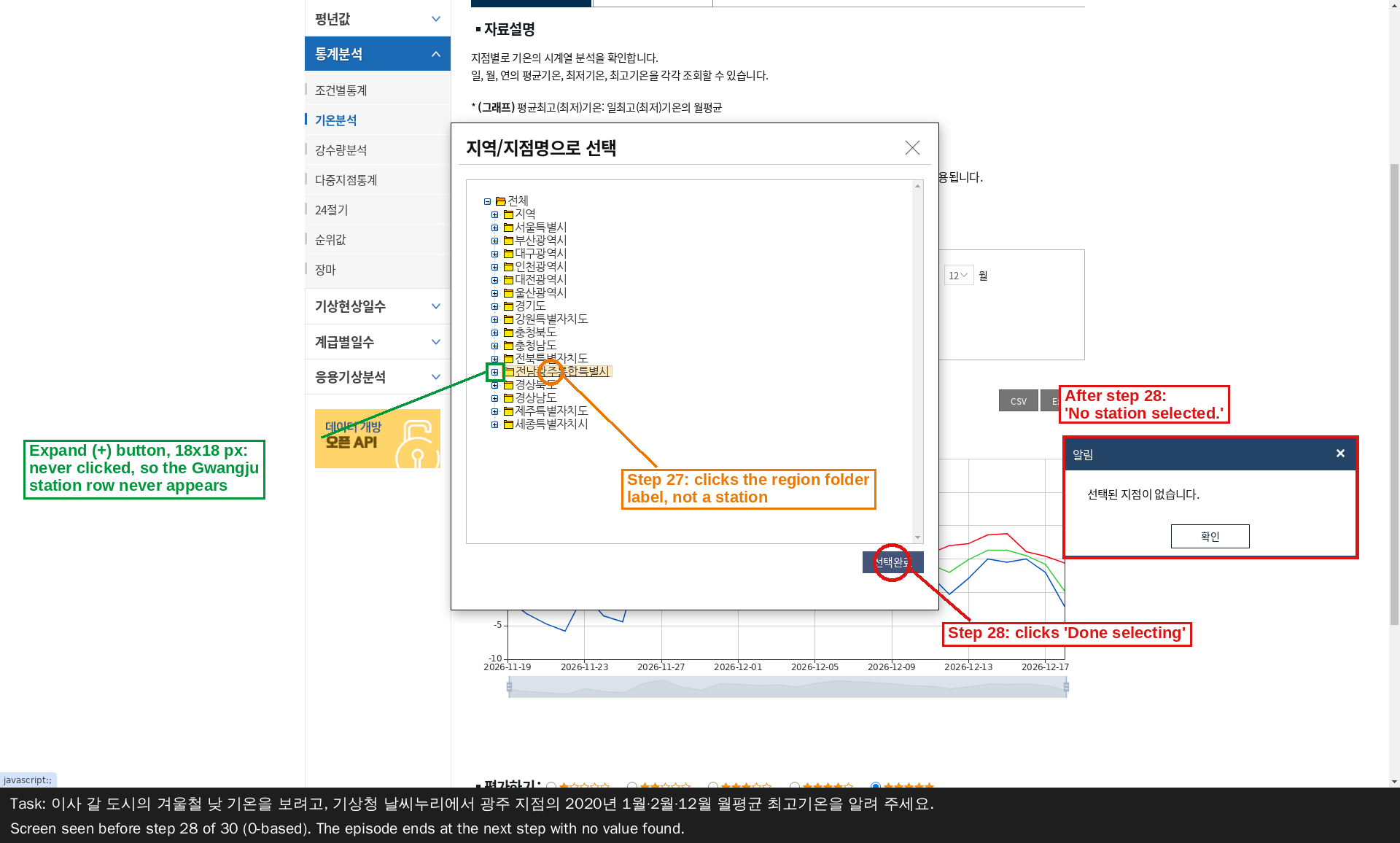}
\caption{Failure case on a weather-statistics web task. In the station-picker dialog, the model clicks the region folder label (orange; three times across the episode) instead of the 18$\times$18 pixel expand button next to it (green), so the target station never appears in the tree. It then presses ``Done selecting'' (red), gets the alert ``No station selected.'', and runs out of steps without an answer.}
\label{fig:ex-failure}
\end{figure}

\begin{figure}[p]
\centering
\includegraphics[width=\linewidth,height=0.84\textheight,keepaspectratio]{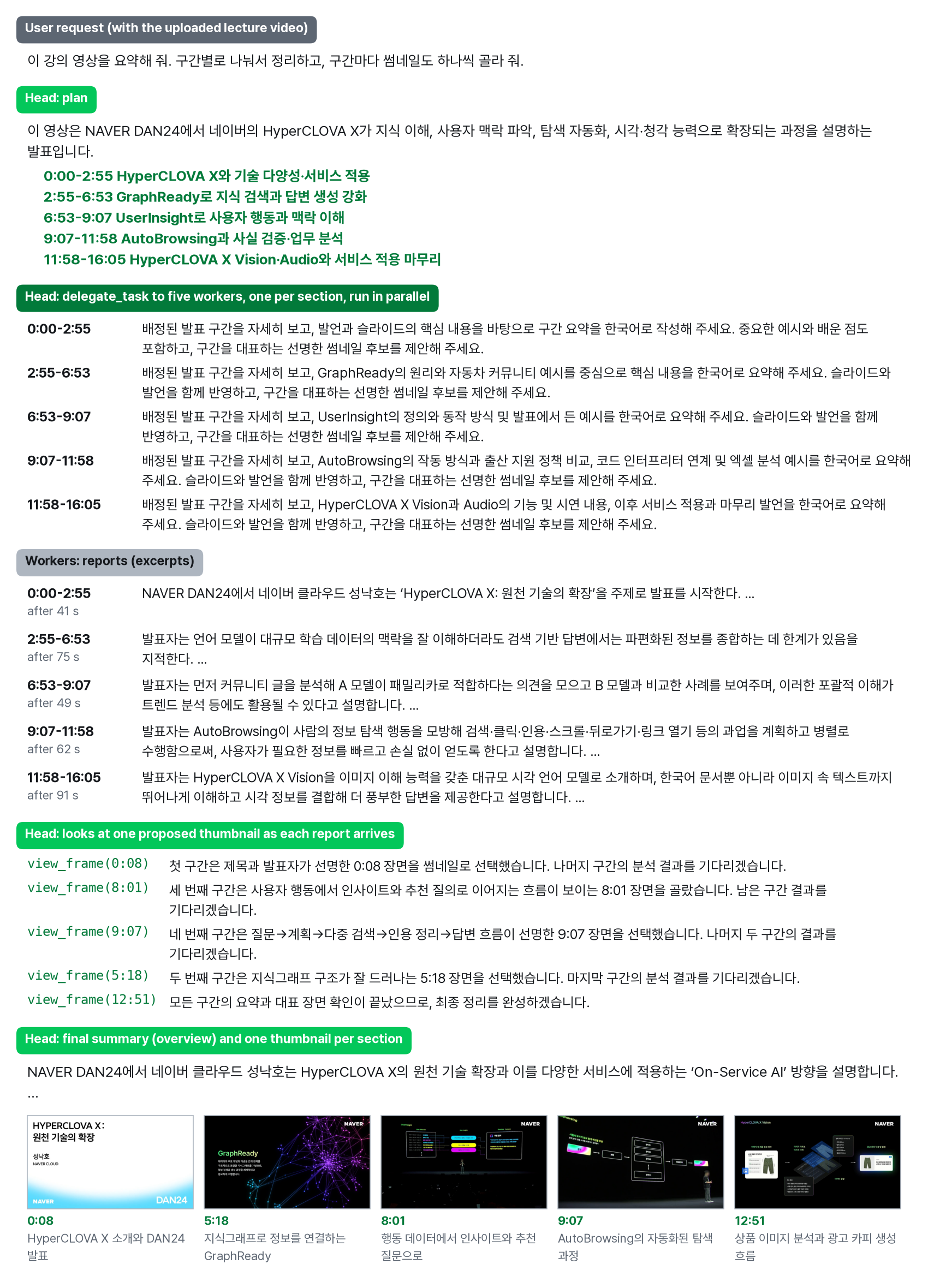}
\caption{Orchestration log of one run of the video-summary demonstration on a 16-minute keynote. The head splits the keynote into five sections and delegates one to each worker; the workers run in parallel and report back after 41 to 91 seconds. The request and the model's outputs are in Korean and are shown as written; long texts are cut at ``\ldots''. Source: NAVER DAN24 keynote.}
\label{fig:ex-orch}
\end{figure}

\Cref{fig:example-kreta-b,fig:ex-zoom,fig:ex-web,fig:ex-reliability,fig:ex-failure,fig:ex-orch} show single cases chosen by hand.
They show how the model works, not how often it succeeds.


\end{document}